%% file: main.tex
\pdfoutput=1
\documentclass[10pt,twocolumn,letterpaper]{article}

\usepackage{athena}
\input{preamble}
\definecolor{linkblue}{rgb}{0.21,0.49,0.74}
\usepackage[pagebackref,breaklinks,colorlinks,allcolors=linkblue]{hyperref}

\title{ATHENA: A Task-agnostic Harness for Embodied Navigation Agents}
\author{Zeyuan Yang$^{1,2*}$\quad Jacob Krantz$^{1}$\quad Zhiheng Li$^{1}$\quad Zhenghao Peng$^{1}$\quad Shibo Zhao$^{1}$\\
Chuang Gan$^{2}$\quad Chen Feng$^{1,3}$\quad Yunsheng Tian$^{1}$\\[4pt]
$^{1}$Amazon FAR\qquad $^{2}$UMass Amherst\qquad $^{3}$NYU
}

\begin{document}
\maketitle
{\let\thefootnote\relax\footnotetext{$^{*}$Work done while interning at Amazon FAR.}}

\input{sec/0_abstract}
\input{sec/1_intro}
\input{sec/2_related_work}
\input{sec/3_navigation_agent_harness}
\input{sec/4_experiments}
\input{sec/5_analysis}
\input{sec/6_conclusion}

\clearpage
{\small

\input{main.bbl}
}

\clearpage
\twocolumn[{\centering{\Large\bf Appendix}\par\vspace{1.2em}}]
\appendix
\input{sec/X_suppl}

\end{document}

%% file: preamble.tex
\usepackage{multirow}
\usepackage{colortbl}
\usepackage{tabularx}
\definecolor{tanhrow}{RGB}{234,244,252}
\definecolor{toolper}{HTML}{584571}
\definecolor{toolmov}{HTML}{2F5F5A}
\definecolor{toolpri}{HTML}{A76821}
\newcommand{\tbd}{\textcolor{gray}{--}}
\newcommand{\mip}{MIP\xspace}
\newcommand{\model}{ATHENA\xspace}
\newcommand{\ours}{\model}
\newcommand{\ck}{\ding{51}}
\newcommand{\xk}{\ding{55}}
\usepackage{pifont}
\newcommand{\astra}{GPT-6-Astra\xspace}
\newcommand{\opusfivefive}{Opus 5.5\xspace}
\newcommand{\opusfive}{Opus 5\xspace}
\newcommand{\gptfivesix}{GPT-5.6-sol\xspace}
\newcommand{\qwentwoseven}{Qwen3.8-27B\xspace}
\newcommand{\qwennine}{Qwen3.5-9B\xspace}

\usepackage{algorithm}
\floatname{algorithm}{Algo.}
\AtEndPreamble{
  \crefname{algorithm}{Algo.}{Algos.}
  \Crefname{algorithm}{Algo.}{Algos.}
}
\usepackage[noend]{algpseudocode}

%% file: sec/0_abstract.tex
\begin{abstract}
Frontier VLMs are increasingly capable of decision making for robotics, offering a promising foundation for agentic navigation across tasks such as instruction following, object search, and locating a place shown in a photo.
However, prior agentic harnesses often rely on fixed workflows or task-specific modules.
We present \model, a minimal task-agnostic harness that equips VLMs with only two types of tools, perception and movement, without task-specific design. The agent decides when to perceive, when to move with tools, and when to act directly with primitive actions.
Without extra training, \model outperforms prior agentic harnesses with real movement on six benchmarks across four task families with VLMs of varying capability, reaching 86.0\% SR on R2R-CE with GPT-6-Astra.
We further deploy \model on a Unitree G1 for real-world multi-room exploration.
Our analysis reveals that evaluation configurations alone can shift success rates by 12 points, that perception rather than movement is the main bottleneck for object search, and that additional components such as stop verification or backtracking do not yield consistent gains, supporting a minimal design.
Project Page: \href{https://miicheyang.github.io/athena-nav/}{here}.
\end{abstract}

%% file: sec/1_intro.tex
\section{Introduction}
\label{sec:intro}

\suppressfloats[t]
\begin{figure}[t]
\centering
\includegraphics[width=\linewidth]{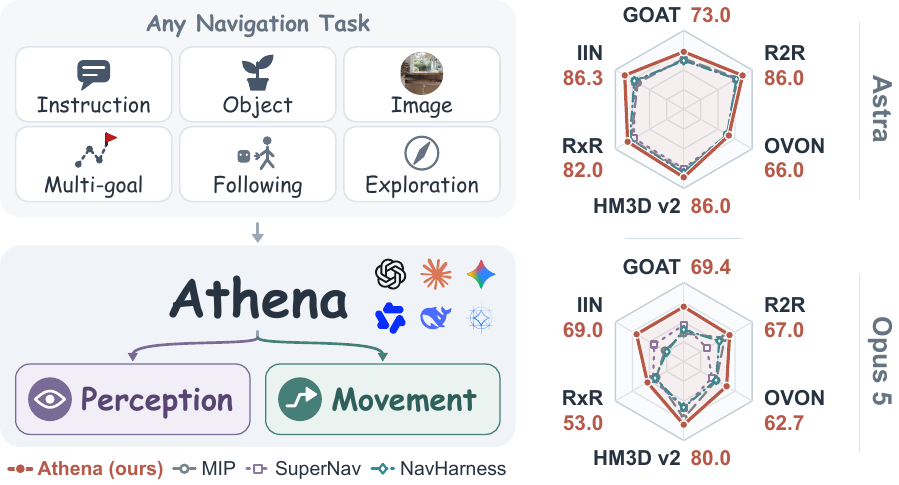}
\caption{\textbf{\model} is an agentic harness with only perception and movement tools handling diverse navigation tasks. \textbf{Right:} \model achieves higher success rate than prior harnesses across six benchmarks with both \astra and \opusfive.}
\label{fig:teaser_radar}
\end{figure}

Embodied navigation~\cite{zhu2017targetdriven,gupta2017cognitive} spans tasks that differ in how the goal is specified and when the agent should stop, including vision-and-language navigation~\cite{anderson2017r2r,krantz2020vlnce}, object-goal navigation~\cite{ramakrishnan2021hm3d,yokoyama2024ovon}, image-goal navigation~\cite{krantz2022iin}, and multi-goal navigation~\cite{khanna2024goatbench}.
End-to-end policies learn these tasks through navigation-specific training~\cite{zhang2024navid,wei2025streamvln,cheng2024navila,zhang2024uninavid,zhang2025navfom,chu2026abotn0}, whereas general-purpose vision-language models (VLMs) can now drive navigation zero-shot as agents.
Early agentic systems decompose navigation into predefined stages with dedicated prompts and components~\cite{zhou2023navgpt,chen2024mapgpt,qiao2024opennav,shi2025smartway,zhou2023esc,yokoyama2023vlfm,yin2024sgnav,huang2025msgnav,yang2024rila}, and recent harnesses give the VLM more control over what to observe and how to move~\cite{li2026agenticnav,zhou2026mip,chen2026harnessvln,zhou2026navgpt3,zhang2026supernav,zhao2026navharness}.
However, these systems remain tied to particular tasks or rely on added machinery: many target a single task family~\cite{chen2024canav,xin2026agentvln,chen2026harnessvln}, some add specialized modules such as memory, stop verification, or backtracking~\cite{chen2024canav,zhao2026navharness,zhou2026navgpt3}, and some navigate with ground-truth paths~\cite{zhang2026supernav,zhou2026navgpt3}.
Moreover, they are evaluated with different VLMs and settings, leaving unclear how much of their performance comes from harness design rather than the model or configuration.
We ask whether such task-specific machinery is necessary.

\begin{figure*}[t]
\centering
\includegraphics[width=0.95\textwidth]{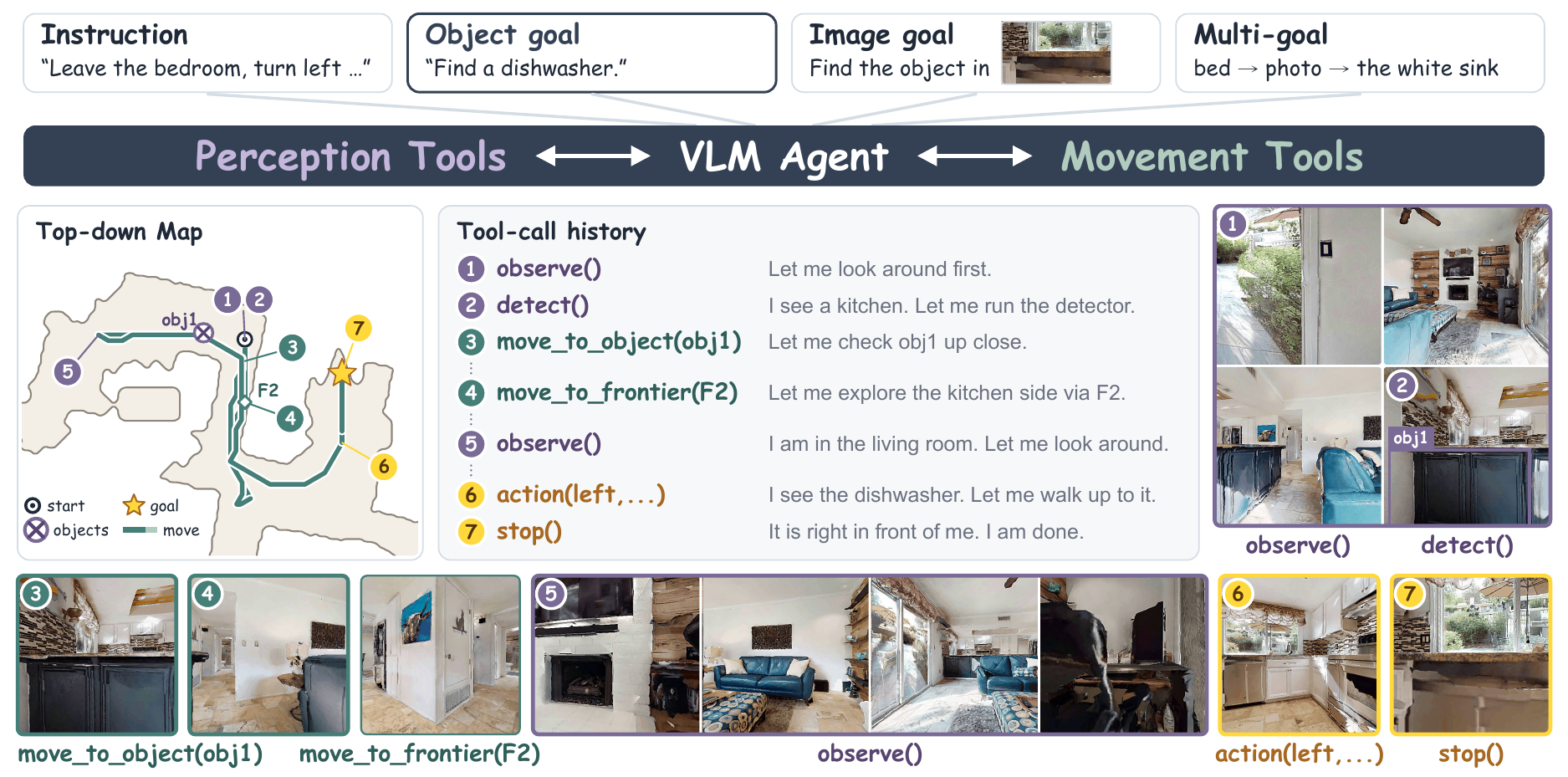}
\caption{\textbf{An overview of our \model harness.} \model uses the same perception and movement tools over a top-down map automatically built from depth for instruction-following, object-goal, image-goal, and multi-goal navigation.
}
\label{fig:teaser}
\end{figure*}

To this end, we present \model, a minimal task-agnostic harness for agentic navigation (\cref{fig:teaser}).
\model gives a VLM two types of tools over a top-down map built from depth.
Perception tools let the agent look around and search past observations for objects.
Movement tools let it choose where to go, such as a waypoint, a frontier, or a detected object, while the harness handles how to get there, with primitive actions available for fine control.
The VLM makes every navigation decision via tool calling, with no memory beyond the map and its tool-call history.
\model is task-agnostic as only the task description changes across tasks.
Frontier VLMs perform perception themselves, so improvements in the VLM carry over to both decision making and perception.

Without additional training, \model achieves strong performance across six benchmarks spanning four task families, with VLMs ranging from small open models to frontier models.
Specifically, it improves SR over \mip by 7.0 points on R2R-CE with \astra and by 40.6 points on OVON with \qwennine.
The same minimal harness remains effective across evaluation configurations and transfers to a Unitree G1 robot.

Our contributions are threefold:
\begin{itemize}
\item \textbf{A task-agnostic navigation harness.} We introduce \model, a harness built on fundamental perception and movement capabilities shared across tasks, without extra training or task-specific design. It performs strongly across four task families with open 9B to frontier VLMs, and transfers to panoramic views and real robots.
\item \textbf{A controlled comparison of navigation harnesses.} We compare \model with recent harnesses using the same VLMs and episodes, under both official benchmark settings and each baseline's original configuration. Evaluation configuration alone shifts success rates by 12 points, so we recommend reporting results under both.
\item \textbf{Deep analysis of minimal design.} Added components such as stop verification or backtracking do not yield consistent gains, and even frontier models prefer movement tools over primitive actions. Ground-truth perception improves OVON SR by 13.0--17.3 points vs. at most 1.3 for movement, suggesting gains lie in stronger perception and VLMs, not more complex harnesses.

\end{itemize}

%% file: sec/2_related_work.tex
\section{Related Work}
\label{sec:related}

\paragraph{Agentic navigation harnesses.} Language-model agents interleave reasoning with actions and environment feedback~\cite{yao2022react}, learn when to call external tools~\cite{schick2023toolformer}, or compose vision modules through generated programs~\cite{gupta2023visprog,suris2023vipergpt}; in embodied settings they select skills, generate control code, and revise plans from execution feedback~\cite{ahn2022saycan,liang2022codeaspolicies,huang2022innermonologue,wang2023voyager,singh2023progprompt,song2023llmplanner}, and studies of coding agents highlight the importance of the interface and show that simple fixed pipelines can be competitive~\cite{yang2024sweagent,xia2024agentless}.
Recent works on agentic navigation let VLMs make navigation decisions through candidate actions marked on the image~\cite{nasiriany2024pivot,goetting2024vlmnav} or callable modules~\cite{li2026agenticnav}.
\mip~\cite{zhou2026mip} provides a primitive-action interface and a panoramic waypoint variant, SuperNav~\cite{zhang2026supernav} crafts skills with a navmesh executor, and AnchorVLN~\cite{vu2026anchorvln} separates semantic decisions from geometric computation.
Systems such as HarnessVLN~\cite{chen2026harnessvln}, HAM-VLN~\cite{liu2026hamvln}, NavHarness~\cite{zhao2026navharness}, and NavGPT-3~\cite{zhou2026navgpt3} further incorporate memory, maps, experience across tasks, or hierarchical planning, and others integrate fine-tuned models or learned navigation policies~\cite{xin2026agentvln,cheng2026asena}.
In contrast, \model uses only perception and movement tools, allowing the same harness to be reused across tasks.
We test on four task families without additional task-specific modules or navigation training and evaluate six VLMs with varying capabilities.
Our analysis of what capabilities models need and what they already have sheds light on how to design the agentic navigation system to better incentivize the synergy between VLM and harness.

\paragraph{End-to-end navigation.} End-to-end policies learn to map visual observations and goal specifications to navigation actions or intermediate waypoints.
Instruction-following policies first navigated graphs of Matterport3D scenes~\cite{chang2017matterport,anderson2017r2r,ku2020rxr} with cross-modal transformers and graph planning~\cite{hong2021vlnbert,chen2022duet}, and waypoint predictors~\cite{hong2022bridging} extended them to continuous environments, followed by waypoint, topological-planning, and video-LLM policies~\cite{krantz2021waypointmodels,an2023etpnav,zhang2024navid,wei2025streamvln,cheng2024navila}.
Object- and image-goal policies learn from human demonstrations or shortest paths at scale, or transfer through a shared semantic embedding space~\cite{batra2020objectnav,ramrakhya2022habitatweb,ehsani2024spoc,lei2024ieve,majumdar2022zson}, and navigation foundation models and VLM fine-tuning combine data from multiple tasks in a single policy~\cite{zhang2024uninavid,zhang2025navfom,chu2026abotn0,yokoyama2025filmnav}.
Transfer to physical robots remains challenging, where modular pipelines seem more reliable~\cite{gervet2023navigating} and instruction following is substantially harder without a prior map~\cite{anderson2020sim2real}.

\paragraph{Modular navigation.} Modular methods organize learned or pretrained components into workflows for mapping, exploration, grounding, and verification.
For object search, they build maps and predict exploration targets~\cite{chaplot2020ans,chaplot2020semexp,ramakrishnan2022poni}, obtain candidates from open-vocabulary detectors~\cite{liu2023groundingdino,minderer2023owlv2,wang2026locateanything}, select frontiers or paths with language models~\cite{gadre2023cows,yu2023l3mvn,wu2024voronav,cai2024pixnav}, or guide exploration with semantic maps, value maps, scene graphs, and world models~\cite{zhou2023esc,yokoyama2023vlfm,yin2024sgnav,huang2025msgnav,nie2025wmnav,gao2026drivenav,wu2026rememnav,sang2026skillnav}.
Related workflows address image goals~\cite{krantz2023modiin,deng2026anyimagenav}, unify object, image, and text goals~\cite{yin2025unigoal}, or keep instance-aware memory across a sequence of goals~\cite{chang2023goat}.
For instruction following, language models reason over textual observations and maps~\cite{zhou2023navgpt,chen2024mapgpt,qiao2024opennav} with designs for spatial grounding, waypoint selection, and selective perception~\cite{long2024instructnav,shi2025smartway,chen2024canav,chen2026sparsenav}, ground landmarks in topological or language-indexed maps~\cite{shah2022lmnav,huang2023vlmaps}, coordinate expert models~\cite{long2024discussnav}, or combine a VLM with a learned policy~\cite{zhou2024navgpt2}, and RILA~\cite{yang2024rila} applies such a workflow to audio-visual navigation.
These workflows execute modules in a fixed order and prescribe how perception, exploration, and verification interact; \model uses a VLM without navigation-specific training and lets it decide when to observe, how to move, and when to stop, with the same tools and decision process across tasks.

%% file: sec/3_navigation_agent_harness.tex
\section{\model: Tool-based Navigation Harness}
\label{sec:method}
\model equips a VLM with perception and movement tools and leaves every navigation decision to the model (\cref{fig:teaser}). We define the problem (\cref{sec:def}), describe the agent loop (\cref{sec:loop}), and present the tool set (\cref{sec:tools}).

\begin{algorithm}[t]
\caption{Agent loop of \model.}
\label{alg:loop}
\begin{algorithmic}[1]
\Require Goal $g$, VLM $\pi$, tool set $\mathcal{T}$, step budget $T$
\State Initialize state $M$ (map, candidate lists) and history $H \gets \emptyset$
\State $t \gets 0$; \ $\mathcal{O} \gets \{o_0\}$; update $M$ with $\mathcal{O}$
\While{$t < T$}
  \State $b \gets T - t$ \Comment{remaining budget}
  \State $(\tau_i, \alpha) \gets \pi(g, M, H, \mathcal{O}, b)$ \Comment{tool $\tau_i \in \mathcal{T}$, args $\alpha$}
  \If{$\tau_i = \texttt{stop}$}
    \State \Return $S(p_t, g)$ \Comment{success if criterion met}
  \EndIf
  \State $(\mathcal{O}, f, k) \gets \textsc{Execute}(\tau_i, \alpha, b)$ \Comment{$k \le b$ actions}
  \State Update $M$ with $\mathcal{O}$ and $f$
  \State $H \gets H \cup \{(\tau_i, \alpha, f)\}$
  \State $t \gets t + k$
\EndWhile
\State \Return \textsc{Failure} \Comment{budget exhausted}
\end{algorithmic}
\end{algorithm}

\subsection{Problem Definition}
\label{sec:def}
An agent is placed in an unseen environment with a goal $g$ and a step budget $T$. At each step $t$, it receives an egocentric RGB-D observation $o_t$ and its pose, and executes an action $a_t \in \{\textsc{Forward}, \textsc{Left}, \textsc{Right}, \textsc{Stop}\}$, with step size and turn angle set by each benchmark. The episode succeeds if the agent calls \textsc{Stop} within $T$ steps at a position $p$ that satisfies the success criterion $S(p, g)$.
The goal $g$ can be a route instruction, an object category, an image of an object instance, or a sequence of such goals, where the agent calls \textsc{Stop} once per subgoal.
Since tasks differ only in $g$ and $S$, \model receives both as a natural-language task description and keeps the tool set and agent loop fixed.

\subsection{Agent Loop}
\label{sec:loop}
\model equips the VLM $\pi$ with a tool set $\mathcal{T} = \{\tau_1, \ldots, \tau_K\}$ shared across tasks. Each tool takes its own arguments, may execute one or many primitive actions or invoke a specialized model, and returns new observations and execution feedback.

Throughout an episode, the harness maintains a state $M$ and a tool-call history $H$. $M$ consists of a top-down occupancy map, built incrementally by fusing depth observations into a grid of explored free space and obstacles, and candidate lists that associate waypoints, frontiers, and objects with map locations for the agent to select as targets. The agent sees only recent camera frames and the current map, while all past frames remain accessible to \texttt{detect}.

At each call, the agent receives the task description, its visual context, the candidate lists, $H$, and the remaining budget $b$. It reasons briefly and invokes a tool. The harness executes the call, charging each primitive action against the budget, then updates $M$ and $H$. The loop repeats until the agent calls \texttt{stop} or the budget runs out (\cref{alg:loop}). The prompt template is in \cref{sec:supp_prompt}.

\subsection{Perception and Movement Tools}
\label{sec:tools}
Beyond primitive actions, \model uses only two types of tools: \textbf{perception tools} that gather visual information and identify goal candidates, and \textbf{movement tools} that navigate toward selected targets (\cref{tab:tools}; further details in \cref{sec:supp_tools}).

\noindent\textbf{Perception tools} gather observations and retrieve object candidates from visual history:

\begin{itemize}[wide, labelindent=0pt]

\item \texttt{observe}: By default, the agent sees only its forward view, so relevant directions and landmarks can lie outside its field of view. \texttt{observe} rotates the agent a full circle in place and returns a four-view panorama to help it orient, with each rotation step charged against the budget.
\item \texttt{detect(obj)}: Searches all past frames for an object named by the agent. Detections are projected onto the map using depth, camera intrinsics, and each frame's pose, and nearby duplicates are merged into the candidate list. The agent can then approach a candidate with \texttt{move\_to\_object} and verify whether it satisfies the goal. We use LocateAnything-3B~\cite{wang2026locateanything} as the detector for open models and the VLM itself for frontier models (\cref{sec:ablation}).
\end{itemize}

\begin{table}[t]
\centering

\renewcommand{\arraystretch}{1.04}

\caption{\textbf{Navigation interface shared across tasks.}
\textcolor{toolper}{Perception} and \textcolor{toolmov}{movement}
tools augment \textcolor{toolpri}{primitive action control}.
\texttt{obj} specifies an object name,
\texttt{id} identifies a waypoint, frontier, or object candidate,
and \texttt{a} denotes a primitive action.}
\label{tab:tools}
{\footnotesize
\resizebox{\linewidth}{!}{\begin{tabular}{@{}l@{\hspace{6pt}}l@{}}
\toprule
\textbf{Tool} & \textbf{Function} \\
\midrule
\textcolor{toolper}{\texttt{observe()}} & Turn around and collect four views. \\
\textcolor{toolper}{\texttt{detect(obj)}} & Search history frames for the input object. \\
\cmidrule{1-2}
\textcolor{toolmov}{\texttt{move\_to\_waypoint(id)}} & Turn and move straight to input waypoint. \\
\textcolor{toolmov}{\texttt{move\_to\_frontier(id)}} & Use A* to reach the input frontier position. \\
\textcolor{toolmov}{\texttt{move\_to\_object(obj)}} & Use A* to approach the input object. \\
\cmidrule{1-2}
\textcolor{toolpri}{\texttt{action(a,...)}} & Execute multiple actions in sequence. \\
\textcolor{toolpri}{\texttt{stop()}} & End the episode. \\
\bottomrule
\end{tabular}}
}
\end{table}

\label{sec:move}
\noindent\textbf{Movement tools} let the agent choose \emph{where} to go while the harness handles \emph{how} to get there. The agent selects a waypoint, frontier, or object, and the tool plans and executes a collision-free path. Abstracting many primitive actions into one call reduces the number of decisions per episode and lets the agent reach targets no longer in view.

\begin{itemize}[wide, labelindent=0pt]

\item \texttt{move\_to\_waypoint(id)}: A lightweight waypoint predictor~\cite{shi2025smartway} proposes nearby reachable positions, each a direction and distance relative to the agent. The tool turns toward the selected waypoint and moves straight to it.
\item \texttt{move\_to\_frontier(id)}: Frontiers are boundaries between observed free space and unexplored regions, clustered into a small set of target positions. The tool plans an A* path through both observed and unseen space and replans on the updated map when newly observed obstacles block the path. The target stays fixed for the whole call, even if it no longer lies on a frontier.
\item \texttt{move\_to\_object(id)}: Approaches a candidate from \texttt{detect} using the same planner. Because a projected object location may lie in occupied space (\eg, a sofa), the tool targets the nearest observed free position on the agent's side with sufficient clearance, falling back to the projected location if none lies within the search radius.
\end{itemize}

\noindent\textbf{Primitive tools.}
\texttt{action(a,\ldots)} executes a sequence of primitive actions for fine control near a target or obstacle, and \texttt{stop} ends the episode or current subgoal.

All movement is executed and charged against the step budget, without ground-truth maps or paths, in contrast to~\cite{zhang2026supernav,zhou2026navgpt3}.
\model also omits task-specific components such as stop verification or backtracking~\cite{chen2024canav,zhao2026navharness}, leaving every navigation decision to the VLM; \cref{sec:rq_extra_tools} finds mixed benefit from such additions. \cref{fig:teaser} illustrates how the agent combines these tools across goal types.

%% file: sec/4_experiments.tex
\section{Experiments}
\begin{table}[t]
\centering
\small
\setlength{\tabcolsep}{4pt}

\caption{\textbf{Comparison on instruction following.} $^*$ denotes published results. Details are in \cref{sec:supp_set_r2r,sec:supp_set_rxr}.
}
\label{tab:main_vln}
\resizebox{0.9\linewidth}{!}{\begin{tabular}{l@{\hspace{3pt}}c *{4}{>{\centering\arraybackslash}p{23.5pt}}}
\toprule
& & \multicolumn{2}{c}{R2R-CE} & \multicolumn{2}{c}{RxR-CE} \\
\cmidrule(lr){3-4} \cmidrule(lr){5-6}
Method & Move. & SR$\uparrow$ & SPL$\uparrow$ & SR$\uparrow$ & SPL$\uparrow$ \\
\midrule
\multicolumn{6}{l}{\textit{End-to-end methods}} \\
NaVid$^*$ & Real & 37.4 & 35.9 & 34.5 & 23.8 \\
Uni-NaVid$^*$ & Real & 47.0 & 42.7 & 48.7 & 40.9 \\
ETPNav$^*$ & Real & 57.0 & 49.0 & 54.7 & 44.8 \\
InternVLA-N1$^*$ & Real & 58.2 & 54.0 & 53.5 & 46.1 \\
NavFoM$^*$ & Real & 61.7 & 55.3 & 64.4 & 56.2 \\
\midrule
\multicolumn{6}{l}{\textit{Agentic harnesses}} \\
HarnessVLN$^*$ & Real & \tbd & \tbd & 51.4 & 38.1 \\
NavGPT-3 (\opusfive) & GT & 65.0 & 27.0 & 63.0 & 25.8 \\
SuperNav (\opusfive) & GT & 34.0 & 21.8 & 45.0 & 23.2 \\
SuperNav (\opusfivefive) & GT & 77.0 & 62.2 & 63.0 & 47.4 \\
SuperNav (Astra) & GT & 77.0 & 59.3 & 73.0 & 53.4 \\
\midrule
\multicolumn{6}{l}{\textit{\mip}} \\
\qwennine & Real & 7.0 & 6.2 & 8.0 & 6.0 \\
\gptfivesix & Real & 58.0 & 39.4 & 34.0 & 21.8 \\
\opusfive & Real & 60.0 & 42.4 & 40.0 & 25.4 \\
\opusfivefive & Real & 71.0 & 56.5 & 51.0 & 38.0 \\
\astra & Real & 79.0 & 62.9 & 77.0 & 56.5 \\
\midrule
\multicolumn{6}{l}{\textit{\textbf{\model} (Ours)}} \\
\qwennine & Real & 32.0 & 17.1 & 25.0 & 14.2 \\
\gptfivesix & Real & 59.0 & 45.5 & 54.0 & 37.7 \\
\opusfive & Real & 67.0 & 47.9 & 53.0 & 35.8 \\
\opusfivefive & Real & 77.0 & 62.5 & 71.0 & 52.4 \\
\astra & Real & \textbf{86.0} & \textbf{70.0} & \textbf{82.0} & \textbf{59.9} \\
\bottomrule
\end{tabular}}
\end{table}

\begin{table}[t]
\centering
\small
\setlength{\tabcolsep}{4pt}

\caption{\textbf{Comparison on object-goal navigation.} $^*$ denotes published results. Details are in \cref{sec:supp_set_objnav}.}
\label{tab:main_obj}
\resizebox{0.9\linewidth}{!}{\begin{tabular}{l@{\hspace{3pt}}c *{4}{>{\centering\arraybackslash}p{23.5pt}}}
\toprule
& & \multicolumn{2}{c}{HM3D v2} & \multicolumn{2}{c}{HM3D-OVON} \\
\cmidrule(lr){3-4} \cmidrule(lr){5-6}
Method & Move. & SR$\uparrow$ & SPL$\uparrow$ & SR$\uparrow$ & SPL$\uparrow$ \\
\midrule
\multicolumn{6}{l}{\textit{End-to-end methods}} \\
Uni-NaVid$^*$ & Real & 73.7 & 37.1 & 39.5 & 19.8 \\
FiLM-Nav$^*$ & Real & 77.0 & 41.3 & 40.8 & 24.4 \\
VLFM$^*$ & Real & 63.6 & 32.5 & 38.5 & 22.2 \\
MSGNav$^*$ & Real & 74.4 & 33.4 & 48.3 & 27.0 \\
DRIVE-Nav$^*$ & Real & 72.4 & 41.3 & 50.2 & 32.6 \\
\midrule
\multicolumn{6}{l}{\textit{Agentic harnesses}} \\
HarnessVLN$^*$ & Real & 76.0 & 37.9 & 59.3 & 36.6 \\
NavGPT-3 (\opusfive) & GT & \tbd & \tbd & 62.3 & 28.2 \\
SuperNav (\opusfive) & GT & 59.0 & 23.3 & 41.3 & 15.7 \\
SuperNav (Astra) & GT & 75.0 & 38.2 & 64.0 & 35.8 \\

\midrule
\multicolumn{6}{l}{\textit{\mip}} \\
\qwennine & Real & 7.0 & 4.8 & 7.7 & 6.5 \\
\gptfivesix & Real & 49.0 & 25.5 & 38.3 & 23.0 \\
\opusfive & Real & 72.0 & 29.4 & 47.7 & 27.7 \\
\opusfivefive & Real & 68.0 & 36.2 & 50.7 & 33.1 \\
\astra & Real & 78.0 & \textbf{44.0} & 64.7 & \textbf{40.3} \\
\midrule
\multicolumn{6}{l}{\textit{\textbf{\model} (Ours)}} \\
\qwennine & Real & 67.0 & 23.3 & 48.3 & 18.1 \\
\gptfivesix & Real & 73.0 & 32.6 & 53.7 & 24.1 \\
\opusfive & Real & 80.0 & 31.5 & 62.7 & 30.1 \\
\opusfivefive & Real & 80.0 & 37.3 & 63.7 & 35.8 \\
\astra & Real & \textbf{86.0} & 42.3 & \textbf{66.0} & 34.0 \\
\bottomrule
\end{tabular}}
\end{table}

\subsection{Experimental Setup}
\label{sec:setup}
\paragraph{Benchmarks.} We evaluate six benchmarks covering four task families in Habitat~\cite{savva2019habitat}. We use subsets from prior agentic work: the 100 R2R-CE~\cite{anderson2017r2r,krantz2020vlnce} val-unseen episodes of OpenNav~\cite{qiao2024opennav}, the 100 RxR-CE~\cite{ku2020rxr,krantz2020vlnce} val-unseen and 100 HM3D ObjectNav v2~\cite{ramakrishnan2021hm3d,yadav2023hm3dsem} validation episodes of \mip~\cite{zhou2026mip}, and the 278 GOAT-Bench~\cite{khanna2024goatbench} subtasks (36 val-unseen episodes) of 3D-Mem~\cite{yang2025threedmem}. For Instance-ImageNav (IIN)~\cite{krantz2022iin} and HM3D-OVON~\cite{yokoyama2024ovon}, we randomly sample 300 validation and 300 val-unseen episodes, respectively. All methods we run use the same episodes and the official camera and motion settings (\cref{sec:supp_bench}).\footnote{\scriptsize Scenes: HM3D~\cite{ramakrishnan2021hm3d,yadav2023hm3dsem} and MP3D~\cite{chang2017matterport}, \textcopyright{}~Matterport, Inc. Figure imagery is rendered from these scans under the \href{https://matterport.com/legal/matterport-end-user-license-agreement-academic-use-model-data}{Matterport Academic EULA}.}

\paragraph{Baselines.} We compare with end-to-end policies and zero-shot systems~\cite{zhang2024navid,zhang2024uninavid,an2023etpnav,intern2025internvlan1,zhang2025navfom,yokoyama2025filmnav,yokoyama2023vlfm,huang2025msgnav,gao2026drivenav,lei2024ieve,krantz2023modiin,yin2025unigoal,deng2026anyimagenav,wang2026memoryexplorer,zhang2025reexplore,yang2025threedmem,li2026himm}, and with agentic harnesses NavGPT-3~\cite{zhou2026navgpt3}, NavHarness~\cite{zhao2026navharness}, and concurrent HarnessVLN~\cite{chen2026harnessvln}, SuperNav~\cite{zhang2026supernav}, and \mip~\cite{zhou2026mip}.
We run NavGPT-3, NavHarness, SuperNav, and \mip from their official implementations with the same VLMs as \model, keeping their original movement interfaces (GT or real; \cref{tab:main_vln}). Other results (*) are published numbers. Details are in \cref{sec:supp_impl}.

\paragraph{Metrics.} We report success rate (SR) and success weighted by path length (SPL)~\cite{anderson2018evaluation}. For GOAT-Bench, we report subtask SR (s-SR), SPL, and episode SR (e-SR). Definitions and additional metrics are in \cref{sec:supp_metrics}.

\subsection{Main Results}
\label{sec:main}
In \cref{tab:main_vln,tab:main_obj}, we compare \model with specialized navigation methods and agentic harnesses on VLN and object navigation tasks.
Across these tasks, \model achieves strong performance with models ranging from open models to frontier VLMs. On R2R-CE, \model reaches 86.0\% SR with \astra, improving over \mip by 7.0 points and surpassing all SuperNav variants. For object search, \qwennine achieves 48.3\% SR on OVON with \model, a huge improvement over \mip. More broadly, \model improves over \mip with every evaluated VLM across benchmarks. Together, these results demonstrate that strong navigation across tasks and models can be achieved with a minimal harness built on shared perception and movement tools, without task-specific design.
We further compare \model with the baselines under their original configurations in \cref{sec:rq_settings}, with detailed results
in \cref{sec:supp_impl}.

Moreover, \cref{tab:iin_goat} shows that the same tools also support image goals and lifelong navigation. On IIN, \model achieves higher SR and SPL than \mip, SuperNav, and NavHarness with both \opusfive and \astra, reaching 86.3\% SR with \astra. On GOAT, it also outperforms \mip, SuperNav, and NavHarness in s-SR, SPL, and e-SR with both navigators, without modules designed specifically for multi-goal navigation. Together, these results support the generalizability of our minimal harness across goal formats and sequential tasks. More results are in \cref{sec:supp_results}.

\begin{table}[t]
\centering
\caption{\textbf{Comparison on Instance-ImageNav and GOAT.} $^*$ denotes published results. Settings are detailed in \cref{sec:supp_set_iin,sec:supp_set_goat}.}
\label{tab:iin_goat}
\begin{subtable}[t]{0.43\columnwidth}
\centering
\footnotesize
\setlength{\tabcolsep}{1.5pt}
\captionsetup{labelfont=bf,textfont=bf}
\renewcommand{\arraystretch}{1.06}
\caption{Instance-ImageNav}
\label{tab:iin}
\begin{tabularx}{\linewidth}{X rr}
\toprule
Method & SR$\uparrow$ & SPL$\uparrow$ \\
\midrule
\multicolumn{3}{l}{\textit{Prior methods}} \\
IEVE$^*$ & 70.2 & 25.2 \\
Mod-IIN$^*$ & 56.1 & 23.3 \\
UniGoal$^*$ & 60.2 & 23.7 \\
AnyImageNav$^*$ & 82.6 & 25.9 \\
\midrule
\multicolumn{3}{l}{\textit{\opusfive}} \\
SuperNav & 43.0 & 12.3 \\
NavHarness & 24.7 & 9.4 \\
\mip & 27.7 & 12.5 \\
\rowcolor{tanhrow}
\textbf{\ours} & \textbf{69.0} & \textbf{26.3} \\
\midrule
\multicolumn{3}{l}{\textit{\astra}} \\
SuperNav & 70.9 & 34.9 \\
NavHarness & 72.3 & 35.8 \\
\mip & 67.3 & 36.0 \\
\rowcolor{tanhrow}
\textbf{\ours} & \textbf{86.3} & \textbf{43.7} \\
\bottomrule
\end{tabularx}
\end{subtable}\hfill
\begin{subtable}[t]{0.55\columnwidth}
\centering
\footnotesize
\setlength{\tabcolsep}{1.5pt}
\captionsetup{labelfont=bf,textfont=bf}
\renewcommand{\arraystretch}{1.06}
\caption{GOAT-Bench}
\label{tab:goat}
\begin{tabularx}{\linewidth}{X rrr}
\toprule
Method & s-SR$\uparrow$ & SPL$\uparrow$ & e-SR$\uparrow$ \\
\midrule
\multicolumn{4}{l}{\textit{Prior methods}} \\
MemExplorer$^*$ & 46.4 & 28.0 & \tbd \\
ReEXplore$^*$ & 59.8 & 42.5 & \tbd \\
3D-Mem$^*$ & 69.1 & 48.9 & \tbd \\
HIMM$^*$ & 72.8 & 56.1 & \tbd \\
\midrule
\multicolumn{4}{l}{\textit{\opusfive}} \\
SuperNav & 46.4 & 19.1 & 8.3 \\
NavHarness & 40.3 & 22.6 & 5.6 \\
\mip & 35.6 & 27.0 & 8.3 \\
\rowcolor{tanhrow}
\textbf{\ours} & \textbf{69.4} & \textbf{49.7} & \textbf{22.2} \\
\midrule
\multicolumn{4}{l}{\textit{\astra}} \\
SuperNav & 62.6 & 30.0 & 16.7 \\
NavHarness & 61.9 & 45.4 & 11.1 \\
\mip & 64.4 & 48.2 & 16.7 \\
\rowcolor{tanhrow}
\textbf{\ours} & \textbf{73.0} & \textbf{54.4} & \textbf{25.0} \\
\bottomrule
\end{tabularx}
\end{subtable}
\end{table}

\subsection{Ablation Study}
\label{sec:ablation}

\begin{figure}[t]
\centering
\includegraphics[width=\linewidth]{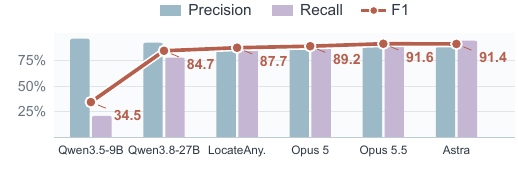}

\caption{\textbf{Comparison of object detection on held-out OVON frames.} Each model receives an RGB frame and an object query.}
\label{fig:tool_reliability}
\end{figure}

\paragraph{Frontier VLMs are strong enough to be their own detectors.}\label{sec:abl_perception}
\model uses \texttt{detect} to find object candidates. Better detection provides richer and more reliable candidates to guide navigation. We therefore evaluate the perception models on held-out OVON frames. As in \cref{fig:tool_reliability}, frontier VLMs achieve around 90 F1 scores, exceeding LocateAnything-3B~\cite{wang2026locateanything}. Among open models, \qwentwoseven demonstrates strong capabilities, whereas \qwennine performs substantially worse due to frequent misses. These support using frontier VLMs themselves for detection and LocateAnything-3B for open models, providing perceptual support without a larger model.

\paragraph{Perception is the bottleneck, not movement.}\label{sec:abl_oracle}
To further investigate how imperfect perception and movement affect navigation, we replace the corresponding functions with ground truth. For perception, it returns annotated goal instances within 5\,m with at least one third pixels visible. For movement, it plans a navmesh path to the target position with \texttt{ShortestPath}.
As shown in \cref{tab:abl_oracle}, ground truth movement produces only marginal improvement, suggesting that current VLMs can already plan effectively with the existing tools. On the other hand, perception has a much larger impact. Using GT perception improves SR by more than 13\% across models. Combining both raises \astra to 86.3\% SR. These results suggest perception is a more impactful bottleneck. However, we also observe object annotation errors in OVON that can penalize correct detections and inflate navigation scores when ground truth uses the same error annotations. We discuss this in \cref{sec:supp_ovon_annotations}.

\begin{table}[t]
\centering
\footnotesize
\setlength{\tabcolsep}{1.8pt}
\renewcommand{\arraystretch}{1.06}

\caption{\textbf{Results with ground-truth tools on HM3D-OVON.}
}
\label{tab:abl_oracle}
\begin{tabular}{@{}p{.17\linewidth}*{8}{>{\centering\arraybackslash}p{\dimexpr.10375\linewidth-2\tabcolsep\relax}}@{}}
\toprule
 & \multicolumn{2}{c}{\qwentwoseven} & \multicolumn{2}{c}{\opusfive} & \multicolumn{2}{c}{\opusfivefive} & \multicolumn{2}{c}{\astra} \\
\cmidrule(lr){2-3}\cmidrule(lr){4-5}\cmidrule(lr){6-7}\cmidrule(lr){8-9}
Setting & SR & SPL & SR & SPL & SR & SPL & SR & SPL \\
\midrule
\rowcolor{tanhrow}
\textbf{\model} & 62.0 & 26.4 & 62.7 & 30.1 & 63.7 & 35.8 & 66.0 & 34.0 \\
+ GT Move. & 62.0 & 31.4 & 64.0 & 31.6 & 64.3 & 38.8 & 64.7 & 36.9 \\
+ GT Perc. & 77.7 & 33.4 & 75.7 & 36.6 & 79.7 & 39.7 & 83.3 & 45.6 \\
+ GT Both & \textbf{81.0} & \textbf{37.6} & \textbf{82.3} & \textbf{41.5} & \textbf{83.3} & \textbf{44.2} & \textbf{86.3} & \textbf{51.5} \\
\bottomrule
\end{tabular}
\end{table}

\begin{table}[t]
\centering

\renewcommand{\arraystretch}{1.03}

\caption{\textbf{Comparison with panoramic observations on R2R-CE.}
\model outperforms NavGPT-3 and \mip in both SR and SPL.
$^*$ denotes published results. Details are in \cref{sec:supp_set_r2r}.
}
\label{tab:pano}
\begin{tabular}{lcrr}
\toprule
\textbf{Method} & \textbf{Move.} & \textbf{SR} & \textbf{SPL} \\
\midrule
\multicolumn{4}{@{}l@{}}{\textit{Prior methods}} \\
ABot-N0$^*$ & Real & 66.4 & 63.9 \\
InstructNav$^*$ & Real & 31.0 & 24.0 \\
SmartWay$^*$ & Real & 44.0 & 35.0 \\
AgenticNav$^*$ & Real & 55.0 & 48.4 \\
HarnessVLN$^*$ & Real & 58.0 & 35.8 \\
\midrule
\multicolumn{4}{@{}l@{}}{\textit{\gptfivesix}} \\
NavGPT-3 & GT & 63.0 & 48.0 \\
\mip & Real & 56.0 & 43.5 \\
\rowcolor{tanhrow}
\textbf{\ours} & Real & \textbf{72.0} & \textbf{54.6} \\
\midrule
\multicolumn{4}{@{}l@{}}{\textit{\astra}} \\
NavGPT-3$^*$ & GT & 83.0 & 69.0 \\
\mip & Real & 80.0 & 63.6 \\
\rowcolor{tanhrow}
\textbf{\ours} & Real & \textbf{86.0} & \textbf{71.1} \\
\bottomrule
\end{tabular}
\end{table}

\paragraph{\model transfers to panoramic observations.}\label{sec:abl_pano}
Several baselines assume panoramic observations at every step, which many robots can provide. We therefore evaluate \model on R2R-CE with four views per step, making \texttt{observe} unnecessary. With both \gptfivesix and \astra, \model outperforms \mip and NavGPT-3, which uses ground-truth movement, and exceeds every prior method in SR, including the trained ABot-N0 (\cref{tab:pano}). Panoramic input helps the weaker model most: SR rises from 59.0 to 72.0 with \gptfivesix, while \astra stays at 86.0 SR and SPL rises from 70.0 to 71.1.

%% file: sec/5_analysis.tex
\section{Analysis}
\label{sec:analysis}

\subsection{How do configurations affect performance?}
\label{sec:rq_settings}
Results above use the official benchmark settings. However, our comparisons show that configuration choices can substantially change navigation performance.
On HM3D v2, \mip~\cite{zhou2026mip} adopts finer heading control with 15$^\circ$ turns and more visual context with a 90$^\circ$ horizontal view camera.
Switching its full configuration to the official setting lowers SR with \astra by 12 points.
Similarly, SuperNav~\cite{zhang2026supernav} scores the final position without requiring an explicit stop, allowing a valid final position to count as success without a correct stopping decision, while official evaluation requires explicitly terminating at the goal.
These differences affect both the harness design and agent behaviors. Detailed settings and comparisons are provided in \cref{sec:supp_rigs}.

Therefore, we additionally compare \model under each baseline's configuration in~\cref{tab:setting_summary}.
On HM3D v2, SR with \astra rises from 86.0\% in the official setting to 91.0\% and 93.0\%, respectively, exceeding both corresponding baselines.
Besides, our panoramic evaluation in~\cref{sec:abl_pano} also shows how broader visual coverage affects performance, suggesting that current frontier VLMs are already capable of using richer visual input and finer-grained control to improve navigation.
These results together demonstrate that our shared harness remains effective across configurations. We therefore recommend reporting results under both official and method-specific settings. Full details and comparisons are provided in \cref{sec:supp_rigs}.

\begin{table}[!tb]
\centering
\footnotesize
\setlength{\tabcolsep}{1.6pt}
\renewcommand{\arraystretch}{1.45}
\newcommand{\settingdelta}[1]{\makebox[\linewidth][r]{\textcolor{black!65}{\scriptsize #1}}}

\caption{\textbf{HM3D v2 under baseline settings.} $\Delta$ is the SR change in percentage points from the official setting for the same method and VLM. Full results are in \cref{sec:supp_rigs}.}
\label{tab:setting_summary}
\begin{tabularx}{\linewidth}{@{}c l *{9}{>{\centering\arraybackslash}X}@{}}
\toprule

 & & \multicolumn{3}{c}{\qwentwoseven} & \multicolumn{3}{c}{\gptfivesix} & \multicolumn{3}{c}{\astra} \\[-3pt]
\cmidrule(lr){3-5}\cmidrule(lr){6-8}\cmidrule(l){9-11}

 & Method & SR & \textcolor{black!65}{\scriptsize$\Delta$} & SPL & SR & \textcolor{black!65}{\scriptsize$\Delta$} & SPL & SR & \textcolor{black!65}{\scriptsize$\Delta$} & SPL \\[-3pt]
\midrule
 & \mip & 68.0 & \settingdelta{+27.0} & 36.9 & \textbf{79.0} & \settingdelta{+30.0} & 35.4 & 90.0 & \settingdelta{+12.0} & \textbf{55.9} \\
\rowcolor{tanhrow}
\cellcolor{white}\multirow{-2}{*}{\rotatebox[origin=c]{90}{\fontsize{6}{7}\selectfont\mip}} & \textbf{\model} & \textbf{75.0} & \settingdelta{+3.0} & \textbf{37.5} & 75.0 & \settingdelta{+2.0} & \textbf{39.7} & \textbf{91.0} & \settingdelta{+5.0} & 47.0 \\
\midrule
 & SuperNav & 64.0 & \settingdelta{+6.0} & 22.1 & 77.0 & \settingdelta{+3.0} & 28.7 & 82.0 & \settingdelta{+7.0} & 37.2 \\
\rowcolor{tanhrow}
\cellcolor{white}\multirow{-2}{*}{\rotatebox[origin=c]{90}{\fontsize{6}{7}\selectfont SuperNav}} & \textbf{\model} & \textbf{81.0} & \settingdelta{+9.0} & \textbf{37.9} & \textbf{82.0} & \settingdelta{+9.0} & \textbf{42.1} & \textbf{93.0} & \settingdelta{+7.0} & \textbf{51.3} \\
\bottomrule
\end{tabularx}
\end{table}

\begin{figure}[t]
\centering
\includegraphics[width=0.95\linewidth]{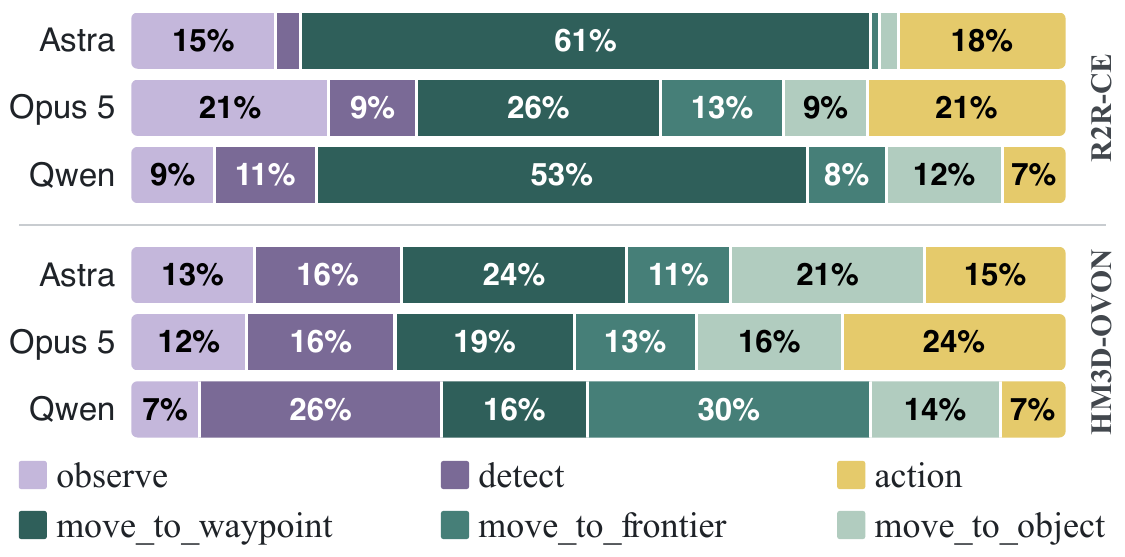}
\caption{\textbf{Statistics of tool usage} for \textcolor{toolper}{perception tools}, \textcolor{toolmov}{movement tools}, and \textcolor{toolpri}{primitive actions}. Qwen denotes \qwennine here.
}
\label{fig:usage}
\end{figure}

\begin{figure*}[!t]
\centering
\includegraphics[width=\textwidth]{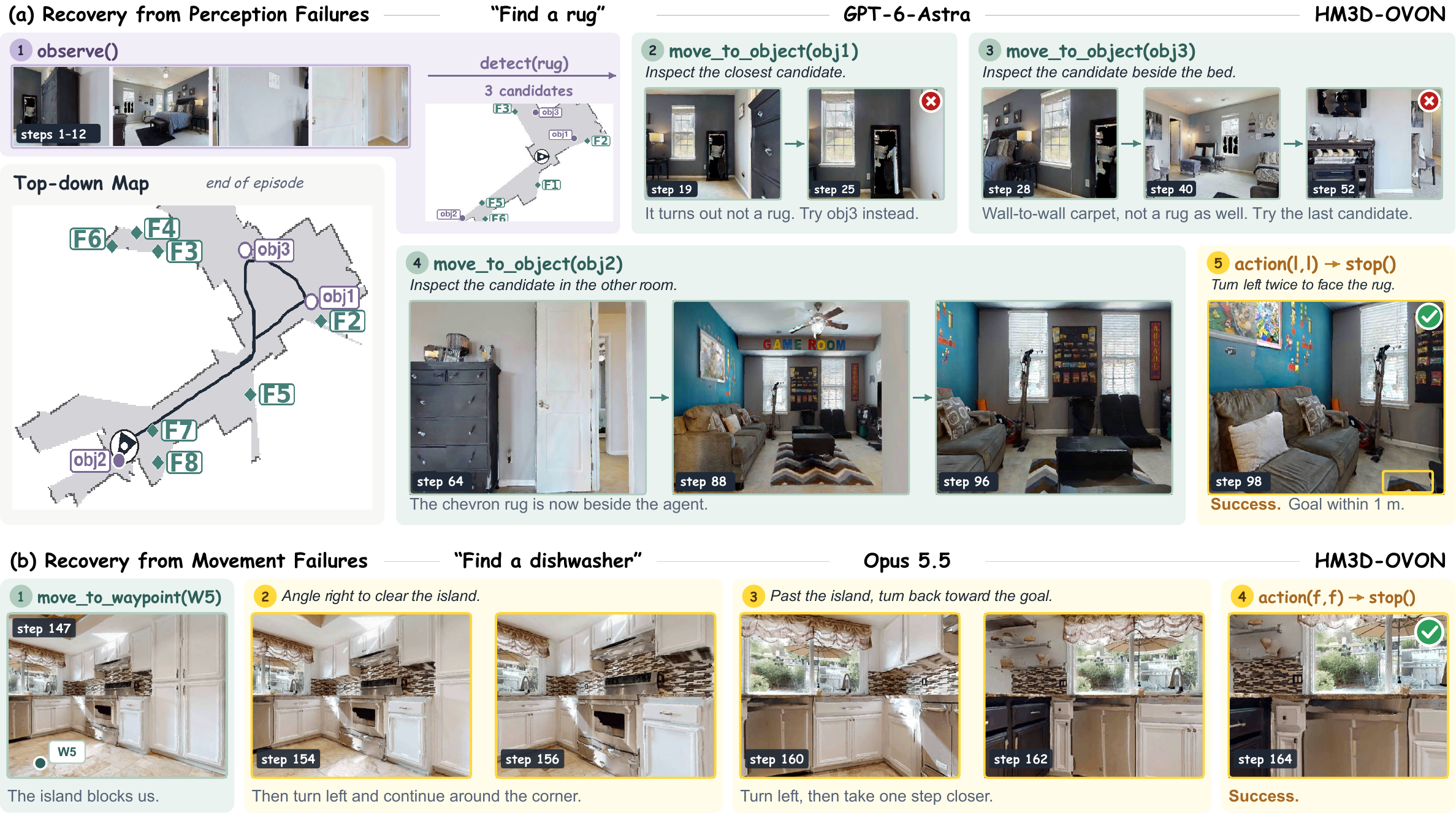}
\caption{\textbf{Examples of agent cooperation with imperfect tools.} (a) The agent inspects and rejects two false detections before reaching the rug. (b) After waypoint movement is blocked, the agent uses primitive actions to detour around the kitchen island and reach the dishwasher.}
\label{fig:cases}
\end{figure*}

\subsection{How does tool use vary by task and model?}
\label{sec:rq_tools}
\label{sec:rq_absorb}
Different navigation tasks may rely on certain tools in different ways. For example, following a long route requires repeated movement decisions, while object search additionally calls for exploration and object detection.
Therefore, we report the distribution of tool calls in \cref{fig:usage}.
Among all tools, \texttt{move\_to\_waypoint} dominates on R2R-CE, whereas OVON involves more perception and frontier exploration. These indicate that \textbf{current agents are capable of adapting tool choices}.

Model capability also affects tool use. Across models of increasing capability, from \qwennine to \astra, OVON tool use shifts from frontier exploration toward nearby waypoint movement, suggesting a preference for incremental planning over longer moves into uncertain regions.
The share of \texttt{detect} calls also decreases, suggesting that \textbf{stronger models increasingly handle object recognition within their own navigation decisions}.
Beyond directly issuing primitive actions, movement tools let the agent select a target while the harness handles path planning and execution. These tools consistently account for a larger share of calls than direct action chunks across tasks and models, highlighting \textbf{their value as a navigation control interface even for stronger VLMs}. Additional statistics and subset comparisons are provided in \cref{sec:supp_tool_use,sec:supp_tool_selection}.

\begin{table}[!tb]
\centering
\footnotesize
\setlength{\tabcolsep}{2pt}
\renewcommand{\arraystretch}{1.15}

\caption{\textbf{Results of integrating additional components on R2R-CE and OVON.}
Extra components can benefit specific models and settings, while
\model achieves best overall performance.}
\label{tab:rq_aids}
\begin{tabularx}{\linewidth}{@{}c l *{6}{>{\centering\arraybackslash}X}}
\toprule
 & & \multicolumn{2}{c}{\opusfive} & \multicolumn{2}{c}{\opusfivefive} & \multicolumn{2}{c}{\astra} \\
\cmidrule(lr){3-4}\cmidrule(lr){5-6}\cmidrule(l){7-8}
 & Component & SR & SPL & SR & SPL & SR & SPL \\
\midrule
\rowcolor{tanhrow}
\cellcolor{white}\multirow{5}{*}{\rotatebox[origin=c]{90}{\scriptsize R2R-CE}} & \textbf{\model} & \textbf{67.0} & \underline{47.9} & \textbf{77.0} & \textbf{62.5} & \textbf{86.0} & \textbf{70.0} \\
 & + Stop Checker & \underline{61.0} & 41.3 & \underline{75.0} & 57.3 & 81.0 & 68.4 \\
 & + Backtrack & \underline{61.0} & \textbf{49.0} & 69.0 & 56.0 & 80.0 & 64.3 \\
 & + Movement Monitor & 59.0 & 47.3 & 70.0 & \underline{58.9} & \underline{84.0} & 68.9 \\
 & + Tool-Call Voting & 59.0 & 42.3 & 68.0 & 57.1 & 83.0 & \underline{69.3} \\
\midrule
\rowcolor{tanhrow}
\cellcolor{white}\multirow{5}{*}{\rotatebox[origin=c]{90}{\scriptsize OVON}} & \textbf{\model} & \textbf{62.7} & 30.1 & \textbf{63.7} & 35.8 & \textbf{66.0} & \textbf{34.0} \\
 & + Stop Checker & 60.3 & 27.5 & \textbf{63.7} & \textbf{37.2} & 62.0 & 31.9 \\
 & + Backtrack & 59.7 & 29.4 & 61.7 & 35.4 & \underline{65.3} & \underline{32.6} \\
 & + Movement Monitor & \underline{62.3} & \textbf{32.9} & 58.3 & \underline{36.7} & \textbf{66.0} & \textbf{34.0} \\
 & + Tool-Call Voting & 60.0 & \underline{30.5} & \underline{62.0} & 35.9 & 62.3 & 31.9 \\
\bottomrule
\end{tabularx}
\end{table}

\subsection{Do additional components help?}
\label{sec:rq_extra_tools}
Agentic navigation harnesses~\cite{chen2026harnessvln,zhao2026navharness} often introduce specialized modules to provide additional guidance. To figure out whether these improve \model, we integrate several components separately.
The \texttt{stop\_checker} reviews the whole trajectory to verify goal completion before stopping, and \texttt{movement\_monitor} checks whether movement reaches the selected target. The \texttt{backtrack} offers to return to an earlier place on its previous path. Finally, the \texttt{tool\_call\_voting} selects each tool call by majority vote over three sampled decisions.
As shown in \cref{tab:rq_aids}, all four reduce SR on R2R-CE, and only \texttt{backtrack} with \opusfive raises SPL.
On OVON, we likewise observe no improvement in SR, with SPL gains limited to cases such as \texttt{movement\_monitor} with \opusfive and \texttt{stop\_checker} with \opusfivefive.
These results suggest that \textbf{extra modules can help in specific settings but do not yield consistent gains}, supporting the minimal shared design of \model. Additional designs and results are provided in \cref{sec:supp_aids}.

\begin{figure*}[!t]
\centering
\includegraphics[width=0.95\textwidth]{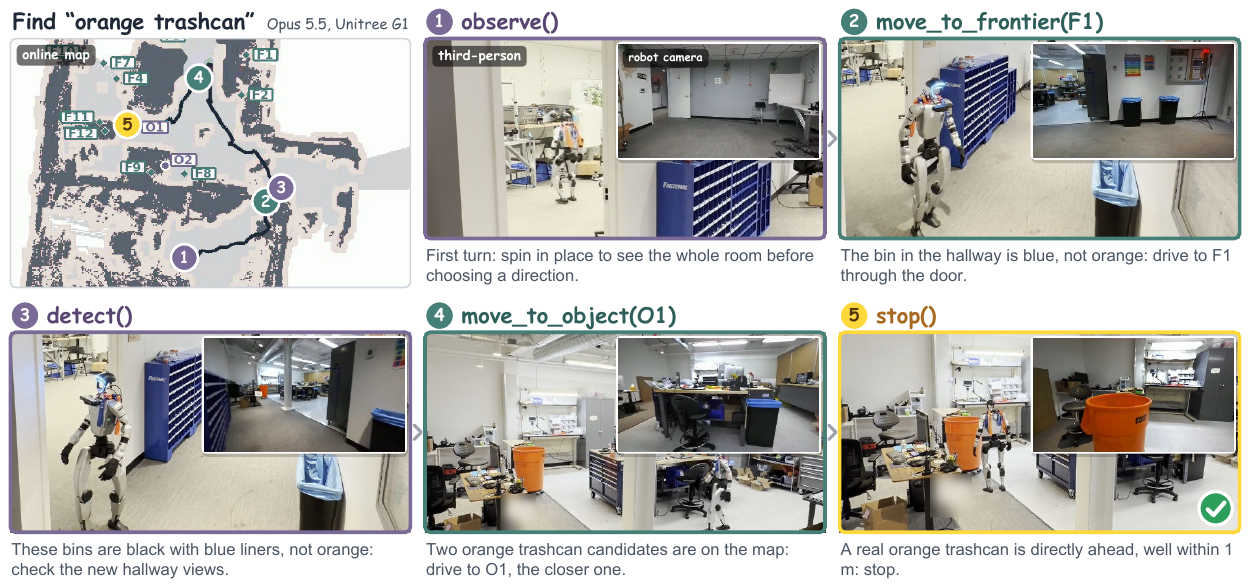}
\caption{\textbf{Deployment of \model on real-world scenarios.} With \opusfivefive, the agent finds an orange trashcan on a Unitree G1 using the same perception and movement interface as in simulation.}
\label{fig:real}
\end{figure*}

\subsection{Could agent work with inaccurate tools?}
\label{sec:rq_recovery}
In \model, the agent verifies each tool outcome against its own observations and adjusts when it fails.
Currently, our perception and movement tools are not perfect, and errors can occur even with strong models, which is especially relevant to real-world deployment, where sensing and execution are also imperfect.
Therefore, reliable navigation requires agents to work effectively with imperfect tools.

In \cref{fig:cases}(a), the agent rejects two false rug detections after inspecting the candidates and reaches the correct rug. In \cref{fig:cases}(b), \opusfivefive uses primitive actions to detour around a kitchen island after waypoint movement is blocked, then adjusts its position to reach the dishwasher. Although~\cref{sec:abl_oracle} shows that tools errors still limit navigation performance, these cases demonstrate the agent's ability to \textbf{verify tool outcomes and adjust behaviors to recover from perception and movement errors}.

\begin{figure}[t]
\centering
\includegraphics[width=0.85\linewidth]{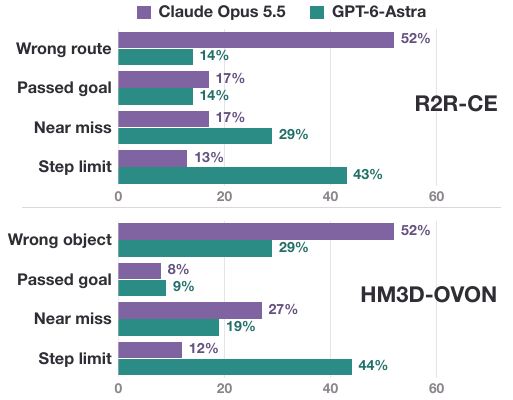}
\caption{\textbf{Failure types} of \opusfivefive and \astra on R2R-CE and HM3D-OVON, as shares of each model's failures.}
\label{fig:failures}
\end{figure}

\subsection{Where do the remaining failures come from?}
\label{sec:rq_failures}
Given the strong performance of \astra and \opusfivefive, we examine their remaining failures in \cref{fig:failures}. On R2R-CE, wrong routes account for over half of \opusfivefive's failures, whereas step budget exhaustion is the largest category for \astra. On OVON, after excluding stops at correct but unannotated goal objects, stopping at wrong objects accounts for 52\% of \opusfivefive's failures, while \astra again most often exhausts the step budget at 44\%. These different patterns highlight \textbf{remaining challenges in goal recognition and deciding how to reach them within budget}, encouraging the development of stronger object detection and effective planning.
More analysis is in \cref{sec:supp_failure_types}.

\subsection{Can \model transfer to a real robot?}
\label{sec:real}
Beyond simulation, we deploy \model on a Unitree G1 robot with \opusfivefive, retaining the same harness and interface. In \cref{fig:real}, tasked with finding an orange trashcan, the agent first checks its surroundings, rejects bins of the wrong color, and continues exploring. Once \texttt{detect} identifies orange trashcan candidates, the agent approaches the closer one, confirms the target in its camera view, and stops beside it.
This case illustrates how \model transfers to a physical robot, using observations to guide exploration and verify the goal, supporting the effectiveness of our minimal harness in real-world navigation. More examples and setup details are provided in \cref{sec:supp_real}.

%% file: sec/6_conclusion.tex
\section{Conclusion}
We presented \model, a minimal task-agnostic harness for agentic navigation that uses only perception and movement tools, without additional training or task-specific design.
It performs strongly across four task families under official settings with both small open models and frontier VLMs, and extends to panoramic views, baseline settings, and a real robot.
Our analysis shows that evaluation configurations can shift success rates by 12 points, that additional components do not yield consistent gains, and that even frontier models prefer movement tools over primitive actions.
Perception remains the main bottleneck for object search, and step-limit failures point to exploration efficiency as another challenge, suggesting future gains lie in stronger perception and VLMs, not more complex harnesses.

%% file: sec/X_suppl.tex
\input{tables/appendix/supp_prompt}

\input{sec/appendix/08_implementation}
\input{sec/appendix/09_tool_use}

\input{sec/appendix/10_tool_selection}
\input{sec/appendix/11_additional_components}
\input{sec/appendix/12_detection_examples}
\input{sec/appendix/13_detailed_results}

\input{sec/appendix/14_annotation_errors}
\input{sec/appendix/15_failure_analysis}
\input{sec/appendix/16_real_robot}
\input{sec/appendix/17_case_studies}

%% file: tables/appendix/supp_prompt.tex
\begin{table*}[!t]
\centering

\caption{\textbf{Shared prompt template of \model.} The same task-agnostic prompt structure is shared across all navigation tasks.}
\label{tab:supp_prompt}
\includegraphics[width=\textwidth]{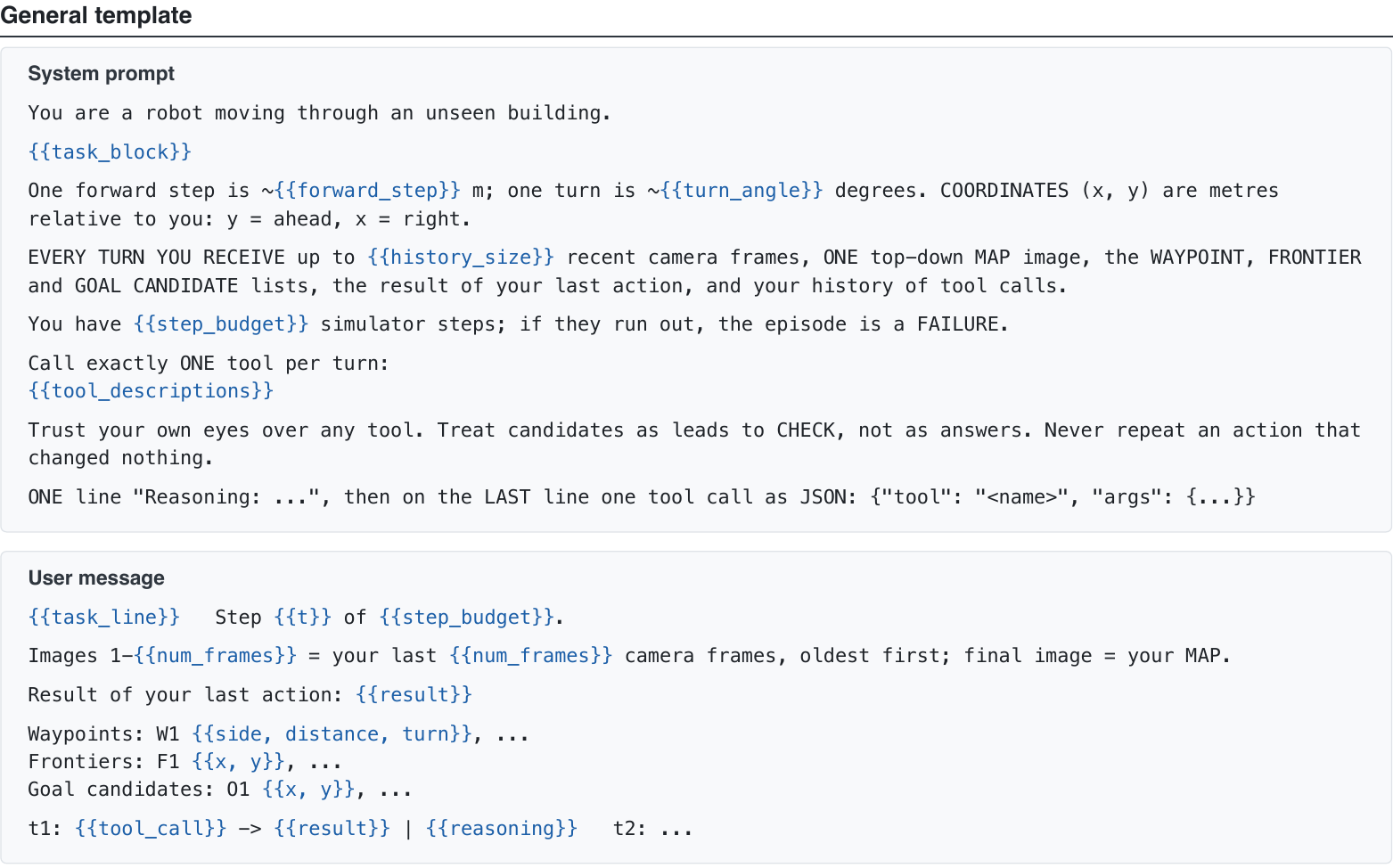}
\end{table*}

%% file: sec/appendix/08_implementation.tex
\section{Implementation Details}
\label{sec:supp_impl}
In this section, we describe the shared tools, prompt template, baseline implementations, and evaluation protocols.

\input{tables/appendix/supp_tool_prompts}

\subsection{Tool Mechanism}
\label{sec:supp_tools}
In~\cref{tab:tools}, we provided an illustration of the tool set \model uses. Here, we give implementation details that the main paper does not cover. At each decision, the navigator receives the eight most recent front-camera frames, one per simulator step, together with the map. Each tool description states its step cost, and each tool result reports the steps used by the call and the remaining budget.

\paragraph{\textcolor{toolper}{\textbf{Perception Tools.}}}\mbox{}\\*

\noindent\textcolor{toolper}{\texttt{observe()}.} The agent executes multiple consecutive left turns to finish a full circle. Specifically, 24 turns on R2R-CE and GOAT-Bench, where the basic turn angle is 15 degree, and 12 turns on the other benchmarks, where the basic turn angle is 30 degree. The map is updated after each turn, so the frame history afterward consists of the last eight frames of the rotation by default. The panorama is rendered at the final pose as a $2{\times}2$ grid of the front, right, back, and left views, with waypoint candidates drawn as numbered circles, and is included only in the next decision.

\noindent\textcolor{toolper}{\texttt{detect(obj)}.} By design, the tool searches all past front-camera frames rather than the \texttt{observe} panorama. In practice, to speed up detection, it searches stored keyframes.
A keyframe is stored whenever the agent has moved at least 0.4\,m or turned at least 45$^\circ$ since the previous keyframe, and the current frame is always searched. Since a forward step moves 0.25\,m and a turn rotates 15$^\circ$ or 30$^\circ$, the skipped frames largely overlap with a stored keyframe, so the keyframes still cover the visited views well while making detection much faster.
Frontier VLMs receive each view in a separate call, without the navigation history or reasoning. The detection prompt names the target and lists the other categories among the indoor object category.
Each box is placed on the map using the median depth of a $7{\times}7$ patch at its center and accepted between 0.15 and 10\,m. On the image-goal tasks, the goal image is also available for frontier VLM inputs. Candidates with the same object name within 1\,m are merged and IDs are never reused.

\input{tables/appendix/supp_task_instructions}

\paragraph{\textcolor{toolmov}{\textbf{Movement Tools.}}}\mbox{}\\*
\noindent All movement tools share one occupancy map with 5\,cm cells, covering $24{\times}24$\,m around the start position while keeping extending. After every simulator step, the current depth frame is fused up to 10\,m, returns 0.12 to 1.60\,m above the floor mark obstacles, and cells before the first obstacle are marked free. On RxR-CE, the agent maintains the map of multiple floors and the map changes when the height is changed by more than 1.5\,m.

\noindent\textcolor{toolmov}{\texttt{move\_to\_waypoint(id)}.} Waypoint candidates are computed at every decision from the recent RGB-D views, rendered at the agent's position. Each waypoint is listed with its offset ahead and to the side, its distance, and the required turn, and in-view waypoints are also drawn on the current frame. After turning, the tool moves forward in steps and ends on arrival, at the first blocked step, or after 40 steps. The turn is executed as the nearest whole number of turn actions.

\noindent\textcolor{toolmov}{\texttt{move\_to\_frontier(id)}.} Frontier cells are free cells adjacent to unknown cells. These cells are grouped into 8-connected clusters. The clusters smaller than 9 cells (0.45\,m) are discarded and each remaining cluster is represented by the cell nearest its mean.
Up to 12 frontiers are listed, numbered from nearest to farthest. A* searches over states whose transitions are the agent's forward and turn actions, each with unit cost, so the route minimizes simulator steps.
Obstacles are inflated by the body radius, and unknown cells are traversable. When a forward step does not change the agent's position, the cell it tried to enter becomes a persistent obstacle and that transition is forbidden before replanning. A leg ends within 0.40\,m of the target, when the route is completed or no path remains, or after $60$ steps.

\noindent\textcolor{toolmov}{\texttt{move\_to\_object(id)}.} The approach position is the nearest observed free cell outside the inflated obstacles, within 1.5\,m of the projected detection and on the agent's side of it. It is recomputed on the current map before every replan, and the leg follows the same ending rules. After the leg, the candidate is marked as visited.

\paragraph{\textcolor{toolpri}{\textbf{Primitive Actions.}}}\mbox{}\\*
\noindent\textcolor{toolpri}{\texttt{action(a,\ldots)}.} Each action is a forward step or a turn by the benchmark length or angle, and up to 50 actions are accepted per call. Execution stops at the first blocked forward step, which is added to the map, and the result lists the executed and skipped actions. Frames from the executed steps enter the frame history.

\noindent\textcolor{toolpri}{\texttt{stop()}.} The agent decides when to stop, and reaching a movement target does not end the episode or subgoal.

\subsection{Prompt Template}
\label{sec:supp_prompt}
We use a task-agnostic prompt template for all navigation tasks, shown in \cref{tab:supp_prompt}. The shared system prompt structure specifies the tool interface and format, while the user message supplies the current observations, map, candidate lists, and interaction history at each decision. The tool descriptions are listed in \cref{tab:supp_tool_prompts}.

Moreover,~\cref{tab:supp_task_instructions} shows how these instructions express a route to follow, an object category to find, a goal shown in an image, or a sequence of subtasks. The remaining placeholders specify the benchmark configuration and current state, such as the forward step length, turn angle, number of observation frames, and remaining budget.

\subsection{Baselines}
\label{sec:supp_baselines}

We first list the baselines reported for each task and identify the sources of their published results, marked with $^*$ in our tables. We then describe the implementations and evaluation adaptations used for the agentic harnesses and the Action Chunk baseline. Benchmark-specific protocols are detailed in the following subsections.

\paragraph{\textbf{Instruction following.}} We report NaVid~\cite{zhang2024navid}, Uni-NaVid~\cite{zhang2024uninavid}, ETPNav~\cite{an2023etpnav}, InternVLA-N1~\cite{intern2025internvlan1}, and NavFoM~\cite{zhang2025navfom} on R2R-CE and RxR-CE. Their results are taken from HarnessVLN~\cite{chen2026harnessvln}. The panoramic comparison on R2R-CE additionally includes ABot-N0~\cite{chu2026abotn0}, InstructNav~\cite{long2024instructnav}, SmartWay~\cite{shi2025smartway}, and AgenticNav~\cite{li2026agenticnav}, with results from the same source.

\paragraph{\textbf{Object-goal navigation.}} We report Uni-NaVid~\cite{zhang2024uninavid}, FiLM-Nav~\cite{yokoyama2025filmnav}, VLFM~\cite{yokoyama2023vlfm}, MSGNav~\cite{huang2025msgnav}, and DRIVE-Nav~\cite{gao2026drivenav} on HM3D ObjectNav v2 and HM3D-OVON. Their results are taken from HarnessVLN~\cite{chen2026harnessvln}.

\paragraph{\textbf{Image-goal navigation.}} We report IEVE~\cite{lei2024ieve}, Mod-IIN~\cite{krantz2023modiin}, UniGoal~\cite{yin2025unigoal}, and AnyImageNav~\cite{deng2026anyimagenav} on Instance-ImageNav. IEVE and Mod-IIN results are taken from IEVE, while UniGoal and AnyImageNav results are from their own paper.

\paragraph{\textbf{Multi-goal navigation.}} We report MemoryExplorer~\cite{wang2026memoryexplorer} as MemExplorer in our tables, ReEXplore~\cite{zhang2025reexplore}, 3D-Mem~\cite{yang2025threedmem}, and HIMM~\cite{li2026himm} on GOAT-Bench. Their results on the 278-subtask subset are taken from NavHarness~\cite{zhao2026navharness}.

\paragraph{\textbf{HarnessVLN~\cite{chen2026harnessvln}.}} We did not find available official implementation during our experiments, so we report the published results from their paper for instruction following and object-goal navigation, respectively.

\paragraph{\textbf{NavHarness~\cite{zhao2026navharness}.}} We adopt its official implementation\footnote{\raggedright\url{https://github.com/billzhao1030/NavHarness}}, retaining its SLAM-based localization and memory across successive goals. Its original configuration uses a $512^2$ camera with a 90$^\circ$ horizontal field of view and 15$^\circ$ turns. The main GOAT-Bench comparison uses the official camera and body while preserving the original action space. Results in its original configuration and adaptation are detailed later.

\paragraph{\textbf{NavGPT-3~\cite{zhou2026navgpt3}.}} We use the official implementation\footnote{\raggedright\url{https://github.com/metacognitionai/NavGPT-3}} with its environment service, planner, and \texttt{tools/opus/no\_vla} configuration. This disables its optional learned navigation policy but retains motion along the ground-truth navmesh. The panoramic R2R-CE result with \astra is taken from the paper, while the remaining results are from our runs.

Its original setting provides 512\,px views, a free panorama after each move, 15$^\circ$ turns, and a 500-step budget. For the single-view comparisons in \cref{tab:main_vln,tab:main_obj}, we charge explicit panoramic observations as in-place rotations and update the prompts accordingly.
We use 256\,px views on the instruction-following benchmarks and the official forward camera on HM3D-OVON. An observation costs 24 steps on R2R-CE and 12 steps for four 120$^\circ$ views on the object-goal benchmarks.
Free turns and the four views returned by \texttt{navigate\_relative} are retained. Other deployment changes concern only the GPU index and model identifier.
We rerun the episodes terminated by API errors until they finish, whereas the original implementation excludes them. Benchmark-specific configurations are detailed below.

\paragraph{\textbf{SuperNav~\cite{zhang2026supernav}.}} We run the official implementation\footnote{\raggedright\url{https://github.com/zju3dv/SuperNav}} and Habitat-GS\footnote{\raggedright\url{https://github.com/zju3dv/habitat-gs}}. We retain the agent, tools, Habitat bridge, and front-only \texttt{*-front} Skills. Its executor uses ground-truth geometry. It back-projects a selected target using depth, snaps it to the navmesh, and follows a geodesic path.

We account for movement using the execution trace and enforce the benchmark's step budget. Each forward action costs one step. Each 10$^\circ$ turn costs one third of a 30$^\circ$ turn or two thirds of a 15$^\circ$ turn.
We also require the agent to close its session within the budget, treating this as an explicit stop.
The original paper scores the final position without requiring a stop.
The prompts, Skills, tools, and executor are otherwise unchanged.

\paragraph{\textbf{\mip~\cite{zhou2026mip}.}} We use the official mini-swe-agent runner\footnote{\raggedright\url{https://github.com/jianzhou0420/MIP}}, retaining its prompts and tools.
Its default interface offers a forward observation through \texttt{observe()}.
The agent receives the interaction history, including images, without a map, detector, or separate memory module. Its WAYPOINT variant instead returns four views with up to five reachable candidates from a depth-only waypoint predictor, and \texttt{goto(k)} moves to the selected candidate. We use this variant in the panoramic comparison in \cref{tab:pano}.
Moreover, we retain the original limits of 200 turns and 2400\,s per episode. API throttling waits do not count toward the time limit.
Navigator models use the same serving settings as in \model. We describe the benchmark-specific configurations below.

\input{tables/appendix/supp_bench}

On \emph{R2R-CE} and \emph{RxR-CE}, we run the official \mip runner with its original task briefing under each benchmark's official configuration. For R2R-CE, only the frame size differs from its paper, at 256\,px rather than 512\,px. For RxR-CE, its paper uses a different configuration with a $512^2$ camera, a 90$^\circ$ horizontal field of view, a camera height of 1.25\,m, 15$^\circ$ turns, and wall sliding. \Cref{tab:supp_miprig} compares both methods under \mip's original configuration on R2R-CE. The panoramic results in \cref{tab:pano} use its WAYPOINT variant with four-view observations.

On \emph{HM3D ObjectNav v2}, \mip's paper uses a VLN-CE-style configuration with a $512^2$ camera, a 90$^\circ$ horizontal field of view, a camera height of 1.25\,m, and 15$^\circ$ turns. The agent is 1.5\,m tall with a radius of 0.1\,m, and wall sliding is enabled. We use the official ObjectNav sensor configuration in \cref{tab:main_obj} and compare both methods under \mip's original configuration on the same episodes in \cref{tab:setting_summary}. Our reruns under that configuration closely reproduce its published results: 90 versus 91 for \astra.
While on \emph{HM3D-OVON}, we connect the same runner to our environment and fixed episode set. The only prompt change specifies the 30$^\circ$ turn angle.

On \emph{Instance-ImageNav and GOAT-Bench}, we use the official camera configuration and state 1\,m success criterion in the prompt. To fit within the API models' context limits, we retain the most recent 40 history images and always preserve the goal image. Qwen models retain the full history.

\paragraph{\textbf{Action Chunk.}} This baseline removes the map, detector, and target-directed movement tools, leaving the VLM to navigate directly through chunks of primitive actions.

\subsection{Benchmark Settings}
\label{sec:supp_bench}

\input{tables/appendix/supp_set_r2r}

In~\cref{tab:supp_bench}, we summarize the configurations we use, including sensors, episode sets, success criteria, and action budgets. We use the official camera and motion settings of each benchmark. In practice, on HM3D-OVON, we use the HM3D ObjectNav camera and body, while the Stretch configuration is evaluated in \cref{sec:supp_rigs}. On GOAT-Bench, we adopt NavHarness's 15$^\circ$ turns.
Success requires an explicit stop, and exhausting the action budget counts as failure. Following \mip, we use a 1\,m success threshold on HM3D ObjectNav v2 and Instance-ImageNav for \model and the rerun baselines, rather than the official 0.1\,m threshold. Rows marked with $^*$ in the main tables are published results under their own protocols.

To be more specific, we report the configuration difference in each benchmark in~\cref{tab:supp_set_r2r,tab:supp_set_rxr,tab:supp_set_hm3d,tab:supp_set_ovon,tab:supp_set_iin,tab:supp_set_goat}, to distinguish benchmark defaults from baseline configurations and document the settings used in our comparisons.
The following subsections give the benchmark-specific details, with comparisons under alternative configurations in \cref{sec:supp_rigs}.
In these tables, \emph{official} denotes benchmark defaults, while baseline columns show original or adapted configurations, as specified in the captions. \emph{Height} is camera height, \emph{Body} gives agent height and radius, and \emph{Motion} distinguishes simulator actions from ground-truth navmesh paths.

Qwen models use vLLM with temperature 1.0, top-$p$ 0.95, top-$k$ 20, seed 84, and thinking enabled. API runs use provider-side sampling and are nondeterministic. \astra and \gptfivesix use high reasoning effort, while \opusfive and \opusfivefive use adaptive thinking with default effort. Navigation calls allow up to 32,768 output tokens, and \texttt{detect} calls use default reasoning settings. \mip uses the same reasoning settings in the main comparisons and provider defaults in its original configuration.

\input{tables/appendix/supp_set_rxr}

\subsection{R2R-CE}
\label{sec:supp_set_r2r}
R2R-CE~\cite{krantz2020vlnce} transfers Room-to-Room instructions~\cite{anderson2017r2r} in Matterport3D scenes~\cite{chang2017matterport} to continuous environments. We follow the VLN-CE default configuration: a $256\times256$ forward camera with a 90$^\circ$ horizontal field of view at 1.25\,m, 15$^\circ$ turns, and wall sliding. Success requires an explicit stop within 3\,m of the instruction endpoint, with a 500 step budget. We adopt OpenNav's 100 val-unseen episodes~\cite{qiao2024opennav}, including their specified initial headings. This \emph{rand100} subset is also used by subsequent zero-shot methods. \cref{tab:supp_set_r2r} summarizes the benchmark and baseline configurations.

For the main comparison, \mip uses its official runner with the benchmark camera. Its original configuration differs only in image resolution, using $512\times512$ views; we compare both methods under that configuration in \cref{tab:supp_miprig}. NavGPT-3 uses its single-view variant with $256\times256$ observations and charges 24 steps for an explicit panorama, while movement calls still return four views. SuperNav uses the official camera and its front-only Skills. NavGPT-3 and SuperNav retain ground-truth navmesh motion. For the panoramic comparison in \cref{tab:pano}, \model receives four views at every step, so \texttt{observe} is not needed, while \mip uses its waypoint variant and NavGPT-3 its original panoramic interface.

\subsection{RxR-CE}
\label{sec:supp_set_rxr}
RxR-CE~\cite{ku2020rxr,krantz2020vlnce} contains longer instructions than R2R-CE and often spans multiple floors. Its default configuration uses a $640{\times}480$ forward camera with a 79$^\circ$ horizontal field of view at 0.88\,m, 30$^\circ$ turns, and no wall sliding (\cref{tab:supp_set_rxr}).
Success requires an explicit stop within 3\,m of the endpoint, with a 500 step budget. We evaluate \model, \mip, SuperNav, and NavGPT-3 on the same 100 val-unseen episodes released by \mip across 10 scenes.

\mip uses the default benchmark configuration in the main comparison, with the prompt's turn angle changed to 30$^\circ$. Its original configuration instead uses a $512\times512$ camera with a 90$^\circ$ horizontal field of view at 1.25\,m, 15$^\circ$ turns, and wall sliding.
SuperNav uses the official RxR-CE camera and its front-only Skills with the same instruction-following adaptation as on R2R-CE.
NavGPT-3 retains its own camera height of 1.25\,m, 90$^\circ$ horizontal field of view, 15$^\circ$ turns, and wall sliding.
Its single-view variant uses $256\times256$ views and charges 24 steps for a panorama.

Both SuperNav and NavGPT-3 retain ground-truth navmesh motion.
The published baselines use the full val-unseen split.

\input{tables/appendix/supp_set_hm3d}
\input{tables/appendix/supp_set_ovon}

\subsection{Object-goal Navigation}
\label{sec:supp_set_objnav}

\paragraph{HM3D ObjectNav v2}
\label{sec:supp_set_hm3d}
We follow the 2023 Habitat ObjectNav challenge configuration on HM3D-Semantics v0.2 scenes~\cite{yadav2023hm3dsem} and evaluate on the 100 validation episodes used by \mip~\cite{zhou2026mip}. \Cref{tab:supp_set_hm3d} compares the benchmark and baseline configurations.
The \mip and SuperNav reruns use the official camera. Published baselines use the full validation split.

\paragraph{HM3D-OVON}
\label{sec:supp_set_ovon}
We randomly sample 300 val-unseen episodes and keep this set fixed across methods. Our main evaluation uses the HM3D ObjectNav camera and body, while the released configuration uses the Stretch embodiment (\cref{tab:supp_set_ovon}).
All rerun baselines use the main camera. Published baselines use the full 3,000-episode validation split and the official success criterion.

\input{tables/appendix/supp_set_iin}

\subsection{Instance-ImageNav}
\label{sec:supp_set_iin}
Instance-ImageNav~\cite{krantz2022iin} specifies the target with an independently captured photo. We randomly sample 300 HM3D validation episodes and use the official camera with a 1\,m goal viewpoint threshold. \cref{tab:supp_set_iin} summarizes the configurations.
For SuperNav, we provide the goal image in its global task prompt. For NavHarness, we represent each episode as a GOAT-Bench episode with one image subtask, retaining its harness, SLAM-based localization, and limit of 200 agent turns.
Published baselines use the full val. split.

\input{tables/appendix/supp_set_goat}

\input{tables/appendix/supp_miprig}

\input{tables/appendix/supp_supernavrig}

\input{tables/appendix/supp_stretchrig}

\input{tables/appendix/supp_mip_hm3d}

\subsection{GOAT-Bench}
\label{sec:supp_set_goat}
Following 3D-Mem and NavHarness, we use 278 subtasks from the 36 val-unseen scenes. Our comparison uses the official camera and body with NavHarness's 15$^\circ$ action space. Category, language, and image goals follow their original order. \model retains its map, tool-call history, and candidate records across subtasks, resetting them between episodes. At the start of each subtask, one history entry announces the new subtask.
SuperNav starts a new session for each subtask from the previous subtask's final poses.

\subsection{Comparison in Each Baseline's Own Setting}
\label{sec:supp_rigs}
We evaluate \model under alternative camera and agent configurations while retaining its tools and prompts. Both \opusfive and \opusfivefive use adaptive thinking throughout these comparisons. Each table isolates one configuration and compares methods on the same episode lists. These results complement the main comparisons and support the configuration analysis in \cref{sec:rq_settings}.

We compare \model with \mip on R2R-CE under its original configuration. In~\cref{tab:supp_miprig}, \model improves both SR and SPL with four of the six navigators. \cref{tab:supp_mip_hm3d} reports the same comparison on HM3D v2. For these \mip runs, other API reasoning settings follow provider defaults, and we retain the most recent 90 images to respect the provider's 100-image limit.
Next, we compare \model with SuperNav on HM3D ObjectNav v2 under its original configuration as well in~\cref{tab:supp_supernavrig}. \model achieves higher SR with five of the six navigators and ties with \opusfivefive, while improving SPL with all six.
Also, we compare \model with \mip on HM3D-OVON under the Stretch configuration. In~\cref{tab:supp_stretchrig}, \model achieves higher SR with every navigator. SPL also improves with five navigators, only lower for \astra.
In addition, we compare \model with NavHarness on GOAT-Bench under its original configuration (\cref{tab:supp_navharnessrig}). \model improves both s-SR and SPL with most navigators.
Together, these comparisons show that \model remains effective across evaluation configurations with the same minimal tool set and prompting framework.

\input{tables/appendix/supp_navharnessrig}

\subsection{Evaluation Metrics}
\label{sec:supp_metrics}
We use the following metrics to describe task completion, path quality, and interaction cost.

\paragraph{Success and efficiency.} SR is the fraction of successful episodes. SPL~\cite{anderson2018evaluation} weights each episode's success by the shortest-path distance divided by the larger of that distance and the executed path length, then averages across episodes. SoftSPL replaces binary success with progress toward the goal, while retaining the path-efficiency weighting.
On GOAT-Bench, s-SR and SPL are averaged over subtasks, and e-SR measures the fraction of episodes in which every subtask succeeds. We also report s-SR separately for category, language, and image goals.

\paragraph{Trajectory quality.} Trajectory length (TL) measures the distance traveled in meters. Navigation error (NE) measures the final distance to the instruction endpoint, while distance to goal (DTG) measures the remaining distance to an eligible goal location under the benchmark's evaluator. Oracle success rate (OSR) measures whether the trajectory ever reaches the success radius, regardless of where the agent stops. Normalized dynamic time warping (nDTW)~\cite{ilharco2019ndtw} measures how closely the executed trajectory follows the reference path, accounting for the order of visited positions. Higher nDTW indicates closer agreement.

\paragraph{Interaction cost.} Steps measures executed simulator actions, while Calls measures agent tool calls. Both are averaged per episode, or per subtask on GOAT-Bench, to distinguish physical execution from agent decision making.

%% file: tables/appendix/supp_tool_prompts.tex
\begin{table*}[!t]
\centering

\caption{\textbf{Shared tool descriptions of \model.} These descriptions fill \texttt{\{\{tool\_descriptions\}\}} in \cref{tab:supp_prompt}.}
\label{tab:supp_tool_prompts}
\includegraphics[width=\textwidth]{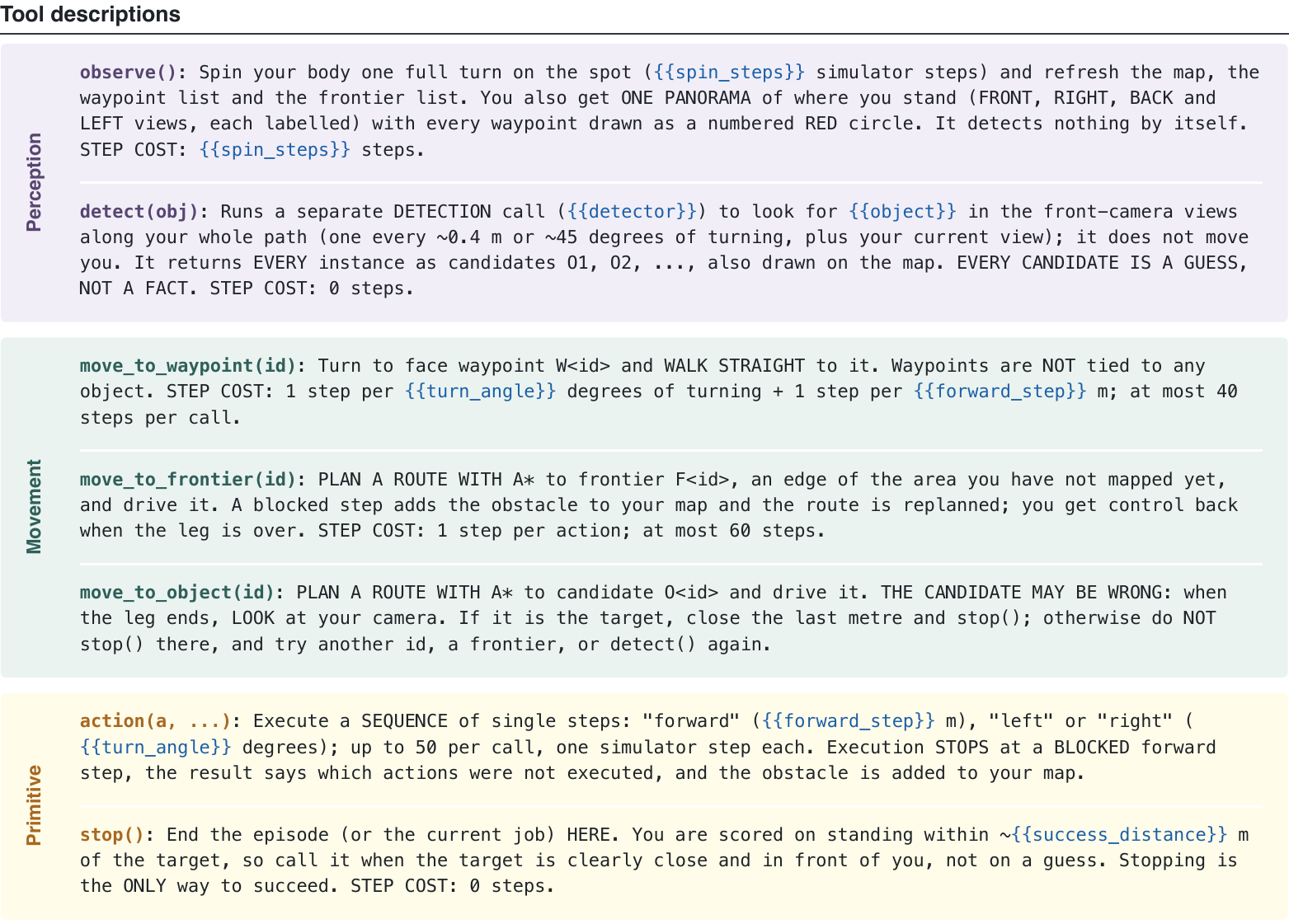}
\end{table*}

%% file: tables/appendix/supp_task_instructions.tex
\begin{table*}[!t]
\centering

\caption{\textbf{Task-specific instructions of \model.} These blocks are the only task-specific part of the shared prompt template. Placeholders in \texttt{\{\{\ldots\}\}} are filled from the benchmark configuration or the current episode.}
\label{tab:supp_task_instructions}
\includegraphics[width=\textwidth]{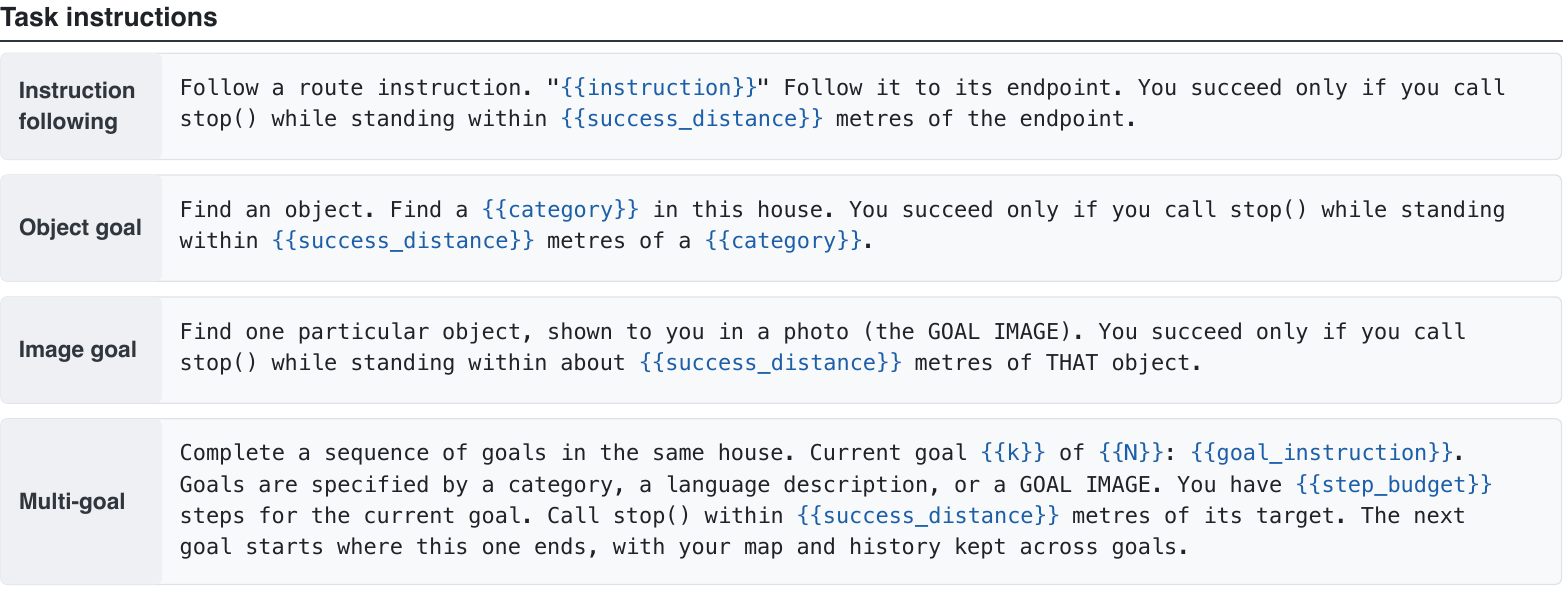}
\end{table*}

%% file: tables/appendix/supp_bench.tex
\begin{table*}[!t]
\centering

\caption{\textbf{Evaluation settings for the six benchmarks.} The benchmarks differ in multiple aspects.}
\label{tab:supp_bench}
\begin{tabular*}{\textwidth}{@{\extracolsep{\fill}}l r l c c c c c r@{}}
\toprule
\multirow{2}{*}{Benchmark} & \multirow{2}{*}{Num} & \multirow{2}{*}{Subset} & \multicolumn{3}{c}{Camera} & \multirow{2}{*}{Turn} & \multirow{2}{*}{Success} & \multirow{2}{*}{Budget} \\
\cmidrule(lr){4-6}
 & & & Resolution & HFOV & Height & & & \\
\midrule
R2R-CE & 100 & val\_unseen & $256{\times}256$ & 90$^\circ$ & 1.25\,m & 15$^\circ$ & $\leq$ 3.0\,m & 500 \\
RxR-CE & 100 & val\_unseen & $640{\times}480$ & 79$^\circ$ & 0.88\,m & 30$^\circ$ & $\leq$ 3.0\,m & 500 \\
HM3D ObjectNav v2 & 100 & val & $640{\times}480$ & 79$^\circ$ & 0.88\,m & 30$^\circ$ & $\leq$ 1.0\,m & 500 \\
HM3D-OVON & 300 & val\_unseen & $640{\times}480$ & 79$^\circ$ & 0.88\,m & 30$^\circ$ & $\leq$ 1.0\,m & 500 \\
Instance-ImageNav & 300 & val & $360{\times}640$ & 42$^\circ$ & 1.31\,m & 30$^\circ$ & $\leq$ 1.0\,m & 1000 \\
GOAT-Bench & 278 & val\_unseen & $360{\times}640$ & 42$^\circ$ & 1.31\,m & 15$^\circ$ & $\leq$ 1.0\,m & 500 \\
\bottomrule
\end{tabular*}
\end{table*}

%% file: tables/appendix/supp_set_r2r.tex
\begin{table}[!t]
\centering
\footnotesize

\caption{\textbf{Comparison of configurations on R2R-CE.} $^\dagger$ denotes our adapted configuration for a benchmark not reported in the baseline's original paper.}
\label{tab:supp_set_r2r}
\begin{tabular*}{\columnwidth}{@{\extracolsep{\fill}}lcccc@{}}
\toprule
 & Official & \mip & SuperNav$^\dagger$ & NavGPT-3 \\
\midrule
Resolution & $256\times256$ & $512\times512$ & $256\times256$ & $512\times512$ \\
HFOV & 90$^\circ$ & 90$^\circ$ & 90$^\circ$ & 90$^\circ$ \\
Height (m) & 1.25 & 1.25 & 1.25 & 1.25 \\
Turn & 15$^\circ$ & 15$^\circ$ & 10$^\circ$ & 15$^\circ$ \\
Body (m) & 1.5\,/\,0.1 & 1.5\,/\,0.1 & \tbd & \tbd \\
Sliding & \ck & \ck & \ck & \ck \\
Motion & actions & actions & navmesh & navmesh \\
Panorama & \xk & \xk & \xk & free \\
\bottomrule
\end{tabular*}
\end{table}

%% file: tables/appendix/supp_set_rxr.tex
\begin{table}[!t]
\centering
\footnotesize

\caption{\textbf{Comparison of configurations on RxR-CE.} $^\dagger$ denotes our adapted configuration for a benchmark not reported in the baseline's original paper.}
\label{tab:supp_set_rxr}
\begin{tabular*}{\columnwidth}{@{\extracolsep{\fill}}lcccc@{}}
\toprule
 & Official & \mip & SuperNav$^\dagger$ & NavGPT-3 \\
\midrule
Resolution & $640{\times}480$ & $512\times512$ & $640{\times}480$ & $512\times512$ \\
HFOV & 79$^\circ$ & 90$^\circ$ & 79$^\circ$ & 90$^\circ$ \\
Height (m) & 0.88 & 1.25 & 0.88 & 1.25 \\
Turn & 30$^\circ$ & 15$^\circ$ & 10$^\circ$ & 15$^\circ$ \\
Body (m) & \tbd & 0.88\,/\,0.1 & \tbd & \tbd \\
Sliding & \xk & \ck & \xk & \ck \\
Motion & actions & actions & navmesh & navmesh \\
Panorama & \xk & \xk & \xk & free \\
\bottomrule
\end{tabular*}
\end{table}

%% file: tables/appendix/supp_set_hm3d.tex
\begin{table}[!t]
\centering

\caption{\textbf{Comparison of configurations on HM3D v2.}}
\label{tab:supp_set_hm3d}
\begin{tabular*}{\columnwidth}{@{\extracolsep{\fill}}lccc@{}}
\toprule
 & Official & \mip & SuperNav \\
\midrule
Resolution & $640{\times}480$ & $512\times512$ & $640{\times}480$ \\
HFOV & 79$^\circ$ & 90$^\circ$ & 90$^\circ$ \\
Height (m) & 0.88 & 1.25 & 1.25 \\
Turn & 30$^\circ$ & 15$^\circ$ & 10$^\circ$ \\
Body (m) & 0.88\,/\,0.18 & 1.5\,/\,0.1 & \tbd \\
Sliding & \xk & \ck & \ck \\
Motion & actions & actions & navmesh \\
Panorama & \xk & \xk & \xk \\
Stop & \ck & \ck & \xk \\
\bottomrule
\end{tabular*}
\end{table}

%% file: tables/appendix/supp_set_ovon.tex
\begin{table}[!t]
\centering
\footnotesize

\caption{\textbf{Comparison of configurations on HM3D-OVON.} $^\dagger$ denotes our adapted configuration for a benchmark not reported in the baseline's original paper. $^\S$ denotes the four 120$^\circ$ views, which are also returned free after movement.}
\label{tab:supp_set_ovon}
\begin{tabular*}{\columnwidth}{@{\extracolsep{\fill}}lcccc@{}}
\toprule
 & Main & Released & SuperNav & NavGPT-3$^\dagger$ \\
\midrule
Resolution & $640{\times}480$ & $360{\times}640$ & $640{\times}480$ & $640{\times}480$ \\
HFOV & 79$^\circ$ & 42$^\circ$ & 90$^\circ$ & 79$^\circ$ \\
Height (m) & 0.88 & 1.31 & 1.25 & 0.88 \\
Turn & 30$^\circ$ & 30$^\circ$ & 10$^\circ$ & 30$^\circ$ \\
Body (m) & 0.88\,/\,0.18 & 1.41\,/\,0.17 & \tbd & 0.88\,/\,0.18 \\
Sliding & \xk & \xk & \ck & \ck \\
Motion & actions & actions & navmesh & navmesh \\
Panorama & \xk & \xk & \xk & \ck$^\S$ \\
Stop & \ck & \ck & \xk & \ck \\
\bottomrule
\end{tabular*}
\end{table}

%% file: tables/appendix/supp_set_iin.tex
\begin{table}[!t]
\centering

\caption{\textbf{Comparison of configurations on Instance-ImageNav.} $^\dagger$ denotes our adapted configuration for a benchmark not reported in the baseline's original paper.}
\label{tab:supp_set_iin}
\begin{tabular*}{\columnwidth}{@{\extracolsep{\fill}}lccc@{}}
\toprule
 & Official & SuperNav$^\dagger$ & NavHarness$^\dagger$ \\
\midrule
Resolution & $360{\times}640$ & $360{\times}640$ & $360{\times}640$ \\
HFOV & 42$^\circ$ & 42$^\circ$ & 42$^\circ$ \\
Height (m) & 1.31 & 1.31 & 1.31 \\
Turn & 30$^\circ$ & 10$^\circ$ & 30$^\circ$ \\
Body (m) & 1.41\,/\,0.17 & \tbd & 1.41\,/\,0.17 \\
Sliding & \xk & \xk & \xk \\
Motion & actions & navmesh & actions \\
\bottomrule
\end{tabular*}
\end{table}

%% file: tables/appendix/supp_set_goat.tex
\begin{table}[!t]
\centering

\caption{\textbf{Comparison of configurations on GOAT-Bench.} $^\dagger$ denotes our adapted configuration for a benchmark not reported in the baseline's original paper.}
\label{tab:supp_set_goat}
\begin{tabular*}{\columnwidth}{@{\extracolsep{\fill}}lccc@{}}
\toprule
 & Official & NavHarness & SuperNav$^\dagger$ \\
\midrule
Resolution & $360{\times}640$ & $512\times512$ & $360{\times}640$ \\
HFOV & 42$^\circ$ & 90$^\circ$ & 42$^\circ$ \\
Height (m) & 1.31 & 1.25 & 1.31 \\
Turn & 30$^\circ$ & 15$^\circ$ & 10$^\circ$ \\
Body (m) & 1.41\,/\,0.17 & 1.5\,/\,0.1 & \tbd \\
Sliding & \xk & \ck & \xk \\
Motion & actions & actions & navmesh \\
\bottomrule
\end{tabular*}
\end{table}

%% file: tables/appendix/supp_miprig.tex
\begin{table*}[!t]
\centering
\small
\setlength{\tabcolsep}{3pt}
\renewcommand{\arraystretch}{1.08}

\caption{\textbf{R2R-CE in the \mip setting.} We compare \model with \mip across six navigator models on the same episodes.}
\label{tab:supp_miprig}
\label{tab:supp_rigs}
\begin{tabular}{@{}p{55pt}*{12}{>{\centering\arraybackslash}p{\dimexpr(\textwidth-127pt)/12\relax}}@{}}
\toprule
 & \multicolumn{2}{c}{\qwennine} & \multicolumn{2}{c}{\qwentwoseven} & \multicolumn{2}{c}{\gptfivesix} & \multicolumn{2}{c}{\opusfive} & \multicolumn{2}{c}{\opusfivefive} & \multicolumn{2}{c}{\astra} \\
\cmidrule(lr){2-3}\cmidrule(lr){4-5}\cmidrule(lr){6-7}\cmidrule(lr){8-9}\cmidrule(lr){10-11}\cmidrule(lr){12-13}
Method & SR & SPL & SR & SPL & SR & SPL & SR & SPL & SR & SPL & SR & SPL \\
\midrule
\mip & 8.0 & 7.9 & 44.0 & 35.1 & 57.0 & 38.2 & \textbf{65.0} & \textbf{50.3} & \textbf{71.0} & \textbf{61.0} & 73.0 & 60.8 \\
\rowcolor{tanhrow}
\model & \textbf{27.0} & \textbf{16.5} & \textbf{48.0} & \textbf{35.6} & \textbf{59.0} & \textbf{48.3} & 60.0 & 43.9 & 66.0 & 55.8 & \textbf{81.0} & \textbf{70.2} \\
\bottomrule
\end{tabular}
\end{table*}

%% file: tables/appendix/supp_supernavrig.tex
\begin{table*}[!t]
\centering
\small
\setlength{\tabcolsep}{3pt}
\renewcommand{\arraystretch}{1.08}

\caption{\textbf{HM3D v2 in the SuperNav setting.} We compare \model with SuperNav across six navigator models on the same episodes.}
\label{tab:supp_supernavrig}
\begin{tabular}{@{}p{55pt}*{12}{>{\centering\arraybackslash}p{\dimexpr(\textwidth-127pt)/12\relax}}@{}}
\toprule
 & \multicolumn{2}{c}{\qwennine} & \multicolumn{2}{c}{\qwentwoseven} & \multicolumn{2}{c}{\gptfivesix} & \multicolumn{2}{c}{\opusfive} & \multicolumn{2}{c}{\opusfivefive} & \multicolumn{2}{c}{\astra} \\
\cmidrule(lr){2-3}\cmidrule(lr){4-5}\cmidrule(lr){6-7}\cmidrule(lr){8-9}\cmidrule(lr){10-11}\cmidrule(lr){12-13}
Method & SR & SPL & SR & SPL & SR & SPL & SR & SPL & SR & SPL & SR & SPL \\
\midrule
SuperNav & 26.0 & 9.7 & 64.0 & 22.1 & 77.0 & 28.7 & 41.0 & 14.8 & \textbf{88.0} & 41.9 & 82.0 & 37.2 \\
\rowcolor{tanhrow}
\model & \textbf{64.0} & \textbf{24.9} & \textbf{81.0} & \textbf{37.9} & \textbf{82.0} & \textbf{42.1} & \textbf{82.0} & \textbf{37.1} & \textbf{88.0} & \textbf{42.3} & \textbf{93.0} & \textbf{51.3} \\
\bottomrule
\end{tabular}
\end{table*}

%% file: tables/appendix/supp_stretchrig.tex
\begin{table*}[!t]
\centering
\small
\setlength{\tabcolsep}{3pt}
\renewcommand{\arraystretch}{1.08}

\caption{\textbf{HM3D-OVON in the Stretch setting.} We compare \model with \mip across six navigator models on the same episodes.}
\label{tab:supp_stretchrig}
\begin{tabular}{@{}p{55pt}*{12}{>{\centering\arraybackslash}p{\dimexpr(\textwidth-127pt)/12\relax}}@{}}
\toprule
 & \multicolumn{2}{c}{\qwennine} & \multicolumn{2}{c}{\qwentwoseven} & \multicolumn{2}{c}{\gptfivesix} & \multicolumn{2}{c}{\opusfive} & \multicolumn{2}{c}{\opusfivefive} & \multicolumn{2}{c}{\astra} \\
\cmidrule(lr){2-3}\cmidrule(lr){4-5}\cmidrule(lr){6-7}\cmidrule(lr){8-9}\cmidrule(lr){10-11}\cmidrule(lr){12-13}
Method & SR & SPL & SR & SPL & SR & SPL & SR & SPL & SR & SPL & SR & SPL \\
\midrule
\mip & 8.3 & 6.0 & 17.3 & 11.3 & 27.3 & 15.1 & 37.0 & 22.3 & 44.7 & 29.5 & 60.0 & \textbf{37.0} \\
\rowcolor{tanhrow}
\model & \textbf{40.0} & \textbf{14.2} & \textbf{47.3} & \textbf{21.9} & \textbf{40.3} & \textbf{17.4} & \textbf{54.3} & \textbf{28.5} & \textbf{58.3} & \textbf{34.4} & \textbf{61.0} & 31.0 \\
\bottomrule
\end{tabular}
\end{table*}

%% file: tables/appendix/supp_mip_hm3d.tex
\begin{table}[!t]
\centering

\small

\caption{\textbf{HM3D v2 in the \mip setting.} We compare \model with \mip on the same episodes.}
\label{tab:supp_mip_hm3d}
\begin{tabular*}{\linewidth}{@{\extracolsep{\fill}}l*{6}{c}@{}}
\toprule
 & \multicolumn{2}{c}{\qwentwoseven} & \multicolumn{2}{c}{\gptfivesix} & \multicolumn{2}{c}{\astra} \\
\cmidrule(lr){2-3}\cmidrule(lr){4-5}\cmidrule(l){6-7}
Method & SR & SPL & SR & SPL & SR & SPL \\
\midrule
\mip & 68.0 & 36.9 & \textbf{79.0} & 35.4 & 90.0 & \textbf{55.9} \\
\rowcolor{tanhrow}
\model & \textbf{75.0} & \textbf{37.5} & 75.0 & \textbf{39.7} & \textbf{91.0} & 47.0 \\
\bottomrule
\end{tabular*}
\end{table}

%% file: tables/appendix/supp_navharnessrig.tex
\begin{table*}[!t]
\centering
\small
\setlength{\tabcolsep}{3pt}
\renewcommand{\arraystretch}{1.08}

\caption{\textbf{GOAT-Bench in the NavHarness setting.} We compare \model with NavHarness across six navigator models on the same episodes.}
\label{tab:supp_navharnessrig}
\begin{tabular}{@{}p{55pt}*{12}{>{\centering\arraybackslash}p{\dimexpr(\textwidth-127pt)/12\relax}}@{}}
\toprule
 & \multicolumn{2}{c}{\qwennine} & \multicolumn{2}{c}{\qwentwoseven} & \multicolumn{2}{c}{\gptfivesix} & \multicolumn{2}{c}{\opusfive} & \multicolumn{2}{c}{\opusfivefive} & \multicolumn{2}{c}{\astra} \\
\cmidrule(lr){2-3}\cmidrule(lr){4-5}\cmidrule(lr){6-7}\cmidrule(lr){8-9}\cmidrule(lr){10-11}\cmidrule(lr){12-13}
Method & s-SR & SPL & s-SR & SPL & s-SR & SPL & s-SR & SPL & s-SR & SPL & s-SR & SPL \\
\midrule
NavHarness & 26.3 & 16.1 & 54.3 & 34.6 & 56.1 & 38.8 & 69.4 & 34.4 & 76.6 & 58.0 & \textbf{81.3} & \textbf{61.8} \\
\rowcolor{tanhrow}
\model & \textbf{54.3} & \textbf{29.3} & \textbf{67.6} & \textbf{45.5} & \textbf{68.3} & \textbf{45.4} & \textbf{74.5} & \textbf{52.0} & \textbf{79.1} & \textbf{59.1} & \textbf{81.3} & 58.9 \\
\bottomrule
\end{tabular}
\end{table*}

%% file: sec/appendix/09_tool_use.tex
\section{More Tool Use Analysis}
\label{sec:supp_tool_use}

\input{figures/appendix/supp_usage_rxr}

\input{figures/appendix/supp_usage_hm3d}

In this section, we present additional tool-use statistics on RxR-CE, HM3D v2, Instance-ImageNav, and GOAT-Bench (\cref{fig:supp_usage_rxr,fig:supp_usage_hm3d,fig:supp_usage_iin,fig:supp_usage_goat}). These complement the R2R-CE and HM3D-OVON analysis in \cref{fig:usage}. We report the share of tool calls excluding \texttt{stop}.
On RxR-CE, \texttt{move\_to\_waypoint} is the most frequent tool for all three navigators, matching the instruction-following pattern on R2R-CE. HM3D v2 and Instance-ImageNav instead show the object-search pattern seen on HM3D-OVON, with larger shares of frontier and detection calls than on RxR-CE. This is consistent with the need to explore unseen regions and identify goal candidates. GOAT-Bench places greater emphasis on \texttt{move\_to\_object} than HM3D v2 and Instance-ImageNav, particularly for \qwennine, which uses it more often than any other tool.

Comparing \qwennine with \astra on HM3D v2, Instance-ImageNav, and GOAT-Bench, the shares of frontier and detection calls decrease, while the share of waypoint calls increases. This extends the OVON pattern discussed in \cref{sec:rq_tools}, suggesting that stronger models favor local movement decisions and rely less on separate object detection. Meanwhile, movement tools collectively remain more frequent than direct action chunks for every model and benchmark. Together, these patterns indicate that the same minimal tool set supports different navigation strategies across tasks and models, with movement tools remaining a common navigation interface.

\input{figures/appendix/supp_usage_iin}

\input{figures/appendix/supp_usage_goat}

%% file: figures/appendix/supp_usage_rxr.tex
\begin{figure}[!t]
\centering
\includegraphics[width=\linewidth]{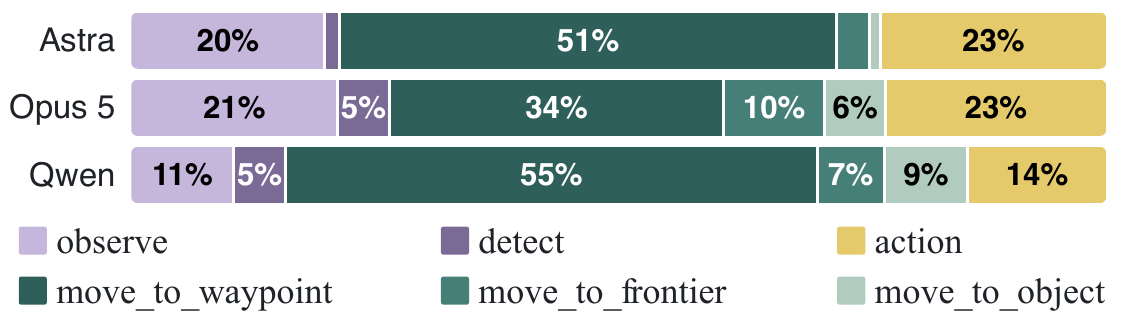}
\caption{\textbf{Statistics of tool usage on RxR-CE} for \textcolor{toolper}{perception tools}, \textcolor{toolmov}{movement tools}, and \textcolor{toolpri}{primitive actions}. Qwen denotes \qwennine here.}
\label{fig:supp_usage_rxr}
\end{figure}

%% file: figures/appendix/supp_usage_hm3d.tex
\begin{figure}[!t]
\centering
\includegraphics[width=\linewidth]{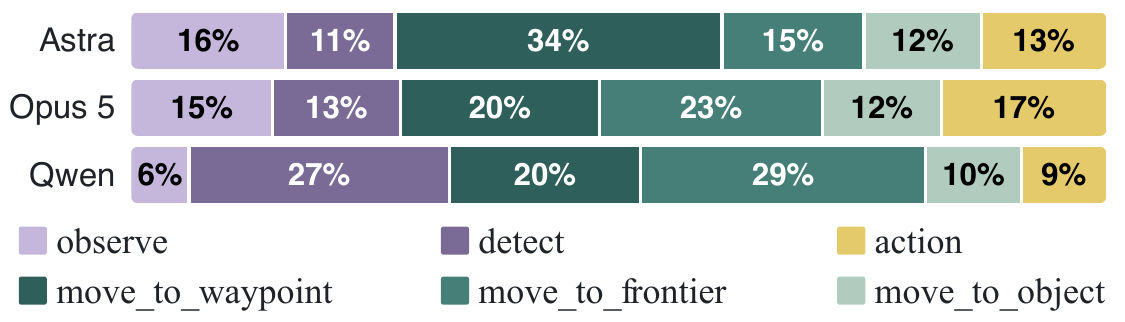}
\caption{\textbf{Statistics of tool usage on HM3D ObjectNav v2} for \textcolor{toolper}{perception tools}, \textcolor{toolmov}{movement tools}, and \textcolor{toolpri}{primitive actions}. Qwen denotes \qwennine here.}
\label{fig:supp_usage_hm3d}
\end{figure}

%% file: figures/appendix/supp_usage_iin.tex
\begin{figure}[!t]
\centering
\includegraphics[width=\linewidth]{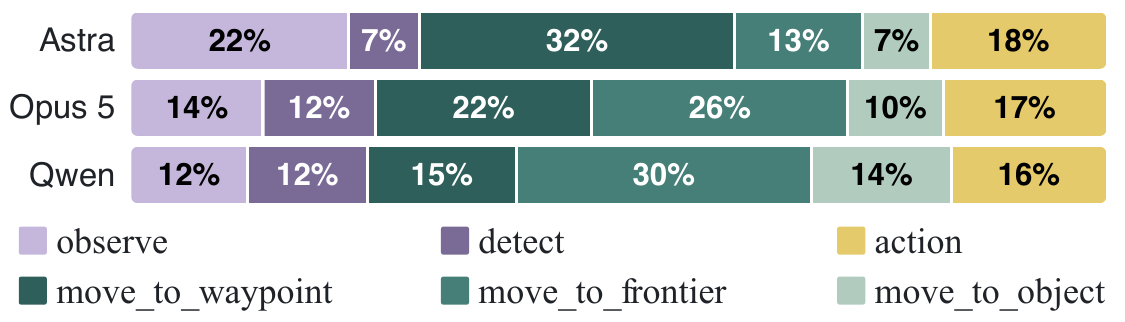}
\caption{\textbf{Statistics of tool usage on Instance-ImageNav} for \textcolor{toolper}{perception tools}, \textcolor{toolmov}{movement tools}, and \textcolor{toolpri}{primitive actions}. Qwen denotes \qwennine here.}
\label{fig:supp_usage_iin}
\end{figure}

%% file: figures/appendix/supp_usage_goat.tex
\begin{figure}[!t]
\centering
\includegraphics[width=\linewidth]{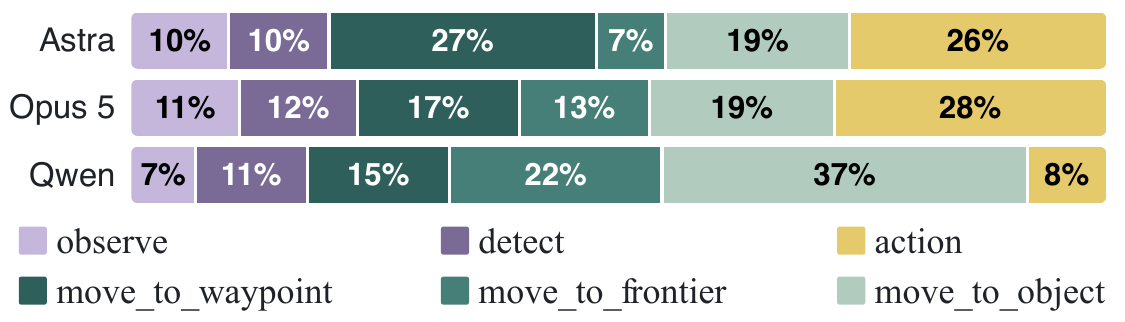}
\caption{\textbf{Statistics of tool usage on GOAT-Bench} for \textcolor{toolper}{perception tools}, \textcolor{toolmov}{movement tools}, and \textcolor{toolpri}{primitive actions}. Qwen denotes \qwennine here.}
\label{fig:supp_usage_goat}
\end{figure}

%% file: sec/appendix/10_tool_selection.tex
\section{Tool Selection}
\label{sec:supp_tool_selection}

\input{tables/appendix/rq_tools}

\input{tables/appendix/rq_tools_ovon}

In this section, we compare tool subsets for \qwennine, \opusfive, and \astra on R2R-CE and HM3D-OVON (\cref{tab:rq_tools,tab:rq_tools_ovon}). We use the base harness on the same 100 and 300 episodes, respectively. We remove \texttt{detect} and \texttt{move\_to\_object} together, and include a variant that retains only \texttt{action} and \texttt{stop}.

On R2R-CE, the full tool set achieves the highest SR and SPL across models. On HM3D-OVON, removing detection and object movement improves both metrics for \astra, but lowers them for \qwennine. Removing all tools reduces SR for every model on both benchmarks.
Together, these results show that the best tool subset depends on the task, model, and metric. \textbf{The full tool set provides a broadly effective default, while selective removal can improve particular combinations.}

%% file: tables/appendix/rq_tools.tex
\begin{table*}[!t]
\centering
\small
\setlength{\tabcolsep}{2.5pt}
\renewcommand{\arraystretch}{1.12}

\caption{\textbf{Tool-subset comparison on R2R-CE.} The waypoint, frontier, and object columns denote \texttt{move\_to\_waypoint}, \texttt{move\_to\_frontier}, and \texttt{move\_to\_object}, respectively. All variants retain \texttt{action} and \texttt{stop}. The best result is shown in \textbf{bold}.}
\label{tab:rq_tools}
\begin{tabular}{@{}
>{\centering\arraybackslash}p{35pt}
>{\centering\arraybackslash}p{32pt}
@{\hspace{10pt}}
>{\centering\arraybackslash}p{40pt}
>{\centering\arraybackslash}p{40pt}
>{\centering\arraybackslash}p{32pt}
@{\hspace{12pt}}
*{6}{>{\centering\arraybackslash}p{\dimexpr(\textwidth-241pt)/6\relax}}@{}}
\toprule
\multicolumn{2}{c}{\textcolor{toolper}{Perception Tools}} & \multicolumn{3}{c}{\textcolor{toolmov}{Movement Tools}} & \multicolumn{2}{c}{\qwennine} & \multicolumn{2}{c}{\opusfive} & \multicolumn{2}{c}{\astra} \\
\cmidrule(lr){1-2}\cmidrule(lr){3-5}\cmidrule(lr){6-7}\cmidrule(lr){8-9}\cmidrule(lr){10-11}
{\footnotesize\texttt{observe}} & {\footnotesize\texttt{detect}} & {\footnotesize\texttt{waypoint}} & {\footnotesize\texttt{frontier}} & {\footnotesize\texttt{object}} & SR & SPL & SR & SPL & SR & SPL \\
\midrule
\ck & \ck & \ck & \ck & \ck & \textbf{32.0} & \textbf{17.1} & \textbf{67.0} & \textbf{47.9} & \textbf{86.0} & \textbf{70.0} \\
\ck & \xk & \ck & \ck & \xk & 25.0 & 13.8 & 55.0 & 41.3 & 82.0 & 68.4 \\
\ck & \ck & \xk & \ck & \ck & 14.0 & 6.3 & 53.0 & 37.7 & 75.0 & 63.4 \\
\ck & \ck & \ck & \xk & \ck & 25.0 & 14.1 & 60.0 & 47.4 & 80.0 & 67.0 \\
\ck & \xk & \ck & \xk & \xk & 23.0 & 12.8 & 58.0 & 47.7 & 79.0 & 67.5 \\
\xk & \ck & \xk & \ck & \ck & 25.0 & 10.7 & 45.0 & 24.4 & 66.0 & 52.2 \\
\xk & \ck & \ck & \xk & \ck & 16.0 & 10.1 & 47.0 & 31.3 & 73.0 & 55.9 \\
\xk & \xk & \ck & \ck & \xk & 26.0 & 15.5 & 45.0 & 30.6 & 76.0 & 58.7 \\
\midrule
\xk & \xk & \xk & \xk & \xk & 13.0 & 8.6 & 51.0 & 38.9 & 69.0 & 55.4 \\
\bottomrule
\end{tabular}
\end{table*}

%% file: tables/appendix/rq_tools_ovon.tex
\begin{table*}[!t]
\centering
\small
\setlength{\tabcolsep}{2.5pt}
\renewcommand{\arraystretch}{1.12}

\caption{\textbf{Tool-subset comparison on HM3D-OVON.} The waypoint, frontier, and object columns denote \texttt{move\_to\_waypoint}, \texttt{move\_to\_frontier}, and \texttt{move\_to\_object}, respectively. All variants retain \texttt{action} and \texttt{stop}. The best result is shown in \textbf{bold}.}
\label{tab:rq_tools_ovon}
\begin{tabular}{@{}
>{\centering\arraybackslash}p{35pt}
>{\centering\arraybackslash}p{32pt}
@{\hspace{10pt}}
>{\centering\arraybackslash}p{40pt}
>{\centering\arraybackslash}p{40pt}
>{\centering\arraybackslash}p{32pt}
@{\hspace{12pt}}
*{6}{>{\centering\arraybackslash}p{\dimexpr(\textwidth-241pt)/6\relax}}@{}}
\toprule
\multicolumn{2}{c}{\textcolor{toolper}{Perception Tools}} & \multicolumn{3}{c}{\textcolor{toolmov}{Movement Tools}} & \multicolumn{2}{c}{\qwennine} & \multicolumn{2}{c}{\opusfive} & \multicolumn{2}{c}{\astra} \\
\cmidrule(lr){1-2}\cmidrule(lr){3-5}\cmidrule(lr){6-7}\cmidrule(lr){8-9}\cmidrule(lr){10-11}
{\footnotesize\texttt{observe}} & {\footnotesize\texttt{detect}} & {\footnotesize\texttt{waypoint}} & {\footnotesize\texttt{frontier}} & {\footnotesize\texttt{object}} & SR & SPL & SR & SPL & SR & SPL \\
\midrule
\ck & \ck & \ck & \ck & \ck & \textbf{48.3} & 18.1 & \textbf{62.7} & 30.1 & 66.0 & 34.0 \\
\ck & \xk & \ck & \ck & \xk & 37.7 & 16.2 & 59.3 & \textbf{31.9} & 69.3 & \textbf{41.4} \\
\ck & \ck & \xk & \ck & \ck & 39.3 & 15.0 & 58.3 & 27.9 & 62.7 & 32.9 \\
\ck & \ck & \ck & \xk & \ck & 41.0 & \textbf{18.6} & 55.3 & 28.8 & 61.0 & 32.4 \\
\ck & \xk & \ck & \xk & \xk & 30.7 & 13.5 & 54.7 & 27.5 & 68.7 & 36.5 \\
\xk & \ck & \xk & \ck & \ck & 40.0 & 13.8 & 56.7 & 22.5 & 66.0 & 30.2 \\
\xk & \ck & \ck & \xk & \ck & 44.7 & 16.6 & 57.7 & 25.5 & 63.7 & 28.0 \\
\xk & \xk & \ck & \ck & \xk & 38.7 & 17.4 & 55.0 & 22.4 & \textbf{70.3} & 34.8 \\
\midrule
\xk & \xk & \xk & \xk & \xk & 16.3 & 11.3 & 53.0 & 26.9 & 61.7 & 39.0 \\
\bottomrule
\end{tabular}
\end{table*}

%% file: sec/appendix/11_additional_components.tex
\section{More Results on Additional Components}
\label{sec:supp_aids}

\input{tables/appendix/supp_aids_r2r}

\input{tables/appendix/supp_aids_ovon}

\input{tables/appendix/supp_aids_rxr}

\paragraph{Additional components.}
In \cref{tab:rq_aids}, we evaluate Stop Checker, Backtrack, Movement Monitor, and Tool-Call Voting as separate additions to the shared harness.
We additionally test Planning Feedback and Progress Monitor, extending the comparison of feedback, reflection, and voting mechanisms~\cite{madaan2023selfrefine,shinn2023reflexion,wang2023selfconsistency,huang2024selfcorrect}.
All components use the navigator model itself without ground truth. Extra model calls consume no simulator steps, while movement is charged normally.

\begin{itemize}[wide, labelindent=0pt]

\item \textbf{Stop Checker.} Before stopping, it reviews the whole trajectory to verify goal completion and provides feedback when the agent needs to reconsider stopping.
\item \textbf{Backtrack.} It lets the agent select a recent decision location from its history. The tool retraces the executed path to that location and restores the previous heading.
\item \textbf{Movement Monitor.} It checks whether a movement should continue toward the selected target. During each movement call, the model is queried after every simulator step. It stops the movement when the goal or an instructed landmark comes into view, and the tool result reports this as a possible sighting for the navigator to verify. After an interruption, the monitor is not queried again until the agent has moved 2\,m away.
\item \textbf{Planning Feedback.} It appends advice on repeated or blocked moves and unexplored frontiers to each perception or movement tool result. Feedback is restricted to exploration and step use.
\item \textbf{Progress Monitor.} It passes a short note to the next decision, summarizing progress, the current situation, and a suggested next step. Judgments about arrival or stopping are excluded.
\item \textbf{Tool-Call Voting.} It samples three tool calls per decision, preferring agreement on both the tool and its arguments. Otherwise, it selects the most common tool, or the first sample if all three differ.
\end{itemize}

\paragraph{Comparison across tasks.} We add each component separately to the base version of our \model and evaluate all variants on the same episodes within each benchmark. On R2R-CE (\cref{tab:supp_aids_r2r}), \model achieves the highest SR for five of the six navigators.
SR gains are limited to \gptfivesix with Planning Feedback, Movement Monitor, and Tool-Call Voting, indicating that additional guidance helps only selected models.
On HM3D-OVON (\cref{tab:supp_aids_ovon}), only Planning Feedback with \opusfivefive raises SR. Several components improve SPL for particular navigators, but none consistently improves success across models.
While on RxR-CE, Stop Checker improves both SR and SPL for \astra but lowers both for the two Opus models (\cref{tab:supp_aids_rxr}). Backtrack improves SPL for \opusfive and \astra without raising SR.
Together, these results support the minimal shared harness, with the usefulness of extra components depending on the model, task, and metric.

\input{tables/appendix/supp_alt}

\input{figures/appendix/supp_alt_rescue}

\input{figures/appendix/supp_alt_lost}

\input{figures/appendix/supp_det_cases}

\paragraph{Alternating navigators.} We also let two navigators share one episode. Navigation decisions alternate between \astra (first, third, \ldots) and \opusfivefive (second, fourth, \ldots), and \texttt{detect} always uses \astra. Both models receive the same prompt and the full history of calls and reasoning, without being told which model wrote each call.
\cref{tab:supp_alt} shows that alternating stays close to \opusfivefive and below \astra on both benchmarks. An episode ends when either model calls \texttt{stop()}, so the alternating navigator inherits the earlier stop. On R2R-CE, \opusfivefive makes 63 of the 97 stops, and 70\% of its stops succeed, compared with 94\% for those of \astra.

\cref{fig:supp_alt_rescue} shows an episode that both navigators fail alone and the alternating navigator solves. Alone, neither navigator comes within 9\,m of the goal. \astra keeps checking doors near the start until the step budget ends, and \opusfivefive stops at a door it takes for the bathroom, 13.0\,m from the goal. When they alternate, \opusfivefive turns right into the kitchen, the two models take turns walking through it, \astra finds the bathroom doorway at its exit, and \opusfivefive stops 0.3\,m from the goal. \Cref{fig:supp_alt_lost} shows the reverse. Alone, both navigators observe first, take the corridor on the right past the piano and the pictures, and stop by the bed. When they alternate, the first call of \astra goes straight ahead without observing, so the route never passes the piano, and \opusfivefive later stops by the bed of another bedroom, 18.2\,m from the goal. These cases suggest that models may have complementary navigation strategies and strengths, motivating future work on coordinating their decisions more effectively to achieve further gains.

%% file: tables/appendix/supp_aids_r2r.tex
\begin{table*}[!t]
\centering

\caption{\textbf{Additional components on R2R-CE.} Each component is added separately to \model. The best result is shown in \textbf{bold}.}
\label{tab:supp_aids_r2r}
\begin{tabular*}{\textwidth}{@{\extracolsep{\fill}}l*{12}{r}@{}}
\toprule
 & \multicolumn{2}{c}{\qwennine} & \multicolumn{2}{c}{\qwentwoseven} & \multicolumn{2}{c}{\gptfivesix} & \multicolumn{2}{c}{\opusfive} & \multicolumn{2}{c}{\opusfivefive} & \multicolumn{2}{c}{\astra} \\
\cmidrule(lr){2-3}\cmidrule(lr){4-5}\cmidrule(lr){6-7}\cmidrule(lr){8-9}\cmidrule(lr){10-11}\cmidrule(lr){12-13}
Variant & SR & SPL & SR & SPL & SR & SPL & SR & SPL & SR & SPL & SR & SPL \\
\midrule
\model & \textbf{32.0} & \textbf{17.1} & \textbf{49.0} & 30.6 & 59.0 & 45.5 & \textbf{67.0} & 47.9 & \textbf{77.0} & \textbf{62.5} & \textbf{86.0} & \textbf{70.0} \\
w/ Stop Checker & 26.0 & 14.3 & 38.0 & 25.6 & 53.0 & 39.7 & 61.0 & 41.3 & 75.0 & 57.3 & 81.0 & 68.4 \\
w/ Planning Feedback & 29.0 & 16.3 & 39.0 & 28.6 & \textbf{64.0} & \textbf{51.3} & 49.0 & 31.0 & 68.0 & 53.4 & 83.0 & 68.9 \\
w/ Movement Monitor & 28.0 & 16.8 & 39.0 & 29.7 & 63.0 & 49.1 & 59.0 & 47.3 & 70.0 & 58.9 & 84.0 & 68.9 \\
w/ Progress Monitor & 22.0 & 13.5 & 31.0 & 23.4 & 56.0 & 46.3 & 58.0 & 39.4 & 72.0 & 57.5 & 78.0 & 63.0 \\
w/ Backtrack & 17.0 & 8.5 & 40.0 & 29.2 & 59.0 & 45.7 & 61.0 & \textbf{49.0} & 69.0 & 56.0 & 80.0 & 64.3 \\
w/ Tool-Call Voting & 24.0 & 11.8 & 43.0 & \textbf{31.6} & 60.0 & 48.3 & 59.0 & 42.3 & 68.0 & 57.1 & 83.0 & 69.3 \\
\bottomrule
\end{tabular*}
\end{table*}

%% file: tables/appendix/supp_aids_ovon.tex
\begin{table*}[!t]
\centering

\caption{\textbf{Additional components on HM3D-OVON.} Each component is added separately to \model. The best result is shown in \textbf{bold}.}
\label{tab:supp_aids_ovon}
\begin{tabular*}{\textwidth}{@{\extracolsep{\fill}}l*{12}{r}@{}}
\toprule
 & \multicolumn{2}{c}{\qwennine} & \multicolumn{2}{c}{\qwentwoseven} & \multicolumn{2}{c}{\gptfivesix} & \multicolumn{2}{c}{\opusfive} & \multicolumn{2}{c}{\opusfivefive} & \multicolumn{2}{c}{\astra} \\
\cmidrule(lr){2-3}\cmidrule(lr){4-5}\cmidrule(lr){6-7}\cmidrule(lr){8-9}\cmidrule(lr){10-11}\cmidrule(lr){12-13}
Variant & SR & SPL & SR & SPL & SR & SPL & SR & SPL & SR & SPL & SR & SPL \\
\midrule
\model & \textbf{48.3} & 18.1 & \textbf{62.0} & 26.4 & \textbf{53.7} & 24.1 & \textbf{62.7} & 30.1 & 63.7 & 35.8 & \textbf{66.0} & \textbf{34.0} \\
w/ Stop Checker & 40.7 & 14.9 & 58.3 & 26.5 & 51.3 & 23.1 & 60.3 & 27.5 & 63.7 & \textbf{37.2} & 62.0 & 31.9 \\
w/ Planning Feedback & 45.3 & 17.3 & 59.0 & 26.6 & 47.0 & 22.6 & 59.3 & 27.3 & \textbf{64.7} & 37.1 & 63.7 & 32.0 \\
w/ Movement Monitor & 41.7 & \textbf{18.5} & 52.3 & 27.0 & 50.0 & \textbf{24.4} & 62.3 & \textbf{32.9} & 58.3 & 36.7 & \textbf{66.0} & \textbf{34.0} \\
w/ Progress Monitor & 45.3 & 17.5 & 51.7 & 21.2 & 49.3 & 20.1 & 58.0 & 27.2 & 63.7 & 36.3 & 63.3 & 31.5 \\
w/ Backtrack & 46.0 & 18.3 & 60.0 & 26.3 & 50.0 & 23.2 & 59.7 & 29.4 & 61.7 & 35.4 & 65.3 & 32.6 \\
w/ Tool-Call Voting & 46.7 & 17.3 & 59.0 & \textbf{27.4} & 48.0 & 20.6 & 60.0 & 30.5 & 62.0 & 35.9 & 62.3 & 31.9 \\
\bottomrule
\end{tabular*}
\end{table*}

%% file: tables/appendix/supp_aids_rxr.tex
\begin{table}[!t]
\centering
\footnotesize

\caption{\textbf{Additional components on RxR-CE.} Each component is added separately to \model. The best result is shown in \textbf{bold}.}
\label{tab:supp_aids_rxr}
\begin{tabular*}{\linewidth}{@{\extracolsep{\fill}}l*{6}{r}@{}}
\toprule
 & \multicolumn{2}{c}{\opusfive} & \multicolumn{2}{c}{\opusfivefive} & \multicolumn{2}{c}{\astra} \\
\cmidrule(lr){2-3}\cmidrule(lr){4-5}\cmidrule(lr){6-7}
Variant & SR & SPL & SR & SPL & SR & SPL \\
\midrule
\model & \textbf{53.0} & 35.8 & \textbf{71.0} & 52.4 & 82.0 & 59.9 \\
w/ Stop Checker & 40.0 & 26.8 & 64.0 & 45.8 & \textbf{84.0} & 62.3 \\
w/ Planning Feedback & 42.0 & 29.2 & 67.0 & \textbf{52.6} & 79.0 & 59.0 \\
w/ Movement Monitor & 45.0 & 32.5 & 60.0 & 46.8 & 80.0 & 59.0 \\
w/ Progress Monitor & 51.0 & 34.4 & 61.0 & 46.1 & 82.0 & 58.8 \\
w/ Backtrack & \textbf{53.0} & \textbf{37.0} & 65.0 & 50.3 & 82.0 & \textbf{62.5} \\
w/ Tool-Call Voting & 42.0 & 30.5 & 63.0 & 51.3 & 81.0 & 60.4 \\
\bottomrule
\end{tabular*}
\end{table}

%% file: tables/appendix/supp_alt.tex
\begin{table}[!t]
\centering

\caption{\textbf{Comparison of individual and alternating navigators.} The alternating variant switches between \astra and \opusfivefive at each decision. The best result is shown in \textbf{bold}.}
\label{tab:supp_alt}
\begin{tabular*}{\linewidth}{@{\extracolsep{\fill}}l*{4}{r}@{}}
\toprule
 & \multicolumn{2}{c}{R2R-CE} & \multicolumn{2}{c}{HM3D-OVON} \\
\cmidrule(lr){2-3}\cmidrule(lr){4-5}
Navigator & SR & SPL & SR & SPL \\
\midrule
\astra & \textbf{86.0} & \textbf{70.0} & \textbf{66.0} & 34.0 \\
\opusfivefive & 77.0 & 62.5 & 63.7 & \textbf{35.8} \\
Alternating & 76.0 & 63.1 & 60.7 & 31.6 \\
\bottomrule
\end{tabular*}
\end{table}

%% file: figures/appendix/supp_alt_rescue.tex
\begin{figure*}[t]
\centering
\includegraphics[width=\textwidth]{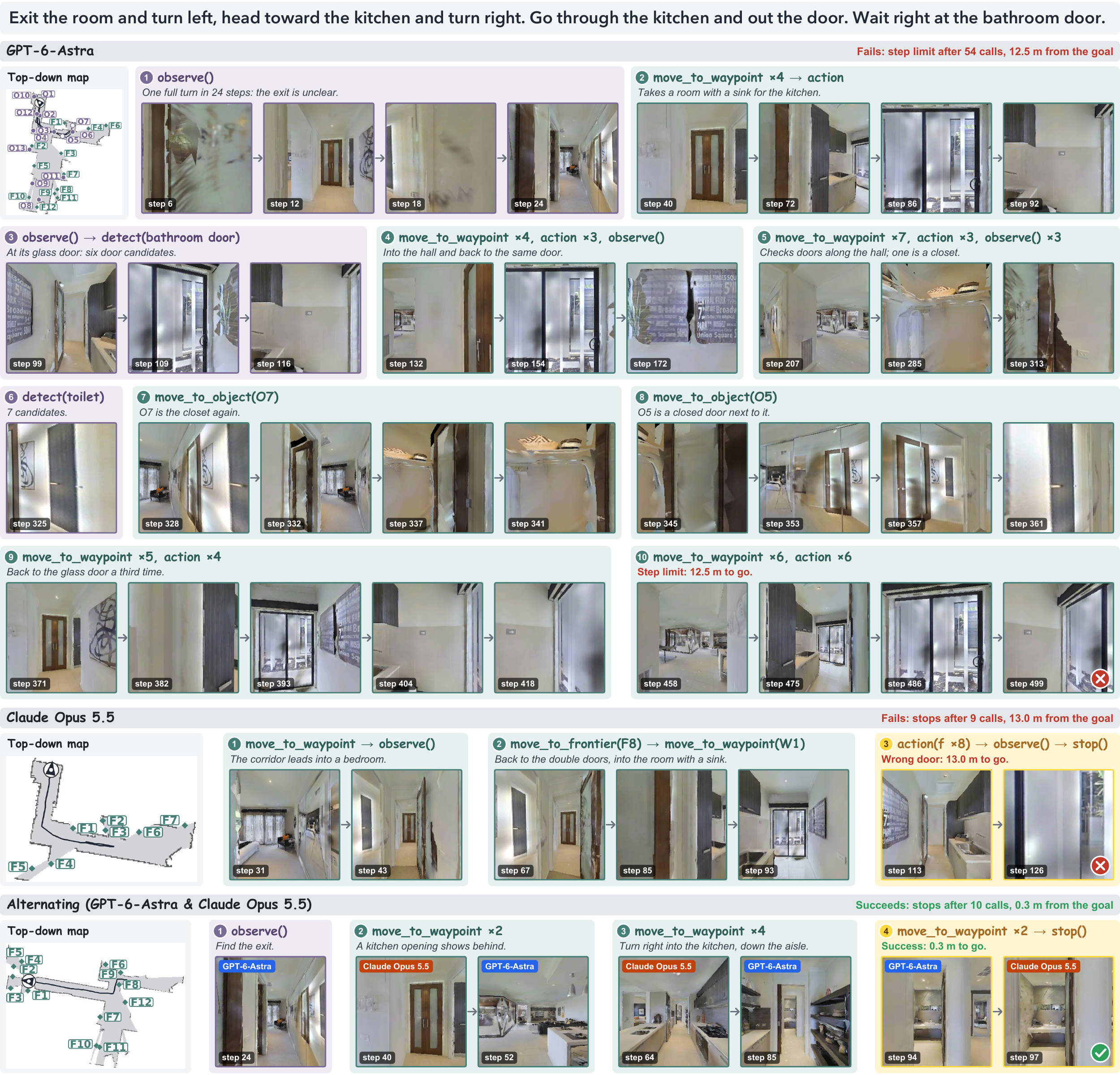}
\caption{\textbf{Successful model alternation.} Alternating between \astra and \opusfivefive succeeds in an R2R-CE episode where both models fail individually.}
\label{fig:supp_alt_rescue}
\end{figure*}

%% file: figures/appendix/supp_alt_lost.tex
\begin{figure*}[t]
\centering
\includegraphics[width=\textwidth]{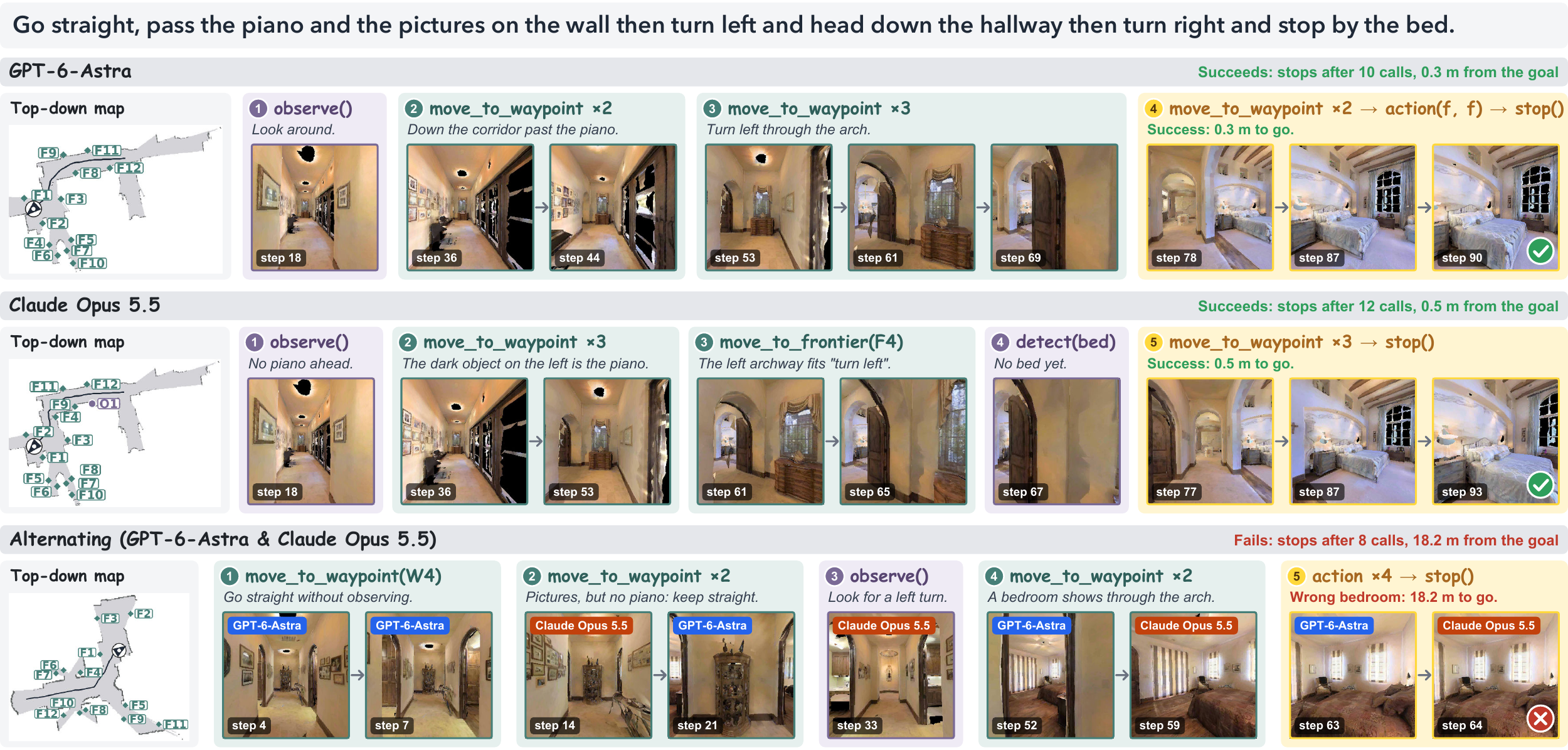}
\caption{\textbf{Unsuccessful model alternation.} Alternating between \astra and \opusfivefive fails in an R2R-CE episode where both models succeed individually.}
\label{fig:supp_alt_lost}
\end{figure*}

%% file: figures/appendix/supp_det_cases.tex
\begin{figure*}[!t]
\centering
\includegraphics[width=\textwidth]{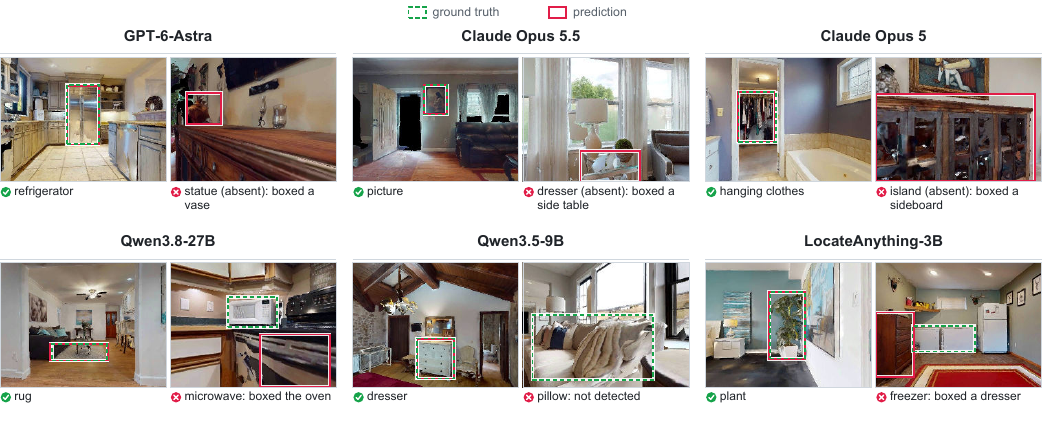}
\caption{\textbf{Detection examples on held-out OVON frames.} For each model, the left one is a correct detection and the right one is a clear error. The dashed green box denotes the ground-truth box, while the red box denotes the predicted box.}
\label{fig:supp_det_cases}
\end{figure*}

%% file: sec/appendix/12_detection_examples.tex
\section{Detection Examples}
\label{sec:supp_det_cases}
In \cref{fig:tool_reliability}, we compare the object detection performance of the perception models on held-out OVON frames. In this section, we further examine their detections through visual examples, additional localization metrics, and recall at different goal distances.
\cref{fig:supp_det_cases} pairs a correct detection with a clear model error for each detector. The frontier VLMs sometimes detect a different object when the goal is absent. With the goal in view, \qwentwoseven and LocateAnything-3B can select a nearby object instead, while \qwennine misses a large visible goal, consistent with its low recall.

\input{tables/appendix/supp_det_full}

\input{tables/appendix/supp_det_breakdown}

Beyond these examples, \cref{tab:supp_det_full} reports detailed metrics on the same 1,868 held-out frames, including 1,318 with the goal in view and 550 without. Precision and recall evaluate whether the detector reports the goal as present, while IoU-based metrics assess box localization.
All three frontier VLMs achieve higher recall and F1 than LocateAnything-3B, and \opusfivefive achieves the best localization accuracy. \astra has the highest recall, but also returns a box on 30.0\% of frames without the goal.
In contrast, \qwennine is conservative, returning few boxes with high precision but a recall of only 21.0. \qwentwoseven improves recall to 78.1 but still localizes less accurately than LocateAnything-3B.

\input{tables/appendix/supp_r2r}

\input{tables/appendix/supp_hm3dv2}

To examine how distance affects detection, \cref{tab:supp_det_breakdown} breaks down recall by distance to the goal. All detectors have lower recall beyond 5\,m than at 1.5--3\,m, although the decrease varies substantially. \astra maintains recall above 90 across all distance ranges, whereas \qwentwoseven drops from 92.2 to 50.8 at 7\,m or farther.
Together, these results support the detector choices in \cref{sec:abl_perception}. Frontier VLMs combine high recall with competitive localization, making them effective detectors within the harness. For open navigators, LocateAnything-3B achieves higher recall than both Qwen models across all distance ranges despite having only 3B parameters, providing perceptual support without relying on a larger model.

%% file: tables/appendix/supp_det_full.tex
\begin{table*}[!t]
\centering

\caption{\textbf{Detection metrics on held-out OVON frames.} False Detection denotes the fraction of goal-not-in-view frames with a returned box. mIoU is the mean IoU of returned boxes on goal-in-view frames. Acc@$\tau$ means the fraction of goal-in-view frames with a returned box of IoU $\ge\tau$. }
\label{tab:supp_det_full}
\begin{tabular*}{\textwidth}{@{\extracolsep{\fill}}lcccccccc@{}}
\toprule
Detector & Precision & Recall & F1 & False Detection$\downarrow$ & mIoU & Acc@.25 & Acc@.50 & Acc@.75 \\
\midrule
\astra & 88.3 & 94.7 & 91.4 & 30.0 & 58.7 & 69.0 & 60.3 & 46.6 \\
\opusfivefive & 92.0 & 91.1 & 91.6 & 18.9 & 62.5 & 70.7 & 61.0 & 48.0 \\
\opusfive & 89.5 & 88.9 & 89.2 & 25.1 & 53.8 & 64.9 & 53.9 & 33.8 \\
\qwentwoseven & 92.6 & 78.1 & 84.7 & 14.9 & 41.0 & 41.4 & 33.0 & 25.6 \\
\qwennine & 96.5 & 21.0 & 34.5 & 1.8 & 40.5 & 11.2 & 9.5 & 6.8 \\
LocateAnything-3B & 89.2 & 86.3 & 87.7 & 25.1 & 54.6 & 59.3 & 49.7 & 36.6 \\
\bottomrule
\end{tabular*}
\end{table*}

%% file: tables/appendix/supp_det_breakdown.tex
\begin{table*}[!t]
\centering

\caption{\textbf{Detection recall by distance to the goal.} Num counts goal-in-view frames.}
\label{tab:supp_det_breakdown}
\begin{tabular*}{\textwidth}{@{\extracolsep{\fill}}lrcccccc@{}}
\toprule
Distance (m) & Num & \qwennine & \qwentwoseven & LocateAnything-3B & \opusfive & \opusfivefive & \astra \\
\midrule
$<1.5$ & 528 & 21.8 & 81.4 & 86.6 & 89.4 & 91.3 & 94.1 \\
1.5--3 & 232 & 28.4 & 92.2 & 93.5 & 94.8 & 98.7 & 99.1 \\
3--5 & 384 & 19.0 & 71.9 & 86.2 & 88.5 & 89.3 & 94.0 \\
5--7 & 115 & 16.5 & 68.7 & 77.4 & 81.7 & 83.5 & 91.3 \\
$\ge 7$ & 59 & 6.8 & 50.8 & 74.6 & 78.0 & 86.4 & 93.2 \\
\bottomrule
\end{tabular*}
\end{table*}

%% file: tables/appendix/supp_r2r.tex
\begin{table}[!t]
\centering
\footnotesize

\caption{\textbf{Detailed results of \model on R2R-CE with more metrics.} Calls counts tool calls per episode, excluding \texttt{stop}.}
\label{tab:supp_r2r}
\begin{tabular*}{\linewidth}{@{\extracolsep{\fill}}l*{6}{c}@{}}
\toprule
Model & NE (m)$\downarrow$ & OSR$\uparrow$ & SR$\uparrow$ & SPL$\uparrow$ & Steps & Calls \\
\midrule
\qwennine & 8.90 & 48.0 & 32.0 & 17.1 & 258.7 & 22.6 \\
\gptfivesix & 4.87 & 66.0 & 59.0 & 45.5 & 188.0 & 14.8 \\
\opusfive & 4.05 & 76.0 & 67.0 & 47.9 & 193.4 & 12.8 \\
\opusfivefive & 3.31 & 83.0 & 77.0 & 62.5 & 131.0 & 10.5 \\
\astra & 2.28 & 91.0 & 86.0 & 70.0 & 158.2 & 14.1 \\
\bottomrule
\end{tabular*}
\end{table}

%% file: tables/appendix/supp_hm3dv2.tex
\begin{table}[!t]
\centering
\footnotesize
\setlength{\tabcolsep}{2pt}
\caption{\textbf{Detailed results of \model on HM3D v2 with more metrics.} DTG is the final distance to the goal. Calls counts tool calls per episode, excluding \texttt{stop}.}
\label{tab:supp_hm3dv2}
\begin{tabular*}{\linewidth}{@{\extracolsep{\fill}}l*{6}{c}@{}}
\toprule
Model & SR$\uparrow$ & SPL$\uparrow$ & SoftSPL$\uparrow$ & DTG (m)$\downarrow$ & Steps & Calls \\
\midrule
\qwennine & 67.0 & 23.3 & 23.9 & 2.42 & 219.3 & 21.9 \\
\gptfivesix & 73.0 & 32.6 & 31.7 & 1.83 & 196.8 & 16.7 \\
\opusfive & 80.0 & 31.5 & 31.9 & 1.78 & 190.3 & 14.7 \\
\opusfivefive & 80.0 & 37.3 & 37.1 & 1.56 & 169.2 & 14.3 \\
\astra & 86.0 & 42.3 & 43.3 & 0.87 & 165.3 & 13.7 \\
\bottomrule
\end{tabular*}
\end{table}

%% file: sec/appendix/13_detailed_results.tex
\section{Detailed Results with More Metrics}
\label{sec:supp_results}
In this section, we report additional metrics for the \model runs in \cref{tab:main_vln,tab:main_obj,tab:iin_goat}. The metrics are defined in \cref{sec:supp_metrics}.

\input{tables/appendix/supp_ovon}

\input{tables/appendix/supp_goat}

\input{tables/appendix/supp_rxr}

\input{tables/appendix/supp_cost}

\subsection{R2R-CE}
\cref{tab:supp_r2r} shows that higher SR is accompanied by lower navigation error and higher oracle success. \opusfivefive uses the fewest steps and tool calls, while \astra achieves the highest SR and SPL. These results support effective instruction following with the same minimal harness across navigators, although the gap between OSR and SR indicates that reaching the goal vicinity does not always lead to a successful stop.

\subsection{HM3D ObjectNav v2}
In \cref{tab:supp_hm3dv2}, \astra achieves the highest SR and SPL while ending closest to the goal and using the fewest steps and calls. \opusfivefive also navigates more efficiently than \opusfive at the same SR. The gains therefore extend beyond success rate to more accurate and efficient goal reaching with the shared harness.

\subsection{HM3D-OVON}
\cref{tab:supp_ovon} shows complementary strengths across navigators. \astra achieves the highest SR and lowest final goal distance, whereas \opusfivefive has the highest SPL and uses the fewest steps and calls. This supports the previous finding that the minimal harness works across models, while showing that search success and navigation efficiency need not improve together. Annotation errors can also penalize visually correct stops, as discussed in \cref{sec:supp_ovon_annotations}.

\input{tables/appendix/supp_iin}

\subsection{GOAT-Bench}
\label{sec:supp_results_goat}
\cref{tab:supp_goat} demonstrates that both navigators handle category, language, and image goals with the same harness, supporting its generality across goal formats. Language goals remain the most challenging, while the higher overall s-SR of \astra comes mainly from image goals. The much lower episode-level success rates show that reliably completing an entire sequence of subtasks remains difficult.

\input{figures/appendix/supp_ovon_catalog_a}

\input{figures/appendix/supp_ovon_catalog_b}

\subsection{RxR-CE}
\label{sec:supp_results_rxr}
In \cref{tab:supp_rxr}, higher SR is accompanied by higher nDTW and lower navigation error, indicating better adherence to the instructed route. All models use more tool calls than on R2R-CE, reflecting the greater demands of these longer instructions. These results support the use of the same harness for longer navigation sequences without additional task-specific modules.

\subsection{Instance-ImageNav}
\label{sec:supp_results_iin}
\cref{tab:supp_iin} shows that \astra achieves higher SR and SPL than \opusfive while ending closer to the goal and using fewer steps and calls. Both navigators nevertheless require more steps here than on the other benchmarks. The results complement the comparison in the main paper by showing that the shared harness supports instance-specific image goals, with gains in both success and efficiency from the stronger navigator.

\input{sec/appendix/18_inference_cost}

%% file: tables/appendix/supp_ovon.tex
\begin{table}[!t]
\centering
\footnotesize
\setlength{\tabcolsep}{2pt}
\caption{\textbf{Detailed results of \model on HM3D-OVON with more metrics.} DTG is the final distance to the goal. Calls counts tool calls per episode, excluding \texttt{stop}.}
\label{tab:supp_ovon}
\begin{tabular*}{\linewidth}{@{\extracolsep{\fill}}l*{6}{c}@{}}
\toprule
Model & SR$\uparrow$ & SPL$\uparrow$ & SoftSPL$\uparrow$ & DTG (m)$\downarrow$ & Steps & Calls \\
\midrule
\qwennine & 48.3 & 18.1 & 19.9 & 3.45 & 231.0 & 20.4 \\
\gptfivesix & 53.7 & 24.1 & 25.4 & 3.21 & 179.4 & 14.0 \\
\opusfive & 62.7 & 30.1 & 30.6 & 2.82 & 171.1 & 14.1 \\
\opusfivefive & 63.7 & 35.8 & 37.6 & 2.70 & 115.1 & 9.8 \\
\astra & 66.0 & 34.0 & 34.9 & 2.20 & 154.8 & 12.9 \\
\bottomrule
\end{tabular*}
\end{table}

%% file: tables/appendix/supp_goat.tex
\begin{table*}[!t]
\centering

\caption{\textbf{Detailed results of \model on GOAT-Bench by goal type.} Calls counts tool calls per subtask, excluding \texttt{stop}.}
\label{tab:supp_goat}
\begin{tabular*}{\textwidth}{@{\extracolsep{\fill}}l*{9}{c}@{}}
\toprule
Model & Cat. s-SR & Lang. s-SR & Img. s-SR & s-SR & SPL & e-SR & DTG (m)$\downarrow$ & Steps & Calls \\
\midrule
\opusfive & 73.7 & 64.8 & 69.3 & 69.4 & 49.7 & 22.2 & 2.62 & 156.2 & 9.8 \\
\astra & 75.8 & 61.5 & 81.8 & 73.0 & 54.4 & 25.0 & 1.88 & 158.5 & 10.4 \\
\bottomrule
\end{tabular*}
\end{table*}

%% file: tables/appendix/supp_rxr.tex
\begin{table*}[!t]
\centering

\caption{\textbf{Detailed results of \model on RxR-CE with more metrics.} nDTW is computed against the reference path in \mip's episode file, resampled every 0.25\,m. Calls counts tool calls per episode, excluding \texttt{stop}.}
\label{tab:supp_rxr}
\begin{tabular*}{\textwidth}{@{\extracolsep{\fill}}l*{7}{c}@{}}
\toprule
Model & SR$\uparrow$ & SPL$\uparrow$ & NE (m)$\downarrow$ & OSR$\uparrow$ & nDTW$\uparrow$ & Steps & Calls \\
\midrule
\qwennine & 25.0 & 14.2 & 11.04 & 37.0 & 28.3 & 246.2 & 26.4 \\
\gptfivesix & 54.0 & 37.7 & 6.45 & 62.0 & 50.7 & 219.4 & 24.9 \\
\opusfive & 53.0 & 35.8 & 6.50 & 58.0 & 48.0 & 230.5 & 19.9 \\
\opusfivefive & 71.0 & 52.4 & 3.60 & 76.0 & 63.2 & 176.2 & 17.7 \\
\astra & 82.0 & 59.9 & 2.47 & 87.0 & 73.1 & 166.5 & 20.5 \\
\bottomrule
\end{tabular*}
\end{table*}

%% file: tables/appendix/supp_cost.tex
\begin{table*}[!t]
\centering

\setlength{\tabcolsep}{6pt}

\caption{\textbf{Comparison of cost on R2R-CE.} SR is the success rate (\%). Tokens are input plus output tokens in thousands, including cached input tokens. Model time is in seconds. Decisions are navigation calls. Detector calls exist only in \model.}
\label{tab:supp_cost}
\begin{tabular}{llcccccc}
\toprule
Model & Method & SR & Decisions & Detector calls & Tokens (k) & Model time (s) & Steps \\
\midrule
\multirow{2}{*}{\astra} & \model & 86.0 & 15.1 & 16.1 & 93.6 & 134 & 158 \\
\cmidrule(l){2-8}
 & Action Chunk & 67.0 & 19.2 & \tbd & 57.1 & 211 & 172 \\
\midrule
\multirow{2}{*}{\opusfivefive} & \model & 77.0 & 11.5 & 20.1 & 99.9 & 95 & 131 \\
\cmidrule(l){2-8}
 & Action Chunk & 70.0 & 14.7 & \tbd & 56.5 & 71 & 184 \\
\bottomrule
\end{tabular}
\end{table*}

%% file: tables/appendix/supp_iin.tex
\begin{table}[!t]
\centering
\footnotesize
\setlength{\tabcolsep}{2pt}
\caption{\textbf{Detailed results of \model on Instance-ImageNav with more metrics.} DTG is the final distance to the goal. Calls counts tool calls per episode, excluding \texttt{stop}.}
\label{tab:supp_iin}
\begin{tabular*}{\linewidth}{@{\extracolsep{\fill}}l*{6}{c}@{}}
\toprule
Model & SR$\uparrow$ & SPL$\uparrow$ & SoftSPL$\uparrow$ & DTG (m)$\downarrow$ & Steps & Calls \\
\midrule
\opusfive & 69.0 & 26.3 & 29.4 & 2.74 & 387.4 & 29.3 \\
\astra & 86.3 & 43.7 & 45.0 & 1.22 & 289.8 & 24.9 \\
\bottomrule
\end{tabular*}
\end{table}

%% file: figures/appendix/supp_ovon_catalog_a.tex
\begin{figure*}[!t]
\centering
\includegraphics[width=0.8\textwidth]{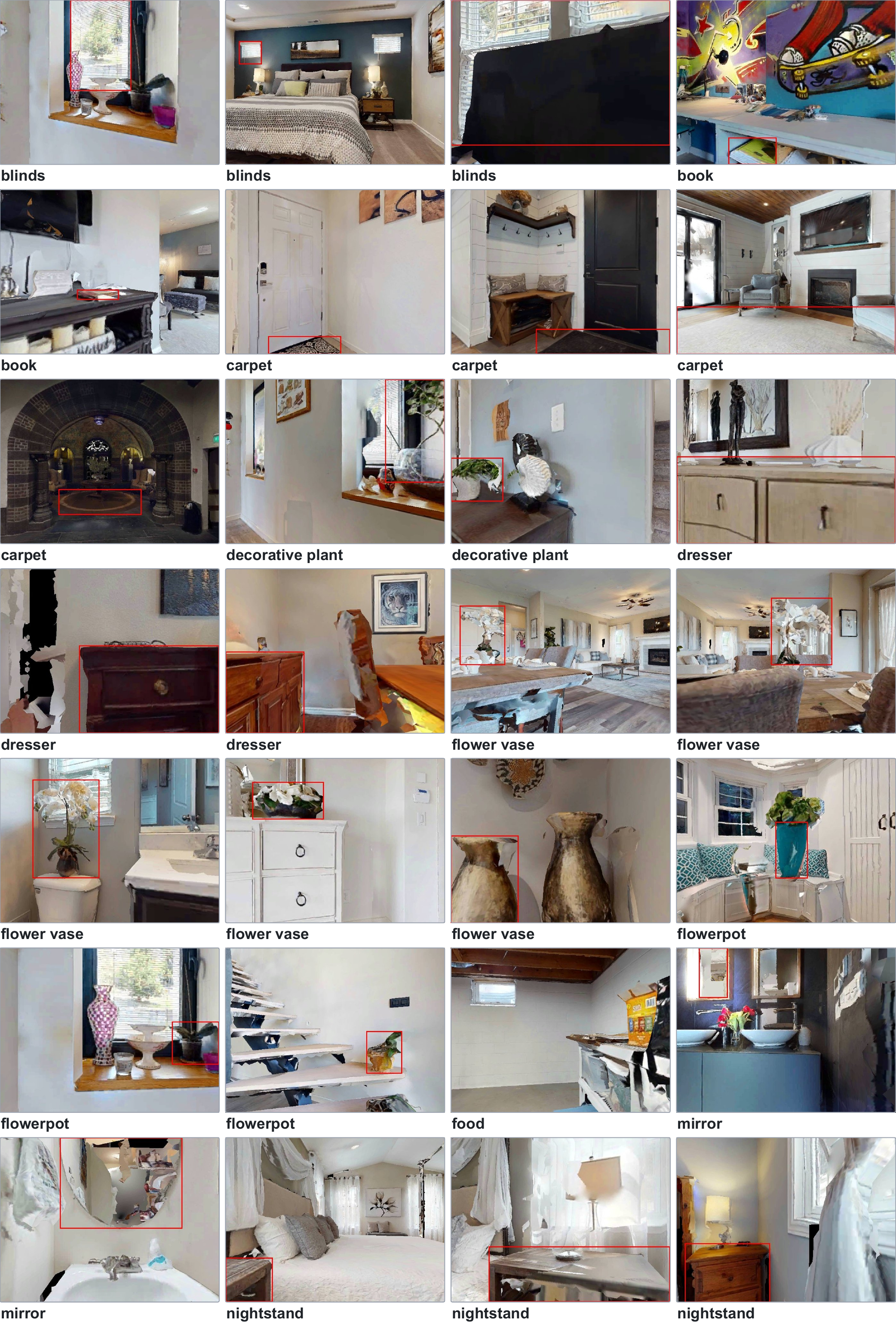}
\caption{\textbf{Annotation errors in HM3D-OVON (part 1 of 3).} These examples were identified by manually inspecting failed stops in our selected set of 300 episodes. Each tile is labeled with the requested object category.}
\label{fig:supp_ovon_catalog_a}
\end{figure*}

%% file: figures/appendix/supp_ovon_catalog_b.tex
\begin{figure*}[!t]
\centering
\includegraphics[width=0.8\textwidth]{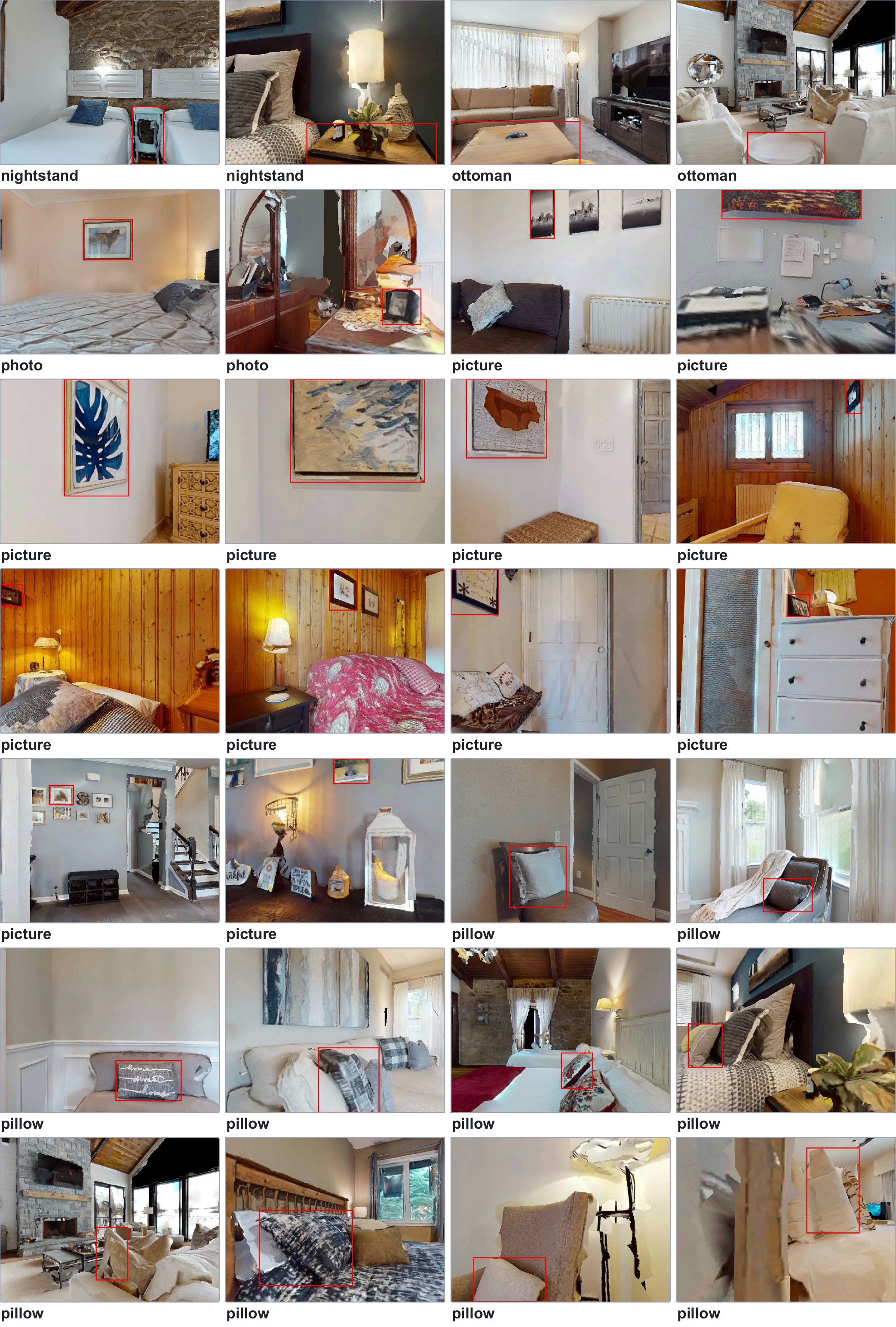}
\caption{\textbf{Annotation errors in HM3D-OVON (part 2 of 3).} These examples were identified by manually inspecting failed stops in our selected set of 300 episodes. Each tile is labeled with the requested object category.}
\label{fig:supp_ovon_catalog_b}
\end{figure*}
\begin{figure*}[!t]
\centering
\includegraphics[width=0.8\textwidth]{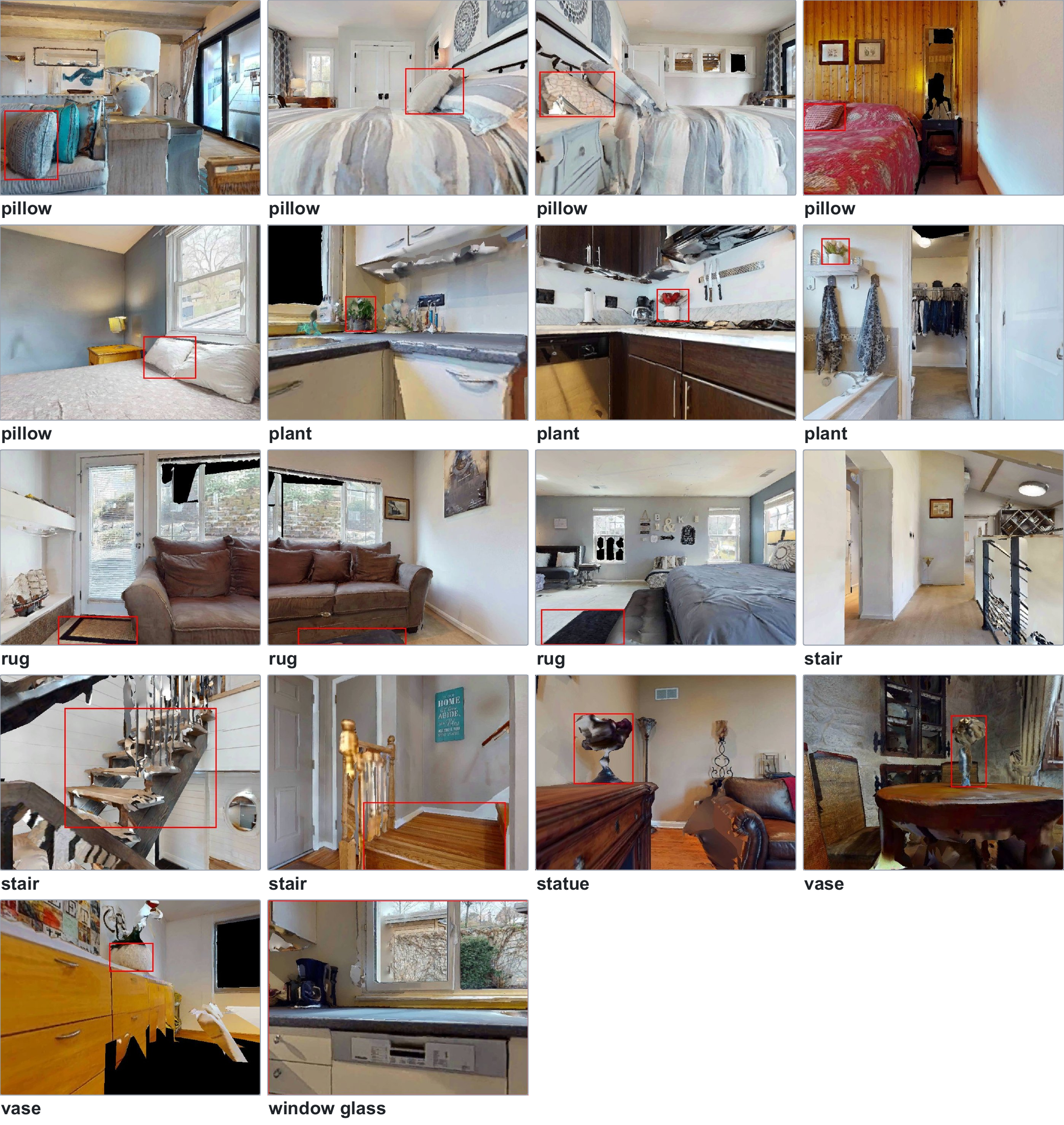}
\caption{\textbf{Annotation errors in HM3D-OVON (part 3 of 3).} These examples were identified by manually inspecting failed stops in our selected set of 300 episodes. Each tile is labeled with the requested object category.}
\label{fig:supp_ovon_catalog_c}
\end{figure*}

%% file: sec/appendix/18_inference_cost.tex
\subsection{Inference Cost}
\label{sec:supp_cost}

\cref{tab:supp_cost} compares \model and Action Chunk on R2R-CE using \astra and \opusfivefive. Action Chunk uses primitive action chunks without the map, detector, or movement tools (\cref{sec:supp_baselines}). We report per-episode averages, separating detection calls from navigation decisions. Token counts combine input and output tokens, including cached inputs, while model time sums the latency of all model calls.

\model achieves substantial gains in navigation success with limited additional model time (\cref{tab:supp_cost}). It adds only 24\,s per episode with \opusfivefive and reduces model time with \astra, although it uses 1.6--1.8 times as many tokens. Both models also require fewer navigation decisions and simulator steps. The reduction in executed actions suggests further potential for efficient real-world deployment by reducing the time spent on robot motion.

%% file: sec/appendix/14_annotation_errors.tex
\section{Annotation Errors in HM3D-OVON}
\label{sec:supp_ovon_annotations}

\input{tables/appendix/supp_ovon_annot}

\input{figures/appendix/supp_fail_hm3d}

\input{figures/appendix/supp_failure_types}
\input{figures/appendix/supp_scale_bars}

\input{figures/appendix/supp_fail_r2r}
\input{figures/appendix/supp_fail_r2r_opus}
\input{figures/appendix/supp_fail_rxr}
\input{figures/appendix/supp_fail_rxr_opus}

\input{figures/appendix/supp_fail_hm3d_opus}
\input{figures/appendix/supp_fail_ovon}

\input{figures/appendix/supp_fail_ovon_opus}
\input{figures/appendix/supp_fail_iin}
\input{figures/appendix/supp_fail_iin_opus}

\input{figures/appendix/supp_fail_goat}
\input{figures/appendix/supp_fail_goat_opus}

\input{figures/appendix/supp_scale_r2r}
\input{figures/appendix/supp_scale_ovon}

We observed object annotation errors in HM3D-OVON that can cause the evaluator to disagree with the agent's visual judgment.
An agent may correctly recognize and approach an object of the requested category yet be scored as unsuccessful if that instance is missing or mislabeled in the annotations.
Such episodes can appear to be perception or navigation failures despite correct recognition.

Annotation errors also affect the ground-truth perception ablation in \cref{tab:abl_oracle}, which obtains candidates from the same annotations used for evaluation.
Reaching an incorrectly labeled candidate can count as success even when its visual category does not match the goal.
Part of the improvement may therefore reflect agreement with annotation errors rather than better object recognition.
This distinction matters when comparing annotation-based candidates with predictions from visual observations.

Therefore, we further inspect failed-stop observations from all six navigators on our selected set of 300 HM3D-OVON episodes, checking whether the requested object is visible and correctly represented in the annotations.
As summarized in \cref{tab:supp_ovon_annot}, we verify 162 stops at real instances of the requested category that are not recognized as valid goals by the benchmark.
These cases account for 12--27\% of each navigator's failures, showing that annotation errors affect the evaluation of both open and frontier models.

Moreover, we present the 74 distinct objects in 20 categories identified through our manual review in \cref{fig:supp_ovon_catalog_a,fig:supp_ovon_catalog_b,fig:supp_ovon_catalog_c}.
Among these errors, 44 are reached by at least two navigators, showing that the same annotation errors can recur across models.
These examples include missing goal instances and inconsistent category labels.
Our findings call for more complete instance annotations and consistent category definitions, so that benchmark scores more faithfully reflect navigation performance.

%% file: tables/appendix/supp_ovon_annot.tex
\begin{table}[!t]
\centering

\caption{\textbf{Annotation errors in HM3D-OVON.} Share of each model's failures that are manually verified stops at real but unannotated goal instances.}
\label{tab:supp_ovon_annot}
\begin{tabular*}{\linewidth}{@{\extracolsep{\fill}}lclc@{}}
\toprule
Model & Share & Model & Share \\
\midrule
\qwennine & 12\% & \opusfive & 25\% \\
\qwentwoseven & 22\% & \opusfivefive & 27\% \\
\gptfivesix & 24\% & \astra & 26\% \\
\bottomrule
\end{tabular*}
\end{table}

%% file: figures/appendix/supp_fail_hm3d.tex
\begin{figure}[!t]
\centering
\includegraphics[width=\linewidth]{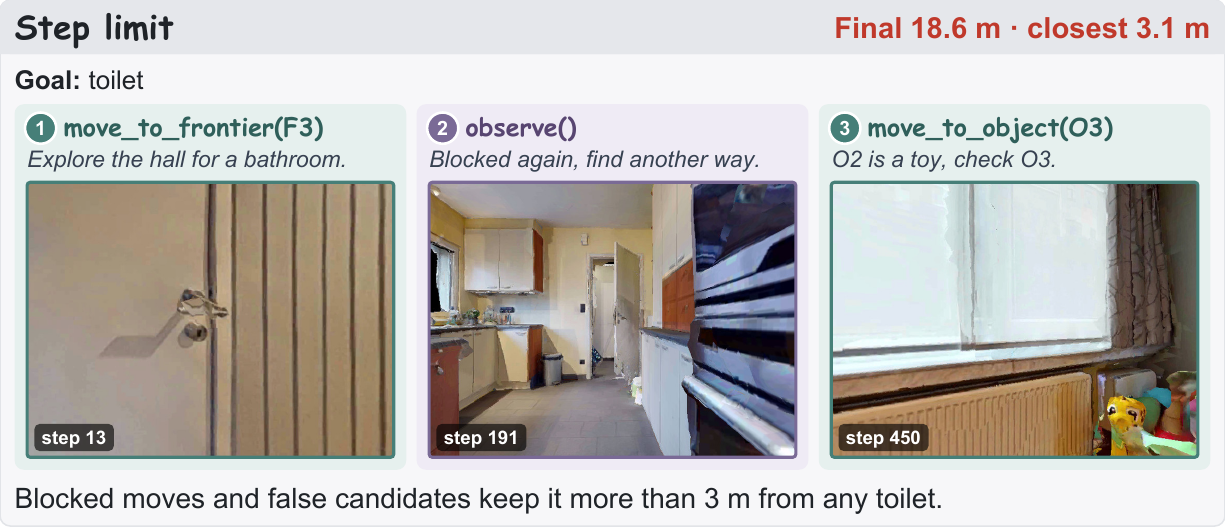}
\caption{\textbf{Failure examples of \astra step limit failure on HM3D v2.} \astra exhausts the budget searching a large house, with repeated blocked moves and false candidates.}
\label{fig:supp_fail_hm3d}
\end{figure}

%% file: figures/appendix/supp_failure_types.tex
\begin{figure*}[!t]
\centering
\includegraphics[width=\textwidth]{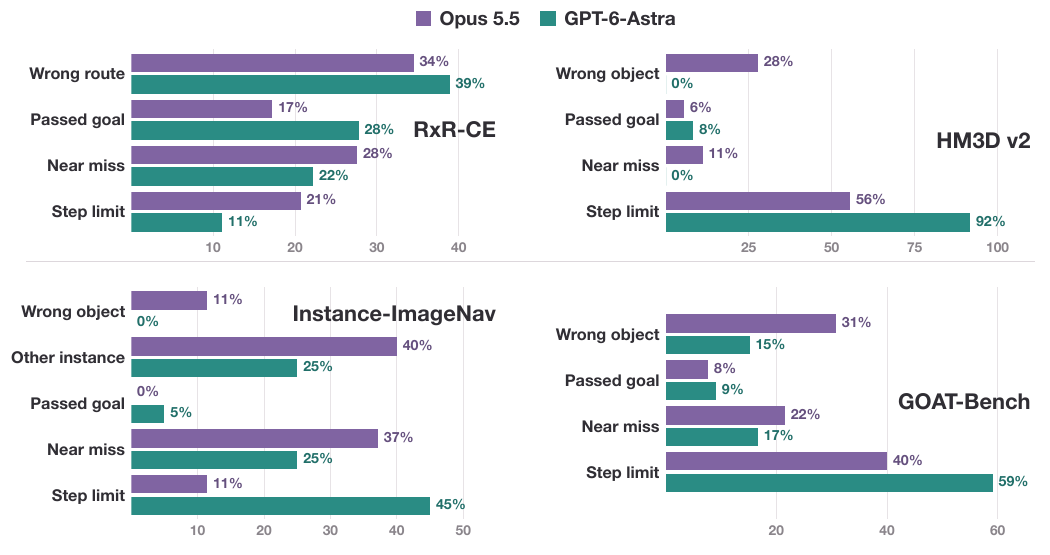}
\caption{\textbf{Failure types across benchmarks.} Failure shares vary across tasks, with step limits dominating HM3D v2 and GOAT-Bench. On Instance-ImageNav, we analyze 100 episodes sampled from full 300 episodes.}
\label{fig:supp_failure_types}
\end{figure*}

%% file: figures/appendix/supp_scale_bars.tex
\begin{figure*}[!t]
\centering
\includegraphics[width=\textwidth]{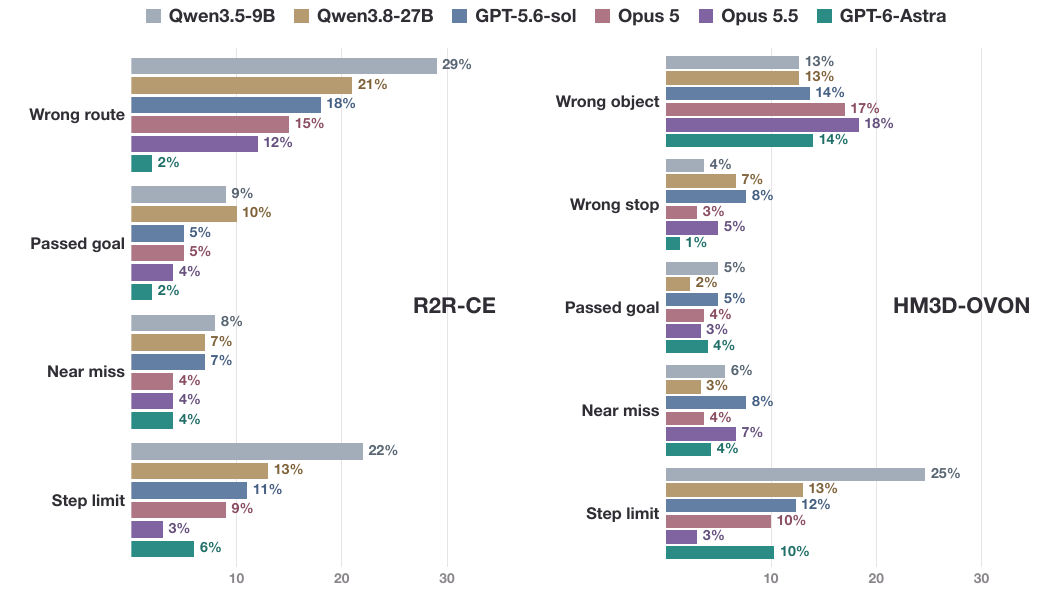}
\caption{\textbf{Failure types across navigator models.} Each failure type is reported as a percentage of all evaluated episodes, showing clearer gains in route following than in goal verification.}
\label{fig:supp_scale_bars}
\end{figure*}

%% file: figures/appendix/supp_fail_r2r.tex
\begin{figure*}[!t]
\centering
\includegraphics[width=\textwidth]{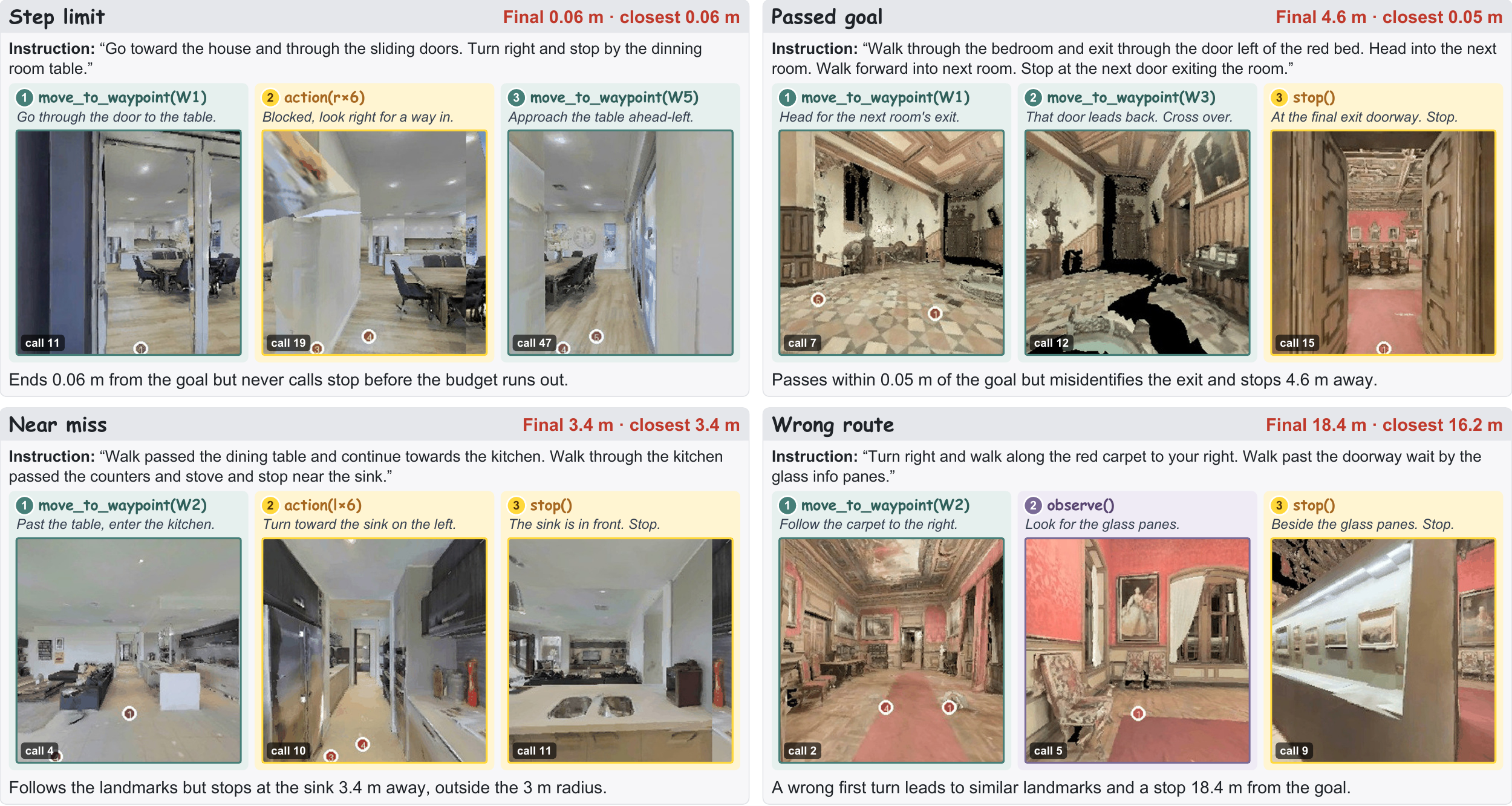}
\caption{\textbf{Failure examples of \astra on R2R-CE.} We show one example each of step limit, passed goal, near miss, and wrong route failures. In three of the four cases \astra reaches the goal area but misjudges where the route ends or runs out of steps before it stops. In the last one, a wrong first turn leads it to a similar place.}
\label{fig:supp_fail_r2r}
\end{figure*}

%% file: figures/appendix/supp_fail_r2r_opus.tex
\begin{figure*}[!t]
\centering
\includegraphics[width=\textwidth]{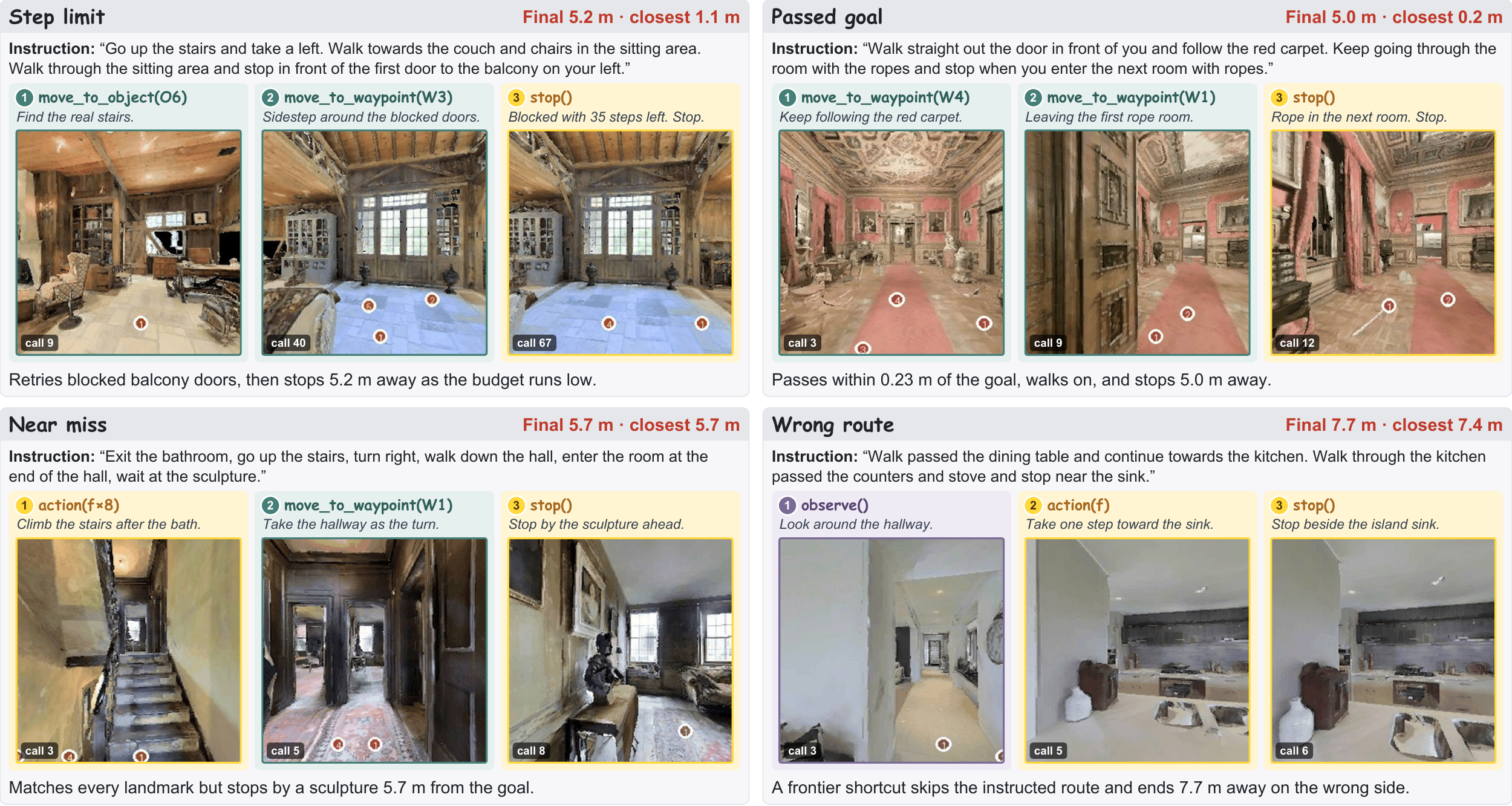}
\caption{\textbf{Failure examples of \opusfivefive on R2R-CE.} We show one example each of step limit, passed goal, near miss, and wrong route failures. \opusfivefive matches the instructed landmarks but stops at the wrong place along the route, after walking past the goal, retrying blocked moves, or taking a shortcut that skips part of the route.}
\label{fig:supp_fail_r2r_opus}
\end{figure*}

%% file: figures/appendix/supp_fail_rxr.tex
\begin{figure*}[!t]
\centering
\includegraphics[width=\textwidth]{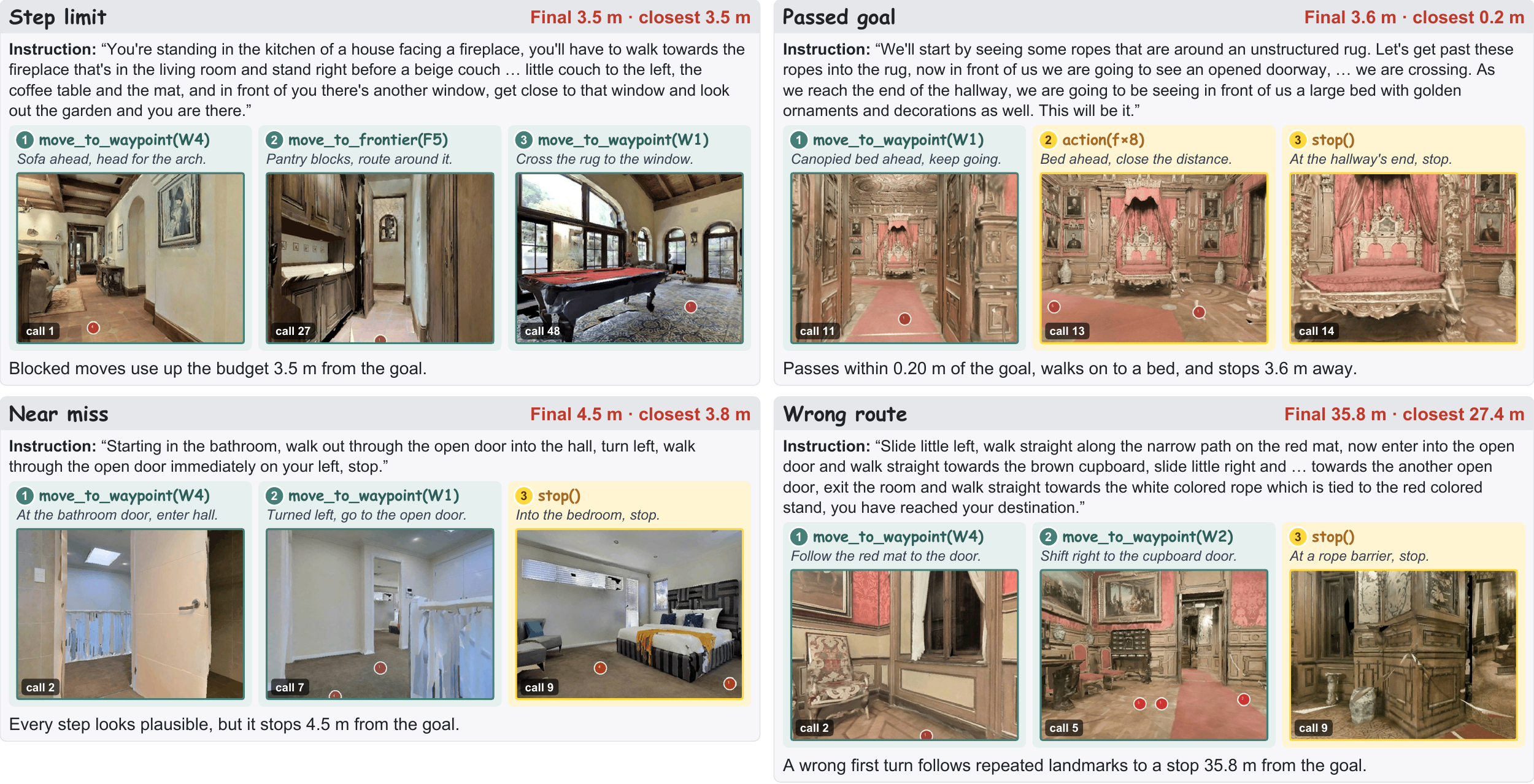}
\caption{\textbf{Failure examples of \astra on RxR-CE.} We show one example each of step limit, passed goal, near miss, and wrong route failures. \astra loses steps to blocked moves on long routes, and repeated landmarks such as similar red mats and doorways mislead it about where the route ends.}
\label{fig:supp_fail_rxr}
\end{figure*}

%% file: figures/appendix/supp_fail_rxr_opus.tex
\begin{figure*}[!t]
\centering
\includegraphics[width=\textwidth]{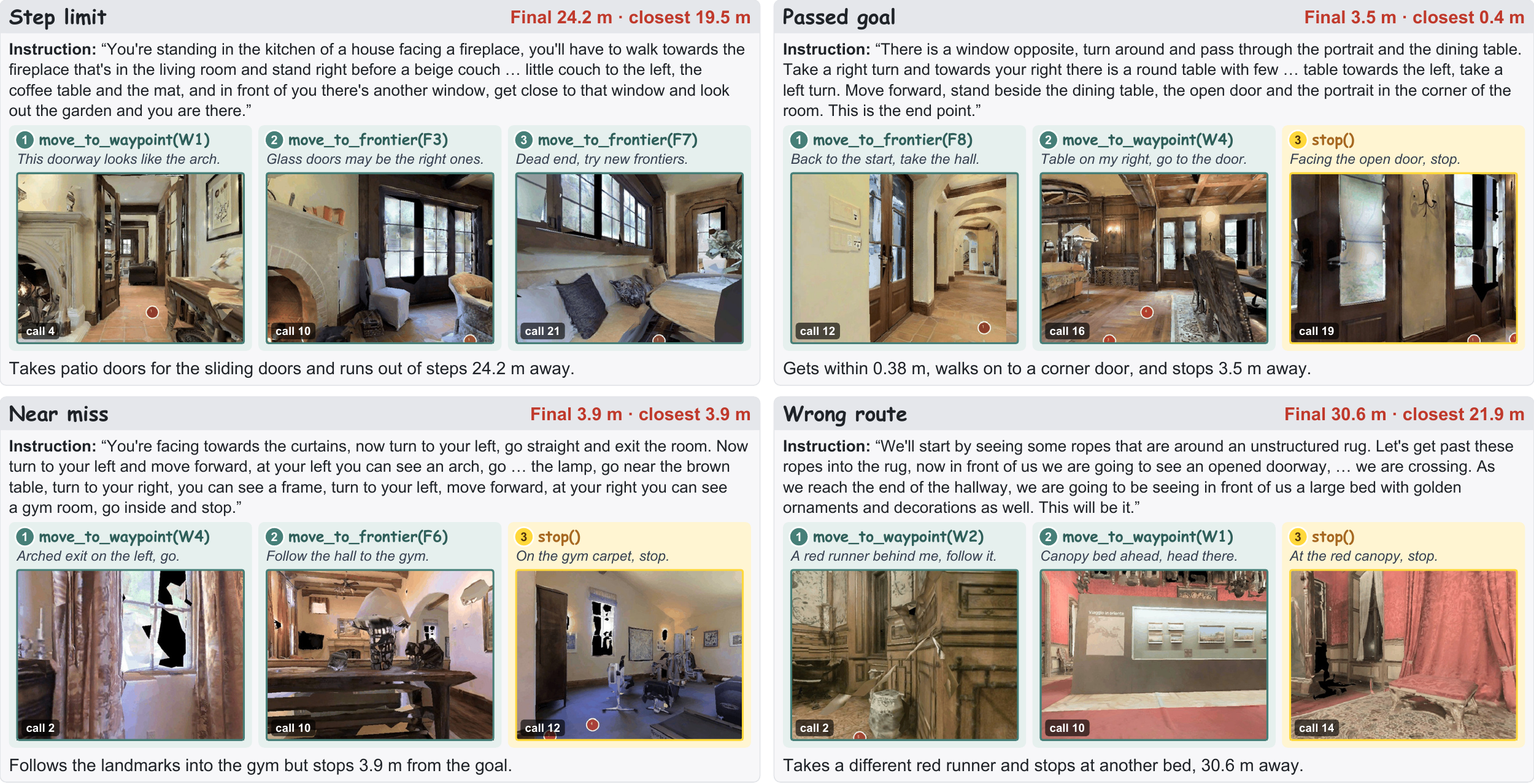}
\caption{\textbf{Failure examples of \opusfivefive on RxR-CE.} We show one example each of step limit, passed goal, near miss, and wrong route failures. \opusfivefive follows plausible landmark chains, but similar-looking doors, runners and rooms lead it past the goal or to the wrong endpoint.}
\label{fig:supp_fail_rxr_opus}
\end{figure*}

%% file: figures/appendix/supp_fail_hm3d_opus.tex
\begin{figure*}[!t]
\centering
\includegraphics[width=\textwidth]{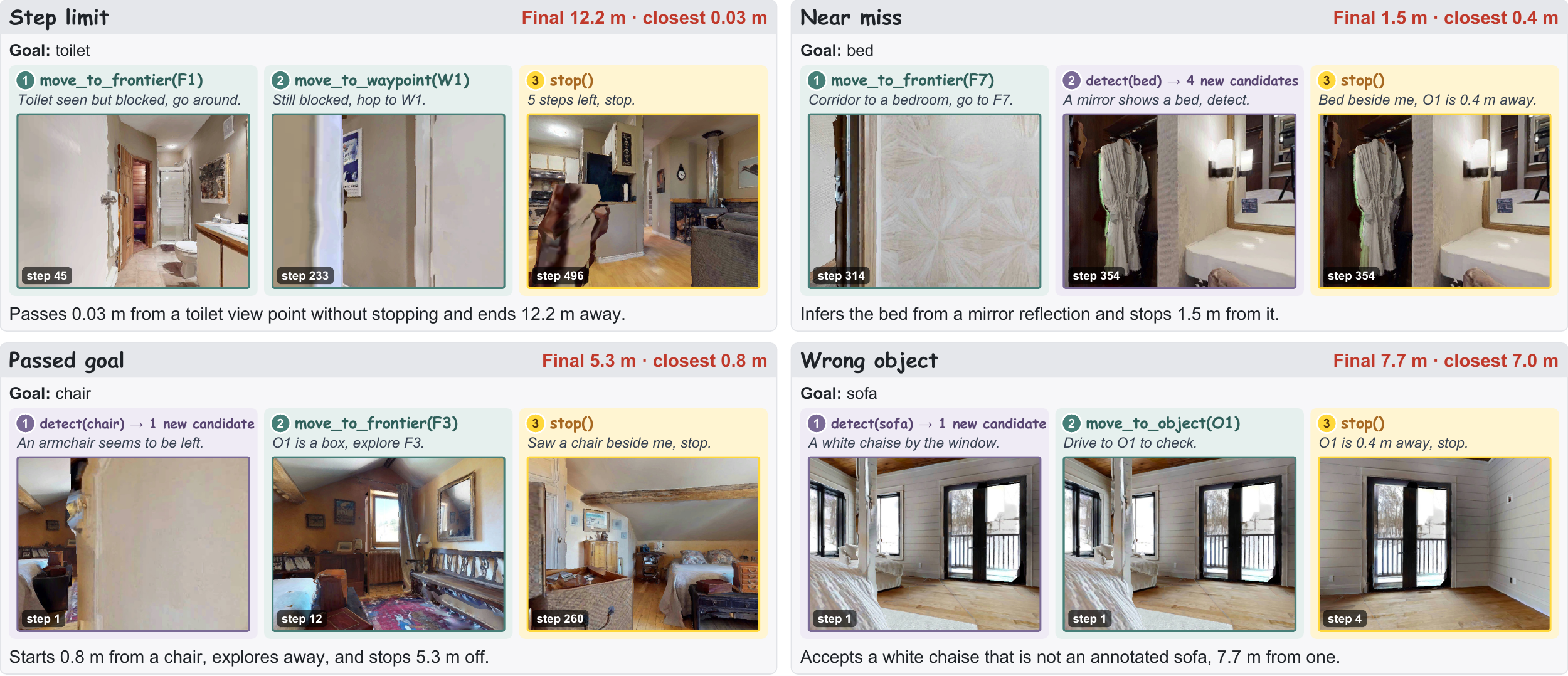}
\caption{\textbf{Failure examples of \opusfivefive on HM3D v2.} We show one example each of step limit, near miss, passed goal, and wrong object failures. \opusfivefive often sees the goal early, but blocked moves, misleading detector candidates, and indirect evidence such as a mirror reflection keep it from stopping at the goal.}
\label{fig:supp_fail_hm3d_opus}
\end{figure*}

%% file: figures/appendix/supp_fail_ovon.tex
\begin{figure*}[!t]
\centering
\includegraphics[width=\textwidth]{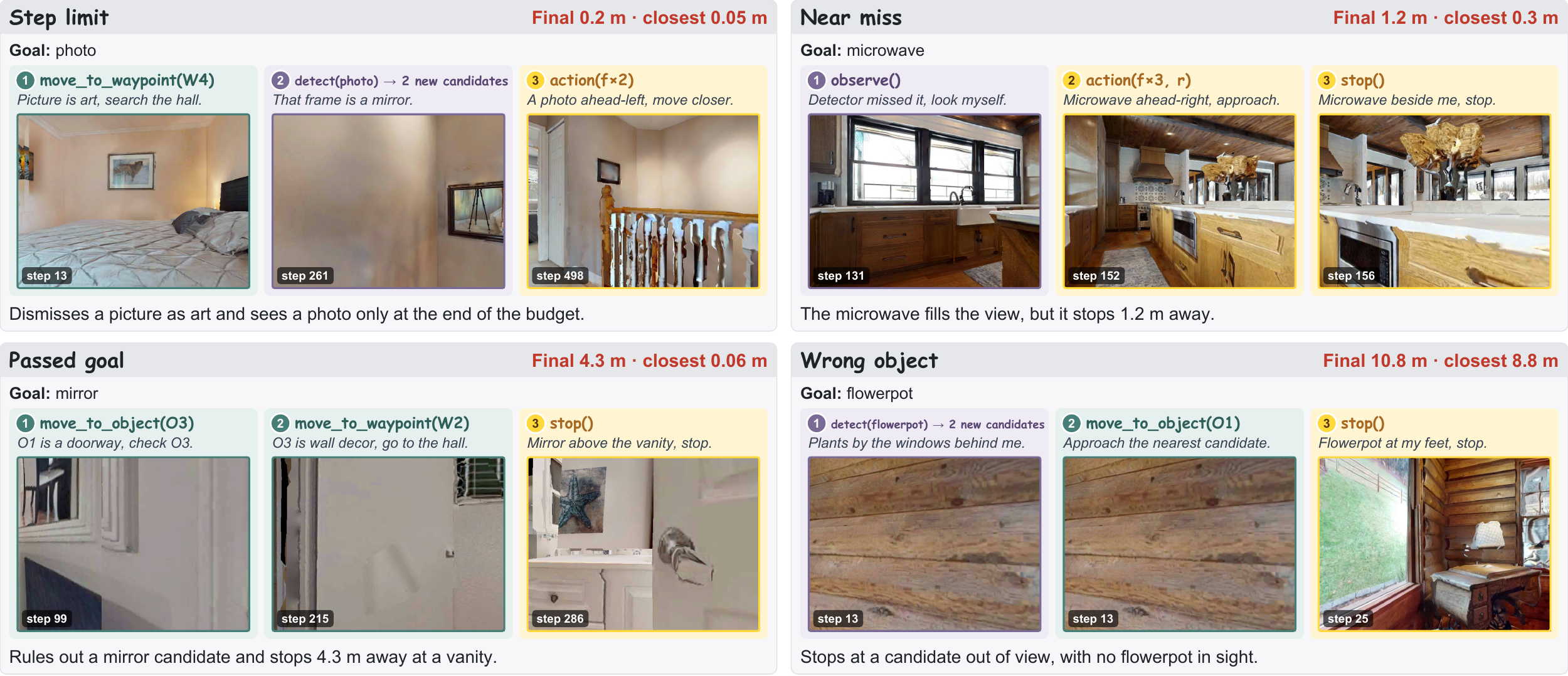}
\caption{\textbf{Failure examples of \astra on HM3D-OVON.} We show one example each of step limit, near miss, passed goal, and wrong object failures. Most of these failures come from judging a candidate wrongly, rejecting the right object or accepting one that is out of view.}
\label{fig:supp_fail_ovon}
\end{figure*}

%% file: figures/appendix/supp_fail_ovon_opus.tex
\begin{figure*}[!t]
\centering
\includegraphics[width=\textwidth]{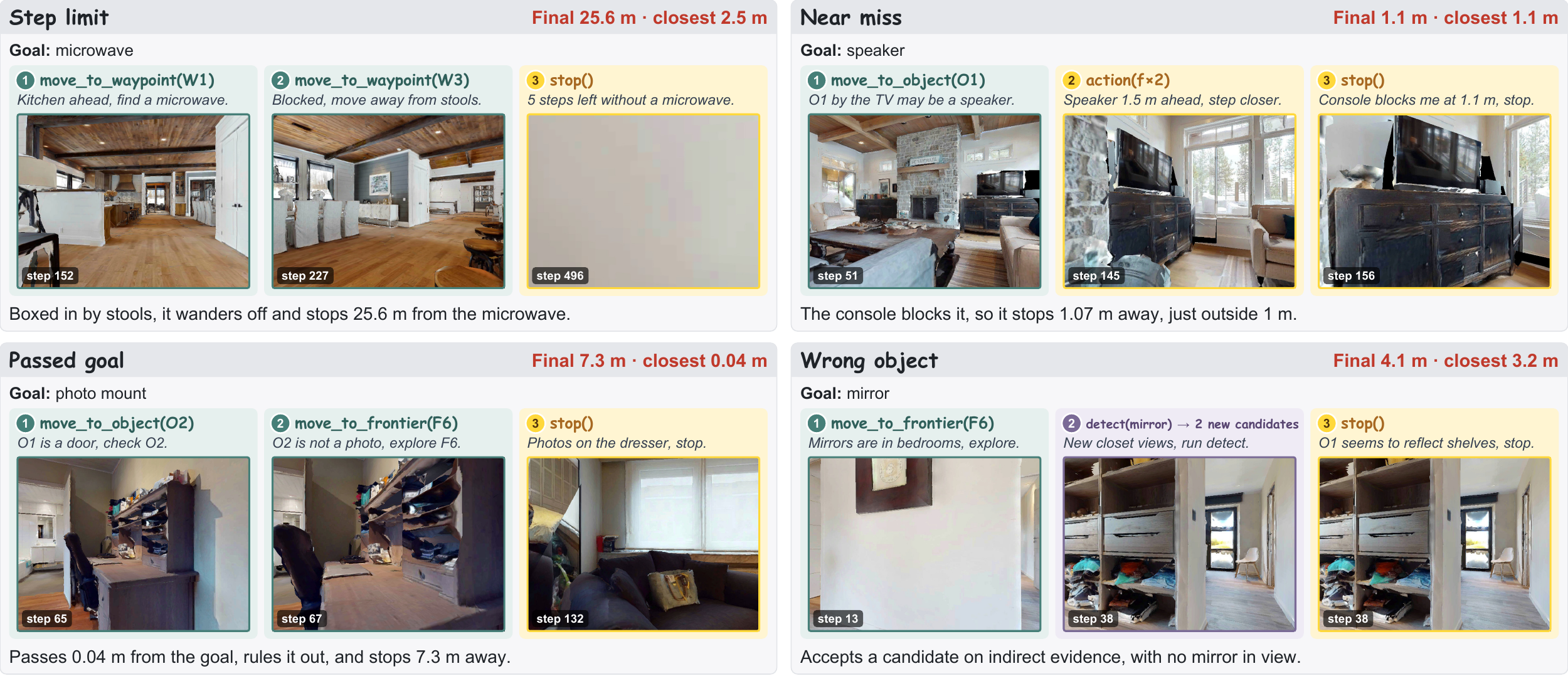}
\caption{\textbf{Failure examples of \opusfivefive on HM3D-OVON.} We show one example each of step limit, near miss, passed goal, and wrong object failures. \opusfivefive rejects a correct candidate and accepts another on indirect evidence, while furniture blocks its approach in the step-limit and near-miss cases.}
\label{fig:supp_fail_ovon_opus}
\end{figure*}

%% file: figures/appendix/supp_fail_iin.tex
\begin{figure*}[!t]
\centering
\includegraphics[width=\textwidth]{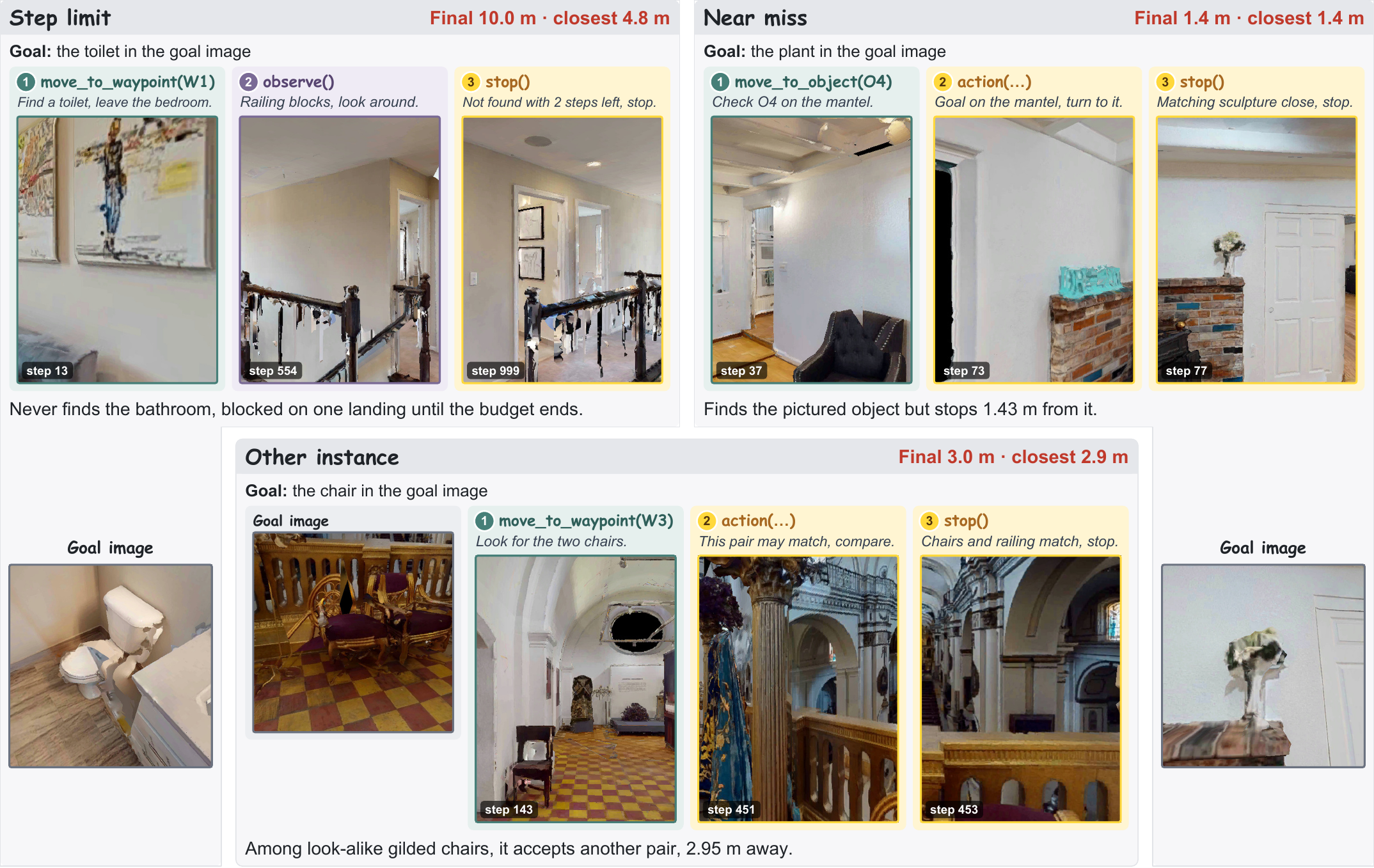}
\caption{\textbf{Failure examples of \astra on Instance-ImageNav.} We show one example each of step limit, near miss, and other instance failures. \astra recognizes the pictured instance when it sees it but can stop just short of it; look-alike instances and blocked routes cause the other failures.}
\label{fig:supp_fail_iin}
\end{figure*}

%% file: figures/appendix/supp_fail_iin_opus.tex
\begin{figure*}[!t]
\centering
\includegraphics[width=\textwidth]{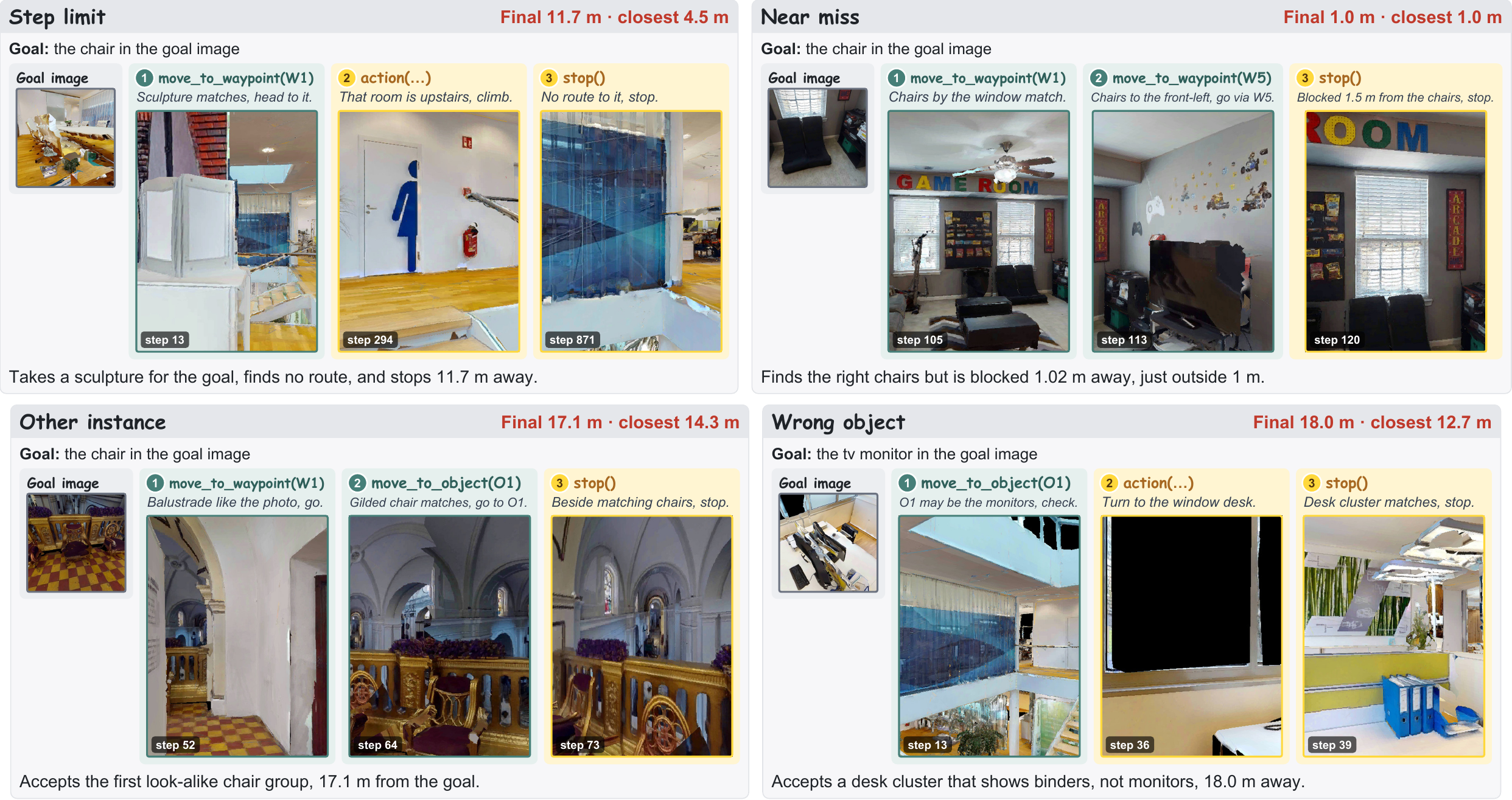}
\caption{\textbf{Failure examples of \opusfivefive on Instance-ImageNav.} We show one example each of step limit, near miss, other instance, and wrong object failures. \opusfivefive tends to accept the first object that resembles the goal image, which fails with many look-alike objects.}
\label{fig:supp_fail_iin_opus}
\end{figure*}

%% file: figures/appendix/supp_fail_goat.tex
\begin{figure*}[!t]
\centering
\includegraphics[width=\textwidth]{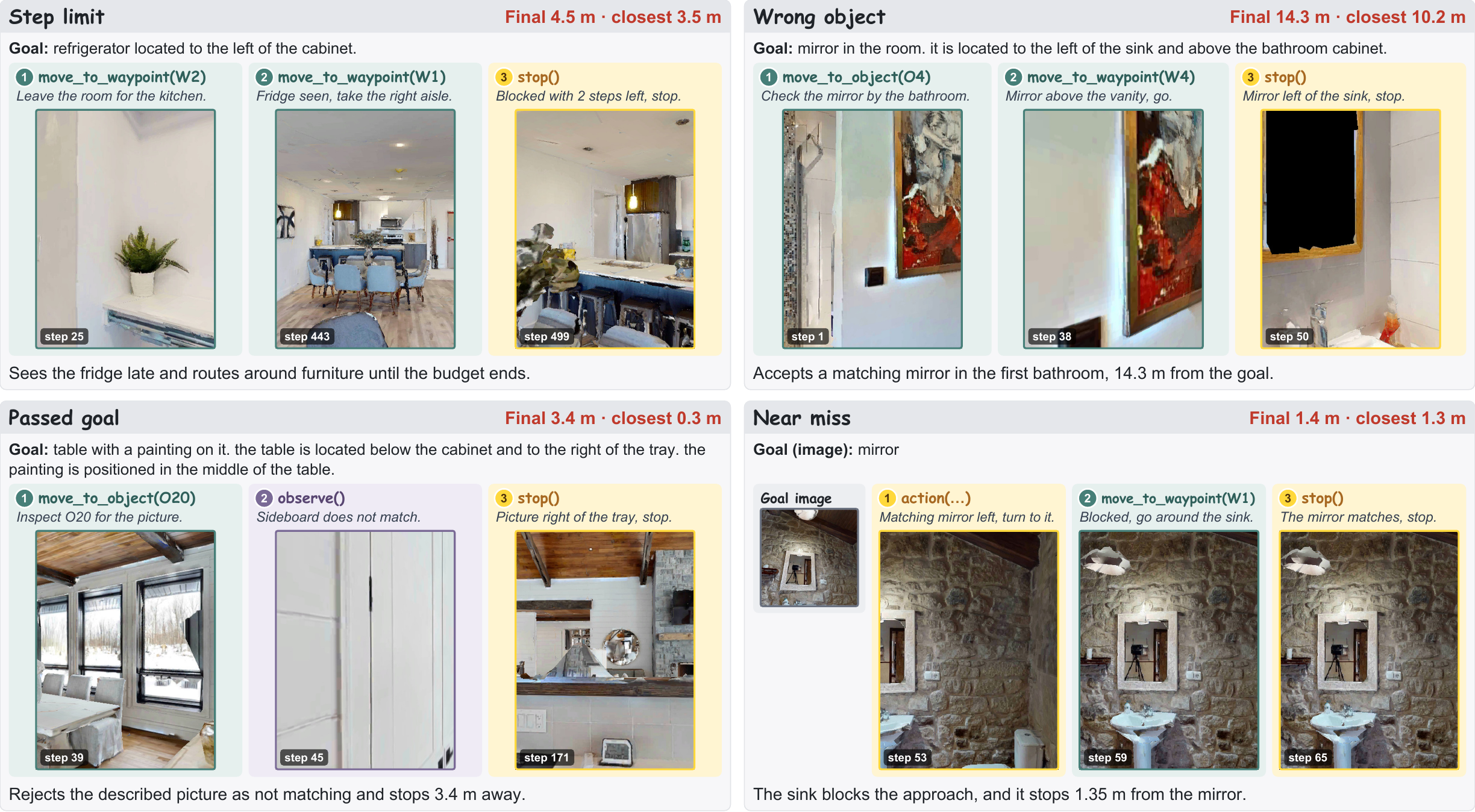}
\caption{\textbf{Failure examples of \astra on GOAT-Bench.} We show one example each of step limit, near miss, passed goal, and wrong object failures. Description subtasks are the hardest: \astra matches a description too literally or accepts the first object that fits, and furniture blocks its approach in other cases.}
\label{fig:supp_fail_goat}
\end{figure*}

%% file: figures/appendix/supp_fail_goat_opus.tex
\begin{figure*}[!t]
\centering
\includegraphics[width=\textwidth]{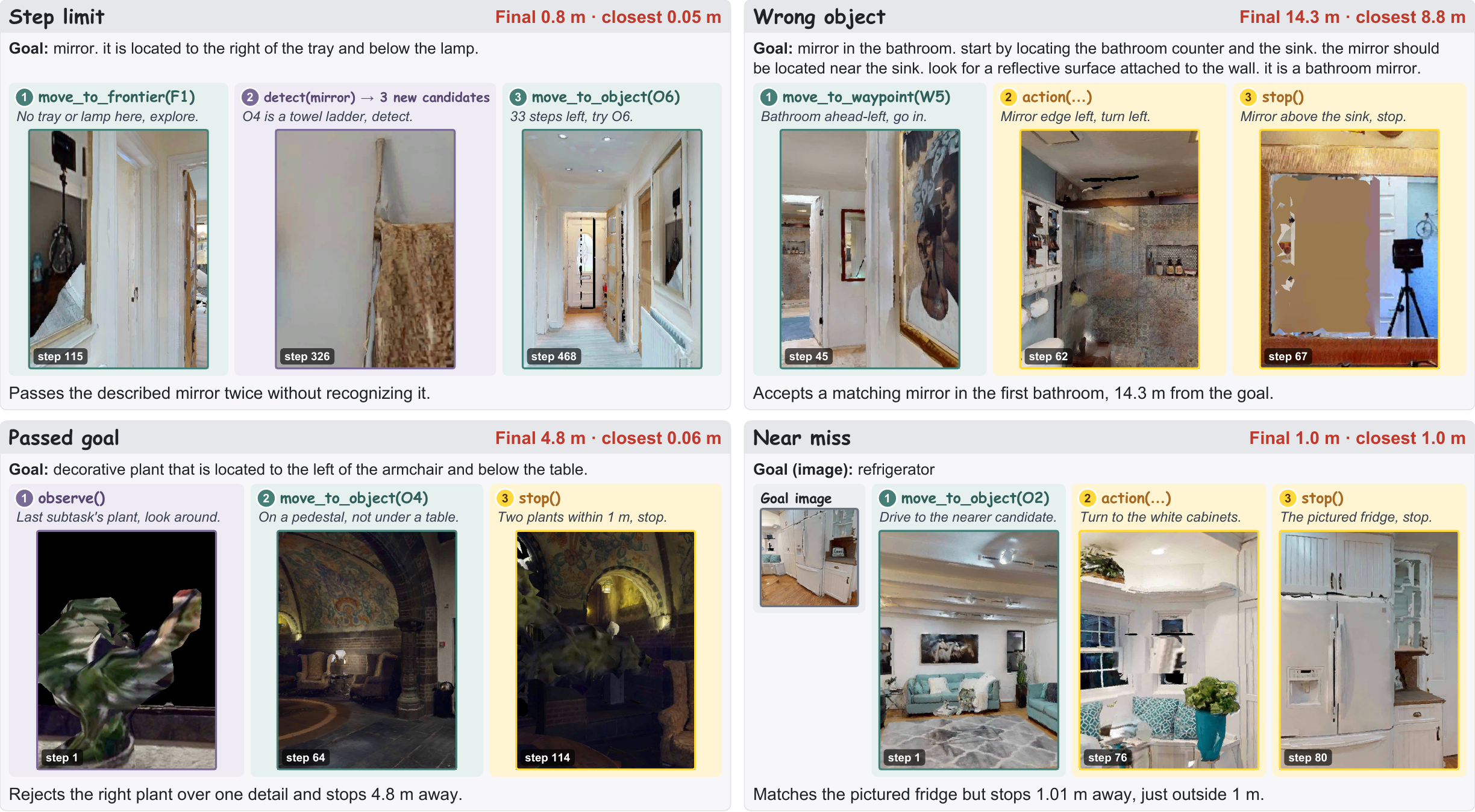}
\caption{\textbf{Failure examples of \opusfivefive on GOAT-Bench.} We show one example each of step limit, near miss, passed goal, and wrong object failures. \opusfivefive recognizes images well but misjudges descriptions, rejecting the right object or accepting the first one that fits.}
\label{fig:supp_fail_goat_opus}
\end{figure*}

%% file: figures/appendix/supp_scale_r2r.tex
\begin{figure*}[!t]
\centering
\includegraphics[width=\textwidth]{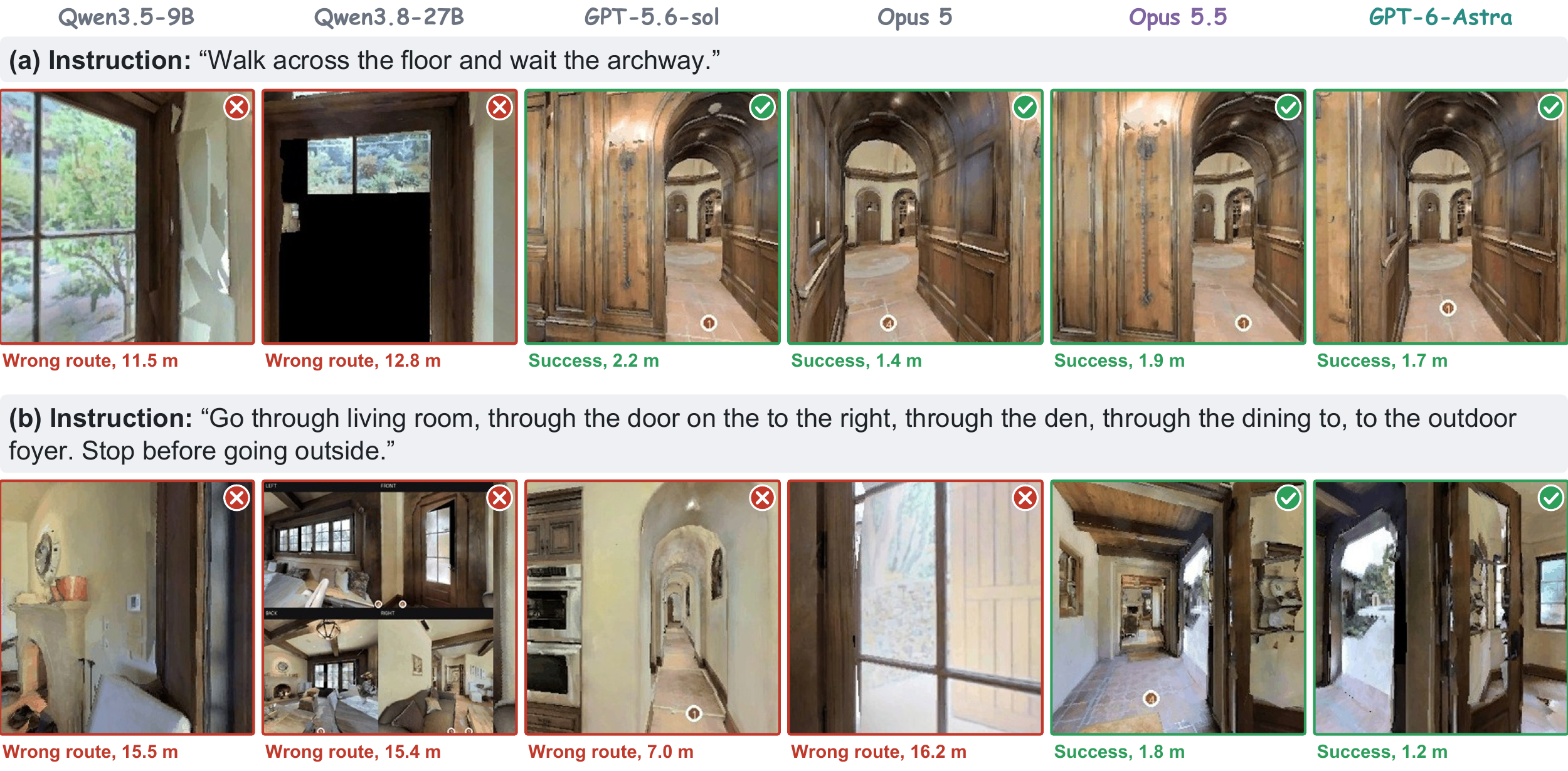}
\caption{\textbf{R2R-CE cases across models.} Each row compares six models on the same instruction, showing the final-call view, outcome, and final goal distance. The cases illustrate differences in identifying the intended landmark and recognizing the correct endpoint.}
\label{fig:supp_scale_r2r}
\end{figure*}

%% file: figures/appendix/supp_scale_ovon.tex
\begin{figure*}[!t]
\centering
\includegraphics[width=\textwidth]{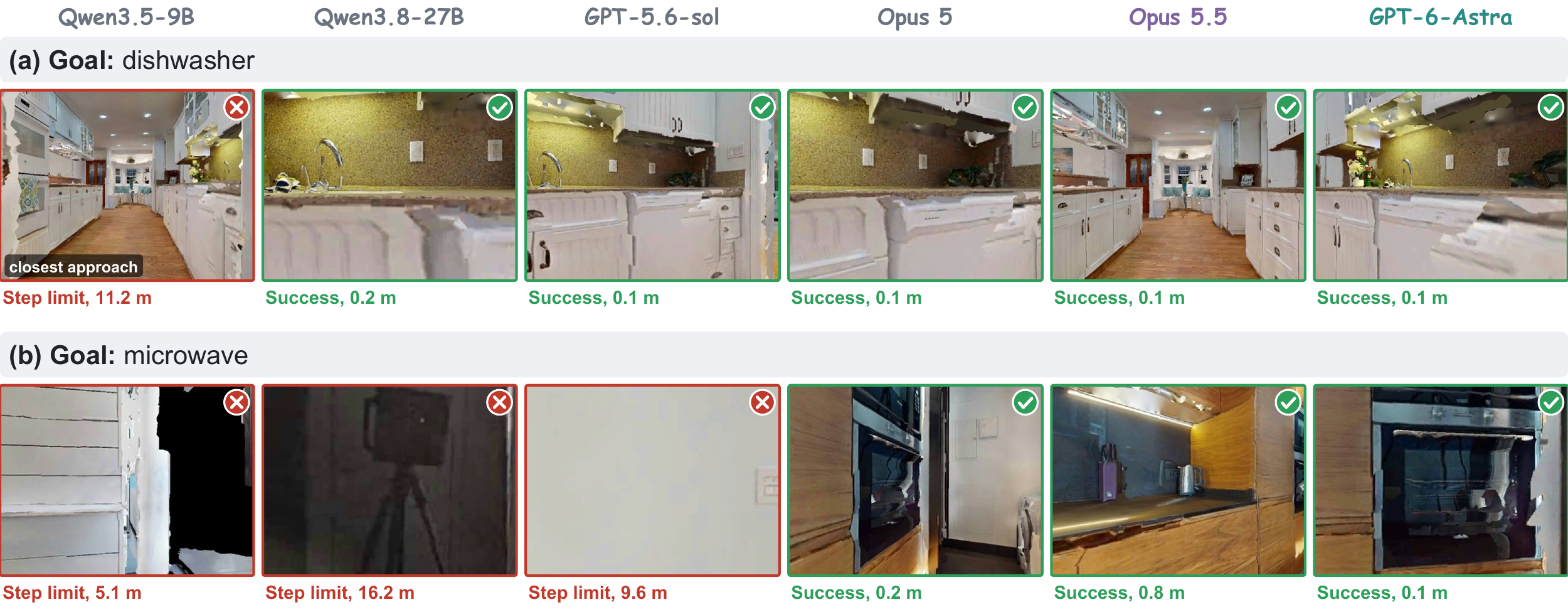}
\caption{\textbf{HM3D-OVON cases across models.} Each row compares six models on the same object goal, showing the outcome and final goal distance alongside the final-call view or the labeled closest approach. The dishwasher and microwave cases illustrate differences in object detection and exploration.}
\label{fig:supp_scale_ovon}
\end{figure*}

%% file: sec/appendix/15_failure_analysis.tex
\section{Failure Type Analysis}
\label{sec:supp_failure_types}
We conduct a preliminary failure type analysis in \cref{fig:failures}. In this section, we further examine failure types across benchmarks and navigator capabilities, complementing previous results, and provide visualization and cases.

\input{figures/appendix/real_blue}

\subsection{Failure Type across Benchmarks}
\label{sec:supp_failure_all}
In \cref{fig:failures}, we analyze the remaining failures of \opusfivefive and \astra on R2R-CE and HM3D-OVON.
Here, we extend this analysis to four additional benchmarks.
\cref{fig:supp_failure_types} reports each failure type as a share of failures on RxR-CE, HM3D v2, Instance-ImageNav, and GOAT-Bench, excluding manually verified annotation errors. On instruction following, a failure counts as a \emph{step limit} if the agent does not stop or attributes its stop to the step budget, as \emph{passed goal} if it came within 3\,m of the endpoint but stopped farther away, as \emph{near miss} if it stopped 3--6\,m away, and as \emph{wrong route} otherwise. On goal search, \emph{near miss} means stopping within 2\,m of a goal, \emph{passed goal} means coming within 1\,m of a goal before stopping elsewhere, \emph{other instance} means stopping at another instance of the goal category, and \emph{wrong object} covers the remaining stops.
Wrong routes are the largest category on RxR-CE for both navigators, whereas step limits dominate HM3D v2 and GOAT-Bench.
On Instance-ImageNav, \opusfivefive most often accepts another instance of the requested category, while \astra more often exhausts its step budget.
These differences show that remaining challenges vary with the task, from following the correct route and distinguishing similar instances to reaching and verifying goals within budget.

We present \astra's R2R-CE failure cases in \cref{fig:supp_fail_r2r}. These highlight difficulties in tracking the instructed route and recognizing its endpoint.
\cref{fig:supp_fail_r2r_opus} presents the corresponding cases for \opusfivefive. Skipped landmarks and inaccurate stopping decisions can prevent successful completion.
On RxR-CE, \cref{fig:supp_fail_rxr} shows \astra's failures under longer instructions. Repeated landmarks and blocked routes complicate route tracking.
\cref{fig:supp_fail_rxr_opus} presents \opusfivefive's RxR-CE failures. Misinterpreting landmarks can redirect the search and exhaust the step budget.

\input{figures/appendix/supp_case_r2r}

\input{figures/appendix/supp_case_rxr}

\input{figures/appendix/supp_case_hm3d}

\input{figures/appendix/supp_case_ovon_q27}

\input{figures/appendix/supp_case_ovon_q9}

\input{figures/appendix/supp_case_ovon_astra}

\input{figures/appendix/supp_case_iin}

\input{figures/appendix/supp_case_goat}

For HM3D v2, we show a failure case of \astra in \cref{fig:supp_fail_hm3d}. It illustrates unsuccessful exploration in a large house.
\cref{fig:supp_fail_hm3d_opus} presents the cases for \opusfivefive. Finding the goal does not guarantee success when the final approach remains blocked.
On HM3D-OVON, \cref{fig:supp_fail_ovon,fig:supp_fail_ovon_opus} present failures of \astra and \opusfivefive, respectively. These highlight difficulties in recognizing nearby goals, verifying uncertain candidates, and stopping at the right time.

We present \astra's Instance-ImageNav failures in \cref{fig:supp_fail_iin}. Similar objects can cause instance confusion even after comparing several candidates.
\cref{fig:supp_fail_iin_opus} shows the corresponding cases for \opusfivefive. Matching the category and appearance alone can be insufficient to identify the exact goal instance.
On GOAT-Bench, \cref{fig:supp_fail_goat} presents \astra's failures across goal formats. Long searches and blocked approaches can prevent completion within budget.
\cref{fig:supp_fail_goat_opus} shows \opusfivefive's GOAT-Bench failures. Description matching and timely stopping remain difficult even with a plausible goal nearby.
Together, these cases highlight the need to track navigation progress and verify the specific goal before stopping.

\subsection{Failure Type across Models}
\label{sec:supp_scale}
We further examine how failure types vary across models.
\cref{fig:supp_scale_bars} reports the failure types of six models on the same R2R-CE and HM3D-OVON episodes, as percentages of all evaluated episodes.
On R2R-CE, wrong-route failures fall from 29 episodes with \qwennine to two with \astra, and step limit failures also become less common with stronger models.
On HM3D-OVON, the trend is less consistent: stops at incorrect candidates account for around 13--18\% of episodes across models, and some involve possible unannotated goals.
These results suggest clearer gains in route following and exploration than in goal verification.

We compare the models on the same R2R-CE cases in \cref{fig:supp_scale_r2r}. These illustrate differences in identifying the intended landmark and recognizing the correct endpoint.
\cref{fig:supp_scale_ovon} presents the corresponding comparison on HM3D-OVON. These cases show how missed detections and incomplete exploration can prevent models from reaching the goal.
Together, these cases highlight the value of tracking task progress and gathering visual evidence before deciding where to move or stop.

%% file: figures/appendix/real_blue.tex
\begin{figure*}[!t]
\centering
\includegraphics[width=\textwidth]{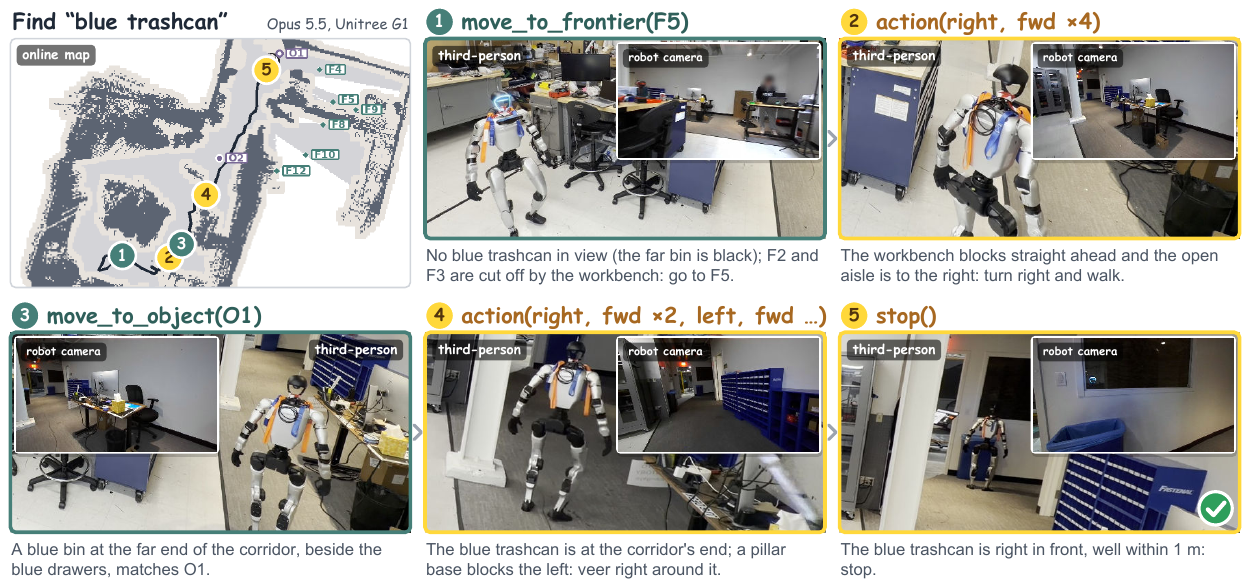}
\caption{\textbf{Real-robot navigation with \opusfivefive.} On a Unitree G1, \model combines movement tools with primitive actions to bypass obstacles and reach the blue trashcan.}
\label{fig:real_blue}
\end{figure*}

%% file: figures/appendix/supp_case_r2r.tex
\begin{figure*}[!t]
\centering
\includegraphics[width=\textwidth]{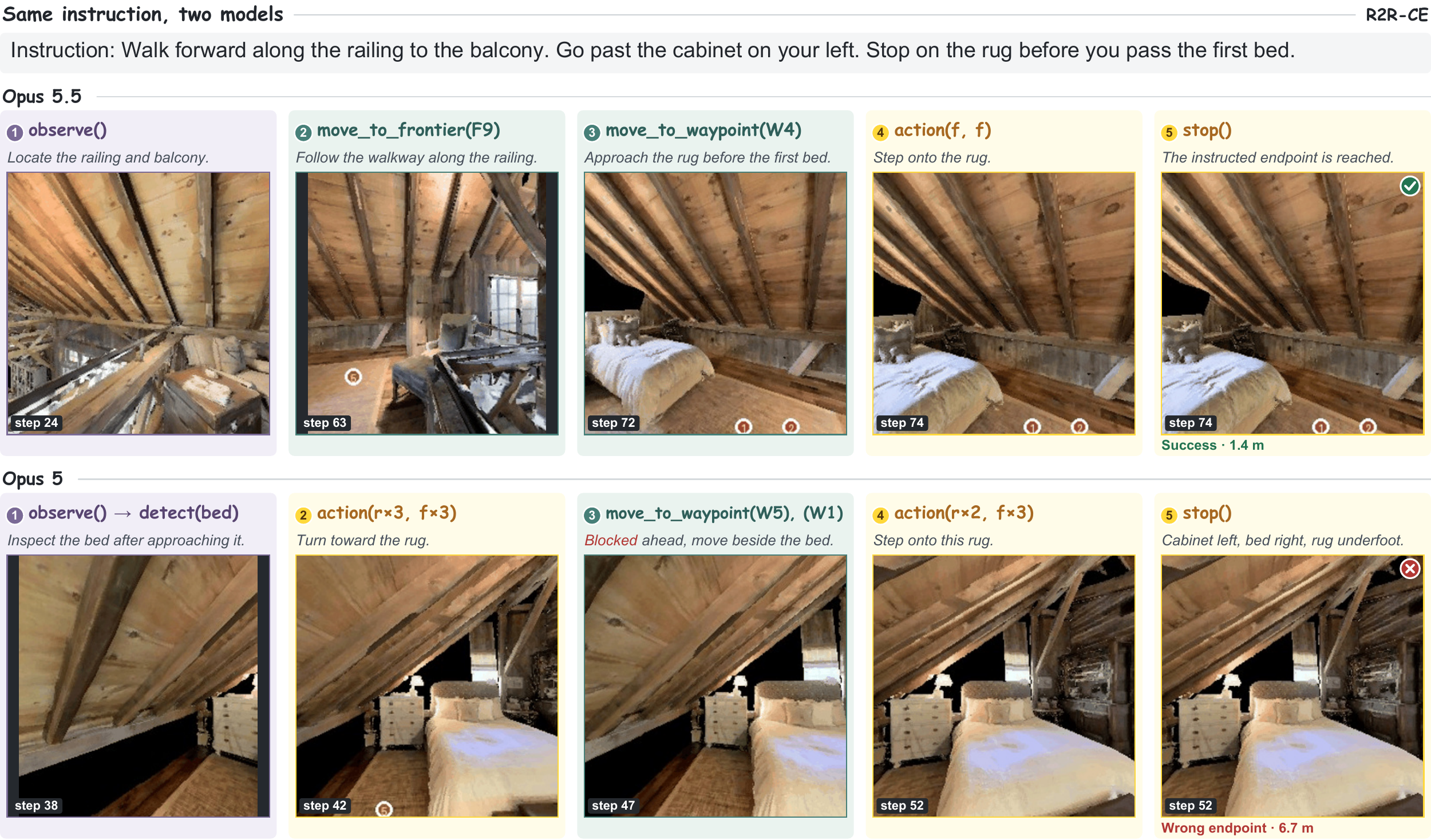}
\caption{\textbf{Comparison of route choices on R2R-CE.} Given the same instruction, \opusfivefive follows the railing and reaches the correct rug, whereas \opusfive stops beside a nearby bed without completing the prescribed route. The comparison highlights the importance of following the route rather than matching only the final landmark.}
\label{fig:supp_case_r2r}
\end{figure*}

%% file: figures/appendix/supp_case_rxr.tex
\begin{figure*}[!t]
\centering
\includegraphics[width=\textwidth]{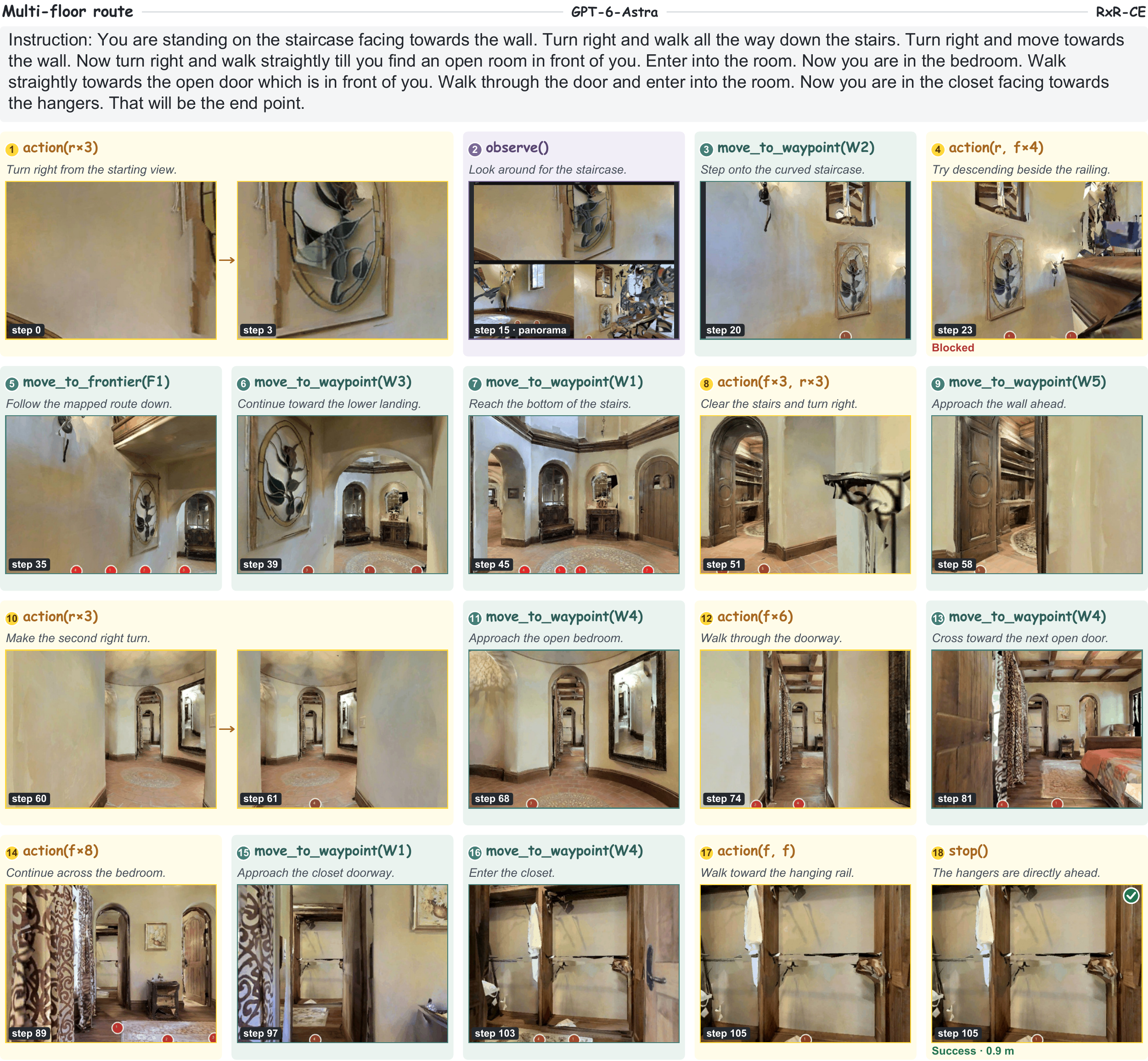}
\caption{\textbf{Multi-floor navigation on RxR-CE.} \astra combines movement tools with primitive actions to descend the staircase, cross the bedroom, and stop inside the closet facing the hangers. The sequence illustrates how the shared tool set supports a long instruction spanning multiple rooms and floors.}
\label{fig:supp_case_rxr}
\end{figure*}

%% file: figures/appendix/supp_case_hm3d.tex
\begin{figure*}[!t]
\centering
\includegraphics[width=\textwidth]{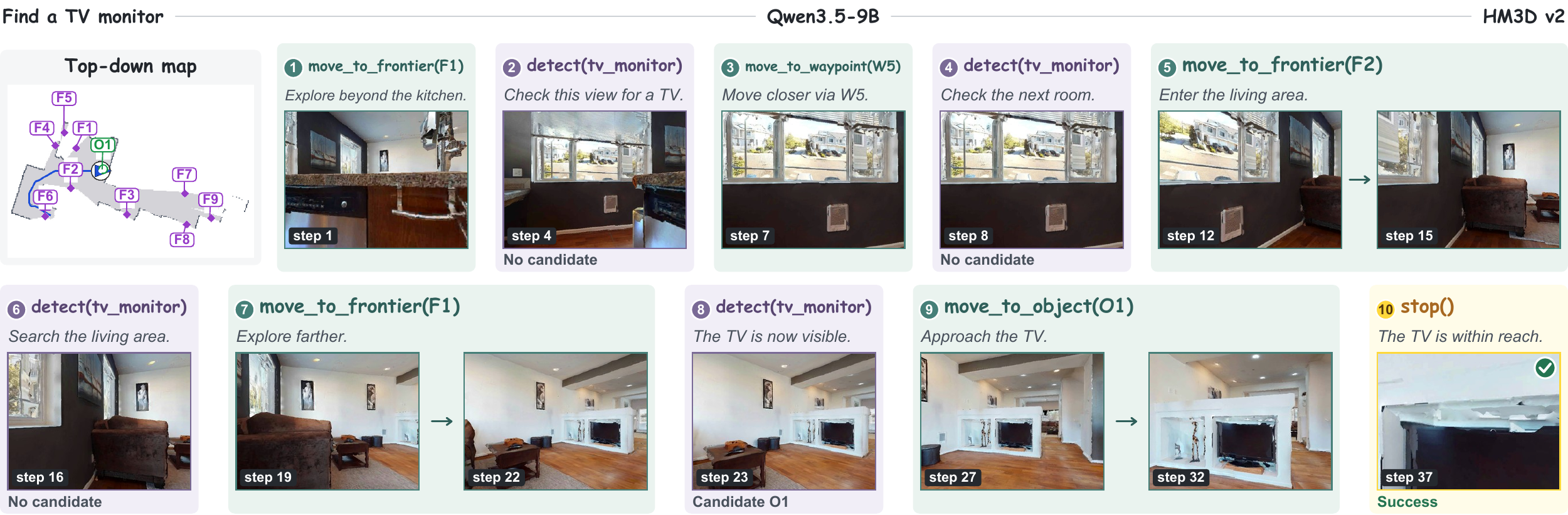}
\caption{\textbf{Frontier exploration with \qwennine on HM3D v2.} The agent alternates exploration with detection until a TV becomes visible, then approaches it successfully. Detections are provided by LocateAnything-3B and confirmed by the navigator.}
\label{fig:supp_case_hm3d}
\end{figure*}

%% file: figures/appendix/supp_case_ovon_q27.tex
\begin{figure*}[!t]
\centering
\includegraphics[width=\textwidth]{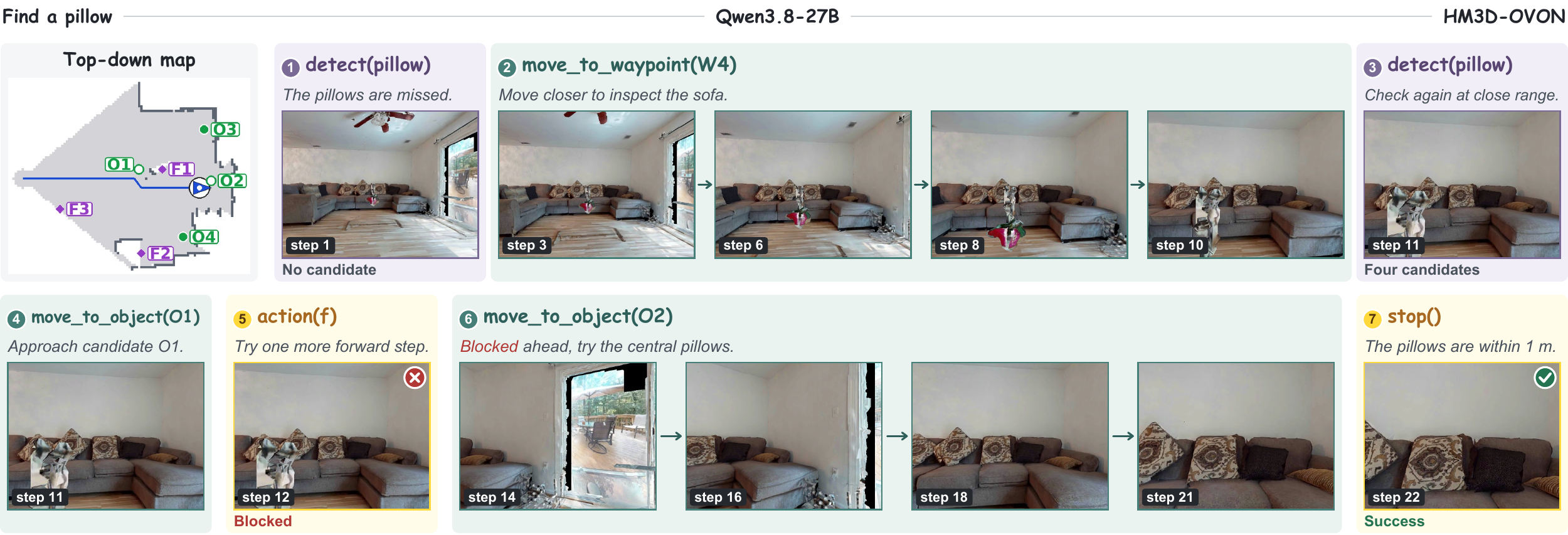}
\caption{\textbf{Recovery from missed detections and blocked movement with \qwentwoseven on HM3D-OVON.} After an initial missed detection, the agent moves closer and detects four pillow candidates. When a forward step is blocked, it switches to another candidate and reaches the goal.}
\label{fig:supp_case_ovon_q27}
\end{figure*}

%% file: figures/appendix/supp_case_ovon_q9.tex
\begin{figure*}[!t]
\centering
\includegraphics[width=\textwidth]{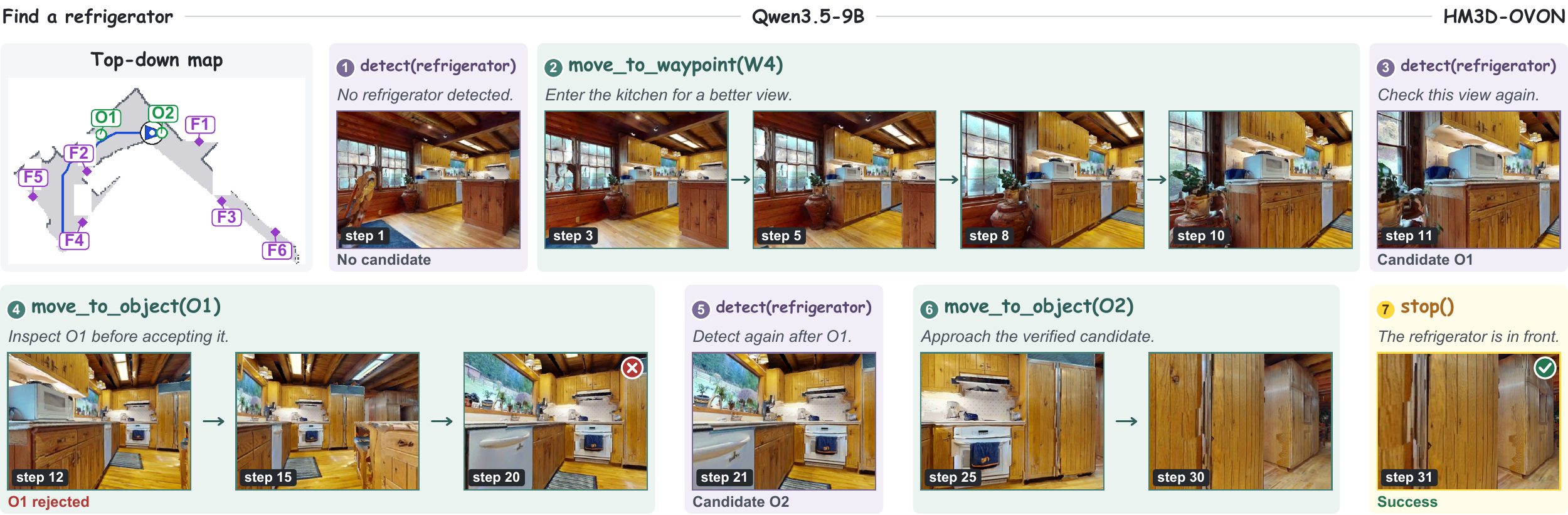}
\caption{\textbf{Verification of an object candidate with \qwennine on HM3D-OVON.} The agent approaches the first candidate, recognizes that it is not a refrigerator, and detects again to locate the correct object. Inspecting candidates before stopping allows it to recover from the false detection.}
\label{fig:supp_case_ovon_q9}
\end{figure*}

%% file: figures/appendix/supp_case_ovon_astra.tex
\begin{figure*}[!t]
\centering
\includegraphics[width=\textwidth]{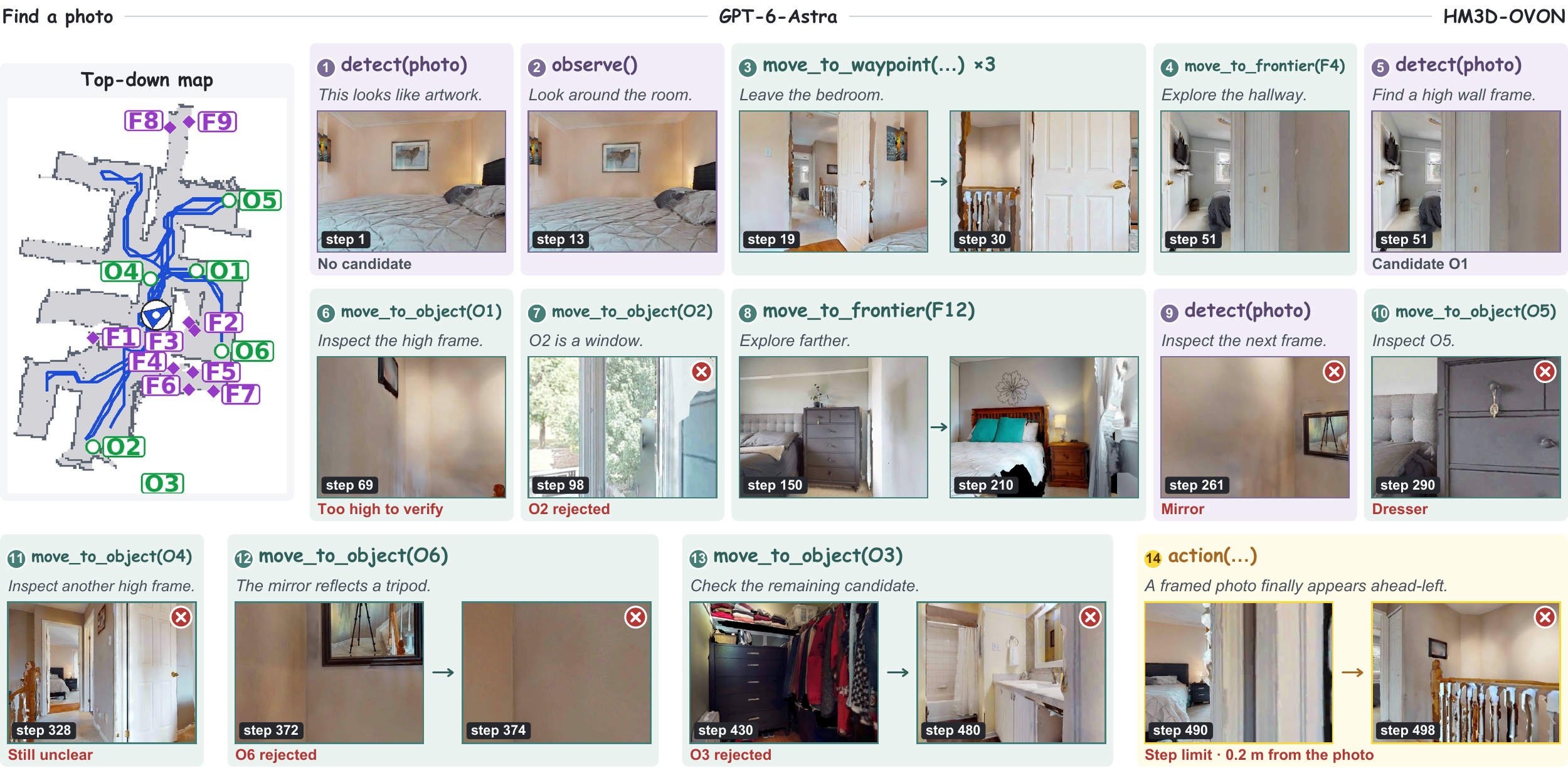}
\caption{\textbf{Goal verification under a limited step budget with \astra on HM3D-OVON.} The agent inspects and rejects several look-alikes before seeing a photo at step 498, but exhausts its budget 0.2\,m from the goal. Repeated verification avoids premature stops but leaves too few steps to finish.}
\label{fig:supp_case_ovon_astra}
\end{figure*}

%% file: figures/appendix/supp_case_iin.tex
\begin{figure*}[!t]
\centering
\includegraphics[width=\textwidth]{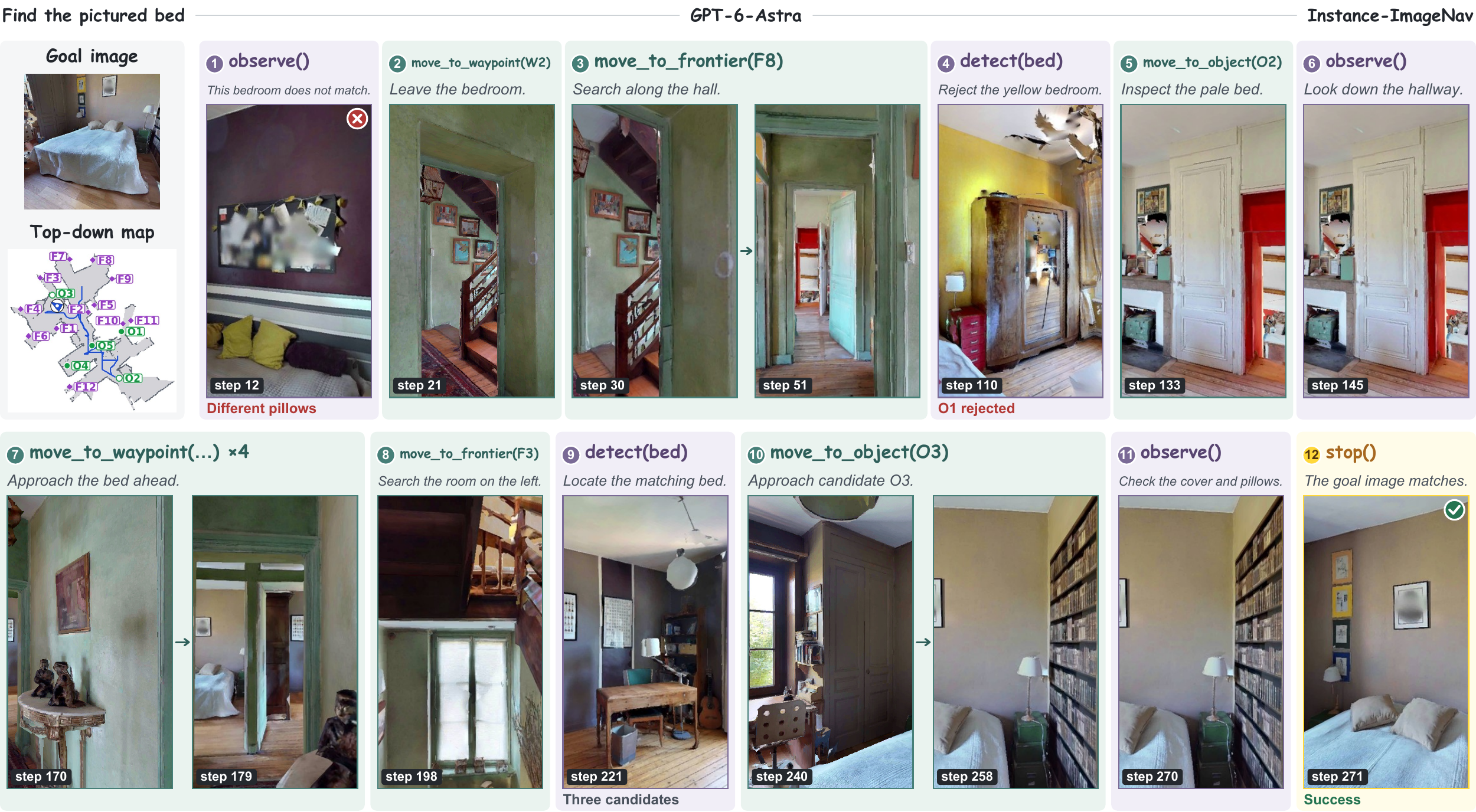}
\caption{\textbf{Visual instance matching with \astra on Instance-ImageNav.} The agent rejects similar bedrooms and verifies the target using the bed cover, pillows, and surrounding furnishings. Each \texttt{observe} module displays one representative view.}
\label{fig:supp_case_iin}
\end{figure*}

%% file: figures/appendix/supp_case_goat.tex
\begin{figure*}[!t]
\centering
\includegraphics[width=\textwidth]{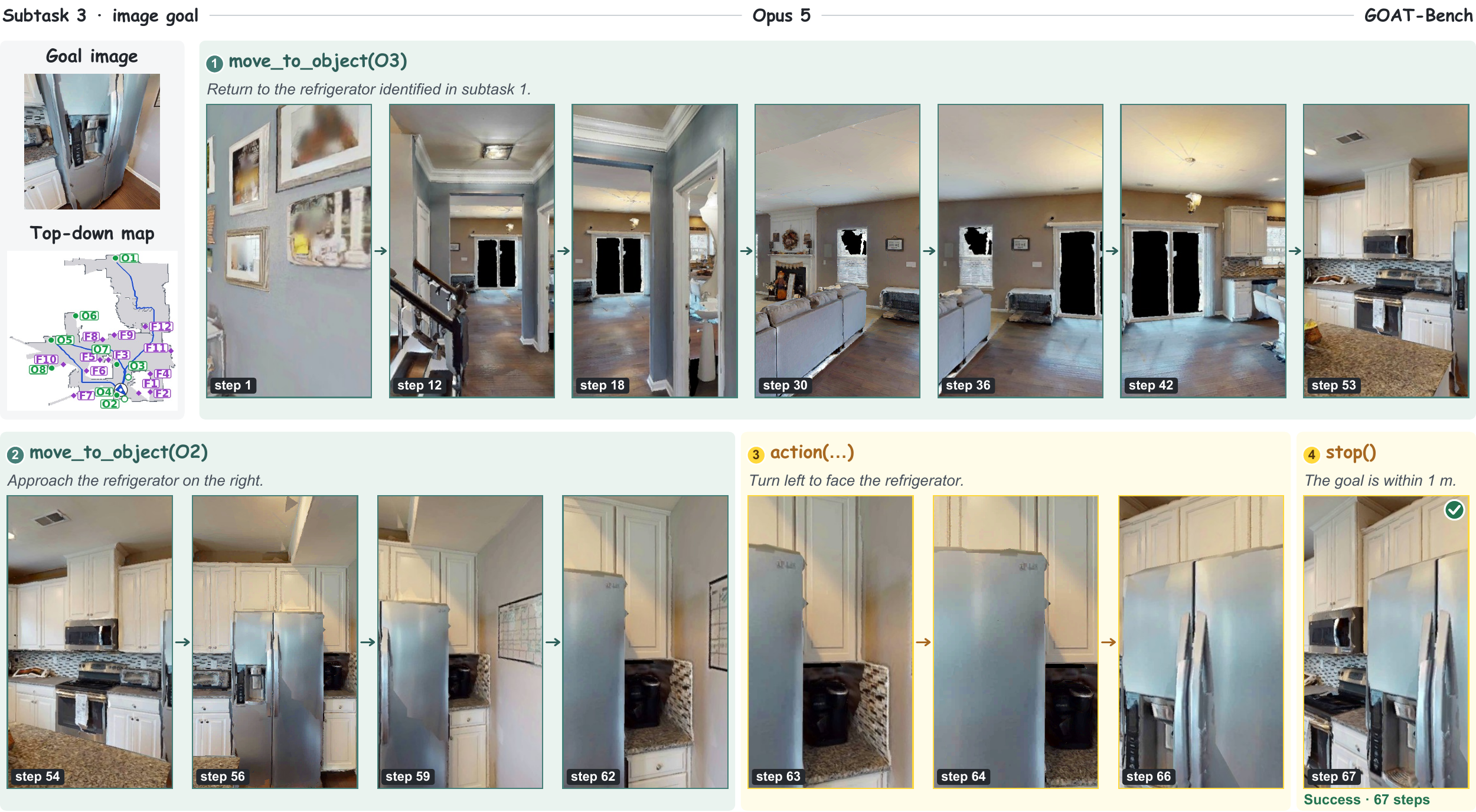}
\caption{\textbf{Reuse of object memory with \opusfive on GOAT-Bench.} The image goal in subtask 3 depicts the refrigerator visited in subtask 1. Object candidates from earlier subtasks remain in the map and history, so the agent returns to it in 67 steps, compared with 288 steps on the first visit.}
\label{fig:supp_case_goat}
\end{figure*}

%% file: sec/appendix/16_real_robot.tex
\section{Real-Robot Setup}
\label{sec:supp_real}
In \cref{sec:real}, we demonstrate \model on a Unitree G1 using the same tool interface as in simulation. Here, we describe the deployment setup and evaluation protocol, and present an additional object-search case to illustrate how the agent handles obstacles on a physical robot.

\paragraph{Platform and agent.} We deploy \model on a Unitree G1 humanoid with \opusfivefive as the VLM, accessed through its API. The tool set is unchanged from simulation, and \opusfivefive also provides detections through \texttt{detect}. The harness builds an online 2D map containing frontiers, waypoint candidates, object candidates, and the executed trajectory. The robot gathers surrounding views by turning through 12 headings. Movement is executed as velocity commands with a forward speed of 0.4\,m/s and a yaw rate of 1.2\,rad/s.
\paragraph{Sensors and protocol.} RGB and depth come from a ZED 2i stereo camera on the robot. Each task asks the robot to ``find X''. We run one trial per goal and judge success by whether the robot stops next to the correct object. The orange-trashcan run takes 95 steps, and the blue-trashcan run takes 81 steps. In \cref{fig:real_blue}, the robot uses primitive actions to bypass obstacles before reaching the blue trashcan, complementing the orange-trashcan case in \cref{fig:real}.

%% file: sec/appendix/17_case_studies.tex
\section{Additional Case Studies}
\label{sec:supp_cases}
In \cref{fig:cases}, we show how \model recovers from perception and movement errors. Here, we present additional successful and unsuccessful episodes across six benchmarks and five navigators. Each module shows a tool call, a short paraphrase of the recorded reasoning, and the corresponding camera view, with tool colors following \cref{tab:tools}.

We compare \opusfivefive and \opusfive on the same R2R-CE instruction in \cref{fig:supp_case_r2r}. Both first observe their surroundings, but \opusfivefive then follows the railing as instructed, whereas \opusfive heads directly to a visible bed.
\cref{fig:supp_case_rxr} shows \astra following a multi-floor route on RxR-CE, illustrating how waypoint movement and visual observations support progress through a longer instruction.

On HM3D v2, \cref{fig:supp_case_hm3d} shows \qwennine exploring frontiers and detecting again when a visible TV is missing from the candidate list.
\cref{fig:supp_case_ovon_q27} presents a similar recovery by \qwentwoseven on HM3D-OVON, where approaching the goal improves detection and switching candidates resolves a blocked movement.
In \cref{fig:supp_case_ovon_q9}, \qwennine rejects a false refrigerator detection after inspecting it and finds the correct object. These cases illustrate how checking tool outcomes against new observations helps the agent recover from errors.
\cref{fig:supp_case_ovon_astra} shows the corresponding challenge for \astra: repeated verification avoids false stops, but the agent reaches a photo only as the step budget runs out.

We show instance matching with \astra in \cref{fig:supp_case_iin}. Comparing details of the bed and surrounding room helps distinguish the goal from similar instances.
\cref{fig:supp_case_goat} presents \opusfive returning to a refrigerator encountered in an earlier subtask, illustrating the value of retaining object candidates across goals.
Together, these cases demonstrate how the shared harness supports route following, object verification, and memory reuse, while highlighting the need to balance verification with the available navigation budget.

\section{Dataset Attribution and Licenses}
\label{sec:supp_attribution}
All scenes in this paper are 3D scans from HM3D~\cite{ramakrishnan2021hm3d,yadav2023hm3dsem} and Matterport3D (MP3D)~\cite{chang2017matterport}. The scene images in \cref{fig:teaser,fig:cases,fig:supp_fail_ovon,fig:supp_case_ovon_astra,fig:supp_case_ovon_q27,fig:supp_case_rxr,fig:supp_case_ovon_q9,fig:supp_scale_r2r,fig:supp_ovon_catalog_a,fig:supp_fail_r2r,fig:supp_case_iin,fig:supp_fail_goat,fig:supp_fail_r2r_opus,fig:supp_case_goat,fig:supp_ovon_catalog_b,fig:supp_ovon_catalog_c,fig:supp_fail_ovon_opus,fig:supp_fail_hm3d,fig:supp_case_hm3d,fig:supp_fail_iin_opus,fig:supp_det_cases,fig:supp_case_r2r,fig:supp_fail_rxr_opus,fig:supp_fail_goat_opus,fig:supp_fail_iin,fig:supp_fail_hm3d_opus,fig:supp_alt_lost,fig:supp_scale_ovon,fig:supp_alt_rescue,fig:supp_fail_rxr} are rendered from these scans and used under the \href{https://matterport.com/legal/matterport-end-user-license-agreement-academic-use-model-data}{Matterport Academic EULA}. HM3D ObjectNav v2~\cite{yadav2023hm3dsem}, Instance-ImageNav~\cite{krantz2022iin}, and GOAT-Bench~\cite{khanna2024goatbench} are built on HM3D and follow the same \href{https://matterport.com/legal/matterport-end-user-license-agreement-academic-use-model-data}{Matterport Academic EULA}. HM3D-OVON~\cite{yokoyama2024ovon} releases its episodes under the MIT License, and its scenes follow the Matterport Academic EULA. R2R-CE~\cite{anderson2017r2r,krantz2020vlnce} and RxR-CE~\cite{ku2020rxr,krantz2020vlnce} are built on MP3D and follow the \href{http://kaldir.vc.in.tum.de/matterport/MP_TOS.pdf}{Matterport3D Terms of Use} and CC BY-NC-SA 3.0 US, and the RxR annotations are also released under CC BY 4.0.